\documentclass[11pt]{article}

\usepackage[utf8]{inputenc}
\usepackage[T1]{fontenc}
\usepackage[english]{babel}
\usepackage[margin=1in]{geometry}
\usepackage{amsmath,amssymb,amsthm,mathtools,bm}
\usepackage{microtype}
\usepackage{graphicx}
\usepackage{booktabs}
\usepackage{enumitem}
\usepackage{xcolor}
\usepackage{tikz}
\usepackage{aliascnt}
\usepackage[round]{natbib}
\usepackage[colorlinks=true,citecolor=blue!60!black,linkcolor=blue!60!black,urlcolor=blue!60!black]{hyperref}
\usepackage[capitalise,noabbrev]{cleveref}

\let\cite\citep

\theoremstyle{plain}
\newtheorem{theorem}{Theorem}[section]
\newcommand{\sharedtheorem}[2]{%
  \newaliascnt{#1}{theorem}\newtheorem{#1}[#1]{#2}\aliascntresetthe{#1}}
\sharedtheorem{lemma}{Lemma}
\sharedtheorem{proposition}{Proposition}
\sharedtheorem{corollary}{Corollary}
\sharedtheorem{conjecture}{Conjecture}

\theoremstyle{definition}
\sharedtheorem{definition}{Definition}
\sharedtheorem{example}{Example}
\sharedtheorem{remark}{Remark}
\newtheorem{assumption}{Assumption}
\crefname{assumption}{Assumption}{Assumptions}
\crefname{conjecture}{Conjecture}{Conjectures}
\crefname{appendix}{Appendix}{Appendices}

\newcommand{\R}{\mathbb{R}}

\newcommand{\E}{\mathbb{E}}
\renewcommand{\P}{\mathbb{P}}
\newcommand{\Law}{\mathrm{Law}}
\newcommand{\dist}{\mathrm{d}_{\mathrm{TV}}}
\newcommand{\mt}{t_{\mathrm{mix}}}
\newcommand{\mw}{w_{\mathrm{mix}}}
\newcommand{\Id}{\mathrm{Id}}

\newcommand{\KL}{\mathrm{KL}}

\newcommand{\Var}{\operatorname{Var}}
\newcommand{\Cov}{\operatorname{Cov}}
\newcommand{\Wass}{W_2}

\newcommand{\norm}[1]{\left\lVert #1\right\rVert}
\newcommand{\abs}[1]{\left\lvert #1\right\rvert}
\newcommand{\inner}[2]{\left\langle #1,#2\right\rangle}
\DeclareMathOperator*{\argmin}{arg\,min}
\DeclareMathOperator{\Tr}{Tr}
\newcommand{\CP}{C_{\mathrm{P}}}
\newcommand{\bth}{\boldsymbol{\theta}}
\newcommand{\dK}{\operatorname{dist}}
\newcommand{\pih}{\hat\pi}
\newcommand{\xs}{x_\ast}

\let\originalbibliography\bibliography
\renewcommand{\bibliography}[1]{\aistatement\originalbibliography{#1}}
\newcommand{\aistatement}{%
\paragraph{Use of AI tools.} This project started as the bachelor thesis of Davide Settecasi, which contains the bound on the mixing window of ULA.
The extension to projected and stochastic-gradient algorithms, and the study of the different initial conditions, were begun before the use of AI.
In the later stages of the project, Claude Opus 5.5 and 5.6 contributed to the formulation of \cref{conj} and suggested the use of Privacy Amplification by Iteration (PABI) for the stochastic-gradient algorithms. Also we used them for complementary proof checking. We used GPT-6 Astra for proof checking. It identified a counterexample to an earlier
formulation of the conjecture, suggested the mean-shift argument in \cref{prop: gauss any start}. The authors retain full responsibility for all aspects of this article and certify that, to the best of their knowledge, all theoretical derivations and simulations are correct.}

\title{When Do Unadjusted Langevin Algorithms Mix Abruptly?}
\author{%
  Katerina Papagiannouli\thanks{Institute of Mathematics, EPFL, Switzerland.}
  \and Marco Romito\thanks{Dipartimento di Matematica, Universit\`a di Pisa, Italy.}
  \and Davide Settecasi\footnotemark[1]}
\date{}

\begin{document}

\maketitle

\begin{abstract}
    The unadjusted Langevin algorithm (ULA) and its stochastic gradient version (SGLD) are widely used for high-dimensional Bayesian inference.
    Their first iterates are discarded as burn-in, until the law of the chain is close to the invariant measure of the algorithm.
Classical results bound the distance to this measure by a quantity that decays geometrically. This gives us an upper bound on the burn-in, but 
does not reveal how the convergence takes place.
   We show that in high dimension it is abrupt. For ULA, projected ULA, SGLD and projected SGLD on strongly log-concave targets, started from a 
   concentrated distribution, the total variation distance to the invariant measure drops from close to one to close to zero within a window 
   controlled by the relaxation time of the algorithm, up to a correction for stochastic gradients.
   For Gaussian targets we give a necessary and sufficient spectral criterion for cutoff from the minimizer. In particular, it suffices that the condition number $\kappa$ of the potential satisfies $\kappa=o(\log d)$, and this is optimal among conditions on $\kappa$ alone. The same condition gives cutoff from every deterministic start.
    We conjecture that the same holds for general smooth strongly log-concave targets, and provide numerical experiments.
\end{abstract}

\section{Introduction}
Consider the problem of sampling from a probability measure $\pi$ on $\R^d$, known up to a normalizing constant, when the dimension $d$ is large.
In Bayesian inference and machine learning $\pi$ is typically a posterior distribution, and the samples are used to estimate expectations with respect to it. 
A standard approach is Markov chain Monte Carlo (MCMC): starting from an initial distribution $\mu_0$, one simulates a Markov chain whose 
invariant measure is $\pi$, or an accurate approximation of it \cite{MeynTweedie2009}. The number of steps needed to bring the law of the chain 
within a given tolerance of its invariant measure is the \emph{mixing time}. It determines the length of the \emph{burn-in} phase, whose iterates
 are discarded because their law still depends on the initial condition. The subsequent iterates are used for estimation.
In practice burn-in is often diagnosed by running several chains until trace plots and statistics such as the potential scale reduction factor \cite{GelmanRubin1992,VehtariGelmanSimpsonCarpenterBurkner2021} look stationary.
When thousands of short chains are run in parallel, burn-in can dominate the cost of a run \cite{MargossianEtAl2025}.

For a target with a differentiable log-density, the simplest such chain is the \emph{unadjusted Langevin algorithm} (ULA), the Euler--Maruyama 
discretization of the Langevin diffusion. At each step it moves along the gradient of the log-density and adds Gaussian noise. The discretization
 is biased. The invariant measure of ULA differs from the target.
A Metropolis--Hastings correction removes the bias, at the price of rejecting some steps. To keep the acceptance rate bounded away from zero, the step size must shrink with the dimension \cite{RobertsRosenthal1998,WuSchmidlerChen2022} and
the correction requires evaluating the full log-density at every step, which stochastic gradient methods are designed to avoid. Many large-scale applications use ULA directly, or its stochastic gradient version SGLD \cite{WellingTeh2011}, which estimates the gradient on 
a minibatch of data. Since no amount of burn-in removes the bias, the burn-in of these algorithms is governed by the convergence of the chain to 
 its own invariant measure, not to the target. This convergence is the object of this paper.

\begin{figure}[!t]
    \centering
    \includegraphics[width=0.85\textwidth]{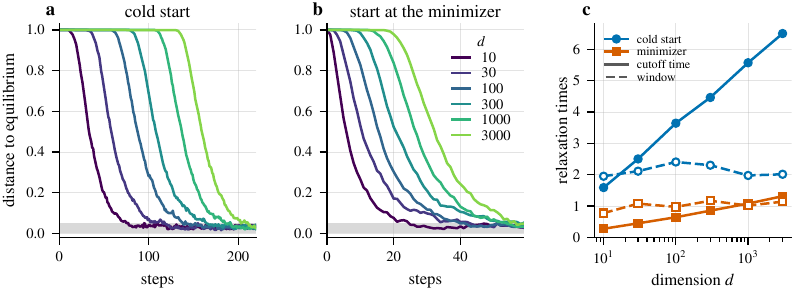}
    \caption{ULA for Bayesian logistic regression: empirical KS discrepancies (see \cref{app: experiments}; grey band: empirical noise floor).
    (a)~Cold start (see \cref{cor: A}). (b)~Start at the minimizer (see \cref{sec: conjecture}).
    (c)~The observable crossing time of $\frac12$ grows roughly linearly in $\log d$; the width between its $0.9$ and $0.1$ crossings varies little. 
    }
    \label{fig: logistic}
\end{figure}

\paragraph{Empirical observations.} A common experience is that the burn-in of Langevin algorithms ends abruptly. For a long time the chains stay far from equilibrium, and then they settle almost at once.
We illustrate this in \cref{fig: logistic} for ULA on a Bayesian logistic regression posterior with simulated data, in dimension $d$ from $10$ to $3000$, both from a \emph{cold start}, far from the minimizer of the potential, and from the minimizer itself.
We run $2000$ chains and plot the Kolmogorov--Smirnov (KS) discrepancy between a few statistics of the chains and of a reference sample close to equilibrium. For the exact laws, this discrepancy is a lower bound on total variation (see \cref{app: experiments}).
From both starts the discrepancy stays high for a waiting time that grows roughly linearly in $\log d$, and then drops to the noise level within a number of steps that stays roughly constant in units of the \emph{relaxation time} $\frac{1}{\alpha h}$, where $h$ is the step size and $\alpha$ the strong convexity constant of the potential.
Relative to the waiting time, the drop becomes sharper as $d$ grows: this is the \emph{cutoff phenomenon}.

The main motivation of this paper is to justify these observations theoretically, and more generally to understand when and why the burn-in of Langevin algorithms ends 
abruptly.

\paragraph{Classical guarantees and their limitation.} The convergence of ULA has been quantified in Wasserstein and total variation distances, 
as well as KL and R\'enyi divergences \cite{Dalalyan2017,DurmusMoulines2017,VempalaWibisono2019},
see \citet{Chewi_LogConcaveSampling} for an overview. Such bounds separate two terms. For strongly log-concave targets, \citet{PedrottiWhalley_WassersteinULA}
 bound the Wasserstein distance to the target by the sum of the bias, which grows with $d$ and $\kappa$ and vanishes as the step
 size goes to zero, and a term that decreases geometrically with the number of steps, which reflects the convergence of the chain to its
 invariant measure and bounds the burn-in from above. The bias can be much smaller than these bounds suggest: for low-dimensional observables of ridge-separable posteriors,
 such as those of Bayesian generalized linear models, it is dimension-free when the number of data points is large \cite{ChenPedrottiWhalley2026}.
 We study the second term, which governs burn-in. Upper bounds alone do not determine whether a shorter burn-in would suffice or how
 narrow the transition to equilibrium is, and lower bounds are scarce: \citet{AltschulerTalwar2023} characterize the mixing time of the projected minibatch Langevin algorithm,
 with lower bounds for one-dimensional quadratic potentials, which \citet{AltschulerChewi_ShiftedCompositionI} recovered through discrete Harnack inequalities. In smooth convex optimization, convergence rates are known with 
 matching upper and lower bounds \cite{NemirovskyYudin1983,Nesterov2004}, and it is natural to ask for comparable precision for sampling algorithms \cite{Dalalyan2017,WuSchmidlerChen2022}.
Here this means answering both questions: lower bounds on the mixing time, together with upper bounds, locate the transition, and cutoff quantifies its sharpness relative to that location.
We study both in total variation.

\subsection{Our contributions}
Motivated by the observations of \cref{fig: logistic}, we establish regimes of the \emph{cutoff phenomenon} for ULA and its variants.
For a sequence of Markov chains indexed by the dimension $d$, the \emph{mixing time} is the number of steps after which the total variation 
distance to the invariant measure falls below a given level, and the \emph{mixing window} is the number of steps this distance needs to go 
from close to one to close to zero.
The sequence exhibits cutoff if, as $d\to\infty$, the window is negligible with respect to the mixing time (see \cref{sec: setting}).
Thus, a proof of cutoff needs an upper bound on the window and a lower bound on the mixing time. Our main results concern ULA on smooth strongly 
log-concave targets. Extensions to projected and stochastic-gradient algorithms, under extra assumptions, are in the appendix.
\begin{enumerate}
    \item \emph{Window} (see \cref{thm: estimate of the optimal Poincaré constant}). For every fixed error level, the TV mixing window is bounded by a 
    dimension-independent multiple of the relaxation time.
    \item \emph{Cold start} (see \cref{thm: A,cor: A}). There is cutoff whenever the chain starts far enough from the minimizer of the potential.
    \item \emph{Concentrated start} (see \cref{thm: B,cor: B}). For quasi-isotropic targets, whose condition number tends to one, there is 
    cutoff from every initial distribution that is more concentrated than the target by a fixed factor.
    \item \emph{Location of the cutoff} (see \cref{thm: upper}). We give explicit lower and upper bounds on the mixing time. Far from the minimizer, both grow 
    logarithmically in the initial distance, with prefactors that differ by a factor of order the condition number. This gap is unavoidable for bounds that see the 
    start only through its distance from the minimizer, since the true prefactor depends on the direction of the start.
    \item \emph{Gaussian targets} (see \cref{thm: gauss}). We characterize cutoff from the minimizer by a necessary and sufficient spectral criterion. In particular, 
    $\kappa=o(\log d)$, where $\kappa$ is the condition number, suffices and is optimal among conditions on $\kappa$ alone. The same condition gives 
    cutoff from every deterministic start.
    We conjecture this deterministic-start result for general smooth strongly log-concave targets (see \cref{conj}).
\end{enumerate}

For the practitioner, these bounds quantify how burn-in depends on the step size, the curvature bounds $\alpha$ and $\beta$, the dimension and the initialization.
Under cutoff, a few relaxation times after the transition suffice, whereas stopping a fixed fraction too early leaves the chain far from equilibrium; cutoff alone, however, does not give a computable stopping rule.
Even a start at the minimizer, the maximum a posteriori estimate often computed before sampling, requires burn-in, since the point mass must acquire its stationary width.
Finally, statistics can lose sensitivity at different times: in \cref{fig: logistic}(a) the energy discrepancy drops before that of the projection on the initial direction (see \cref{app: experiments}), so a diagnostic based on the energy alone can miss departures from equilibrium.

\paragraph{Techniques.} For ULA, contraction and tensorization of Poincar\'e inequalities control concentration along the trajectory, while a discrete overlap argument 
converts this control into a mixing-window bound. For stochastic gradients this is not enough. The minibatches are random but not Gaussian, so tensorization does not control the fluctuations they create, and their 
total influence on the law of the chain must be bounded uniformly in time. For this we use Privacy Amplification by Iteration (PABI) \cite{FeldmanMironovTalwarThakurta2018}, introduced for noisy projected gradient methods and since used for 
noisy SGD \cite{AltschulerTalwar2022} and Langevin mixing \cite{AltschulerTalwar2023}.

\subsection{Related work}
The cutoff phenomenon was first introduced for card shuffling by \citet{AldousDiaconis1986}.
\citet{Salez2024,Salez2025} proved that non-negatively curved Markov chains and diffusions exhibit cutoff under Peres' product condition.
Most relevant to us, \citet{PedrottiSalez_LocalProductCondition} bound the window of any continuous time Markov process, from any initial law, by the inverse of a 
Poincaré constant along the trajectory. We prove a discrete time version.
With a transport argument, \citet{PedrottiSalez_TransportApproach} bound the window of the Langevin diffusion and of the proximal sampler, a discrete time sampling 
algorithm, and deduce cutoff for them.
These works bound the window and reduce cutoff to a lower bound on the mixing time. Here we study systematically how this lower bound, and hence cutoff, depends on the 
initial condition: warm, cold and concentrated starts.
Cutoff is also known for small random perturbations of dynamical systems \cite{BarreraJara2016,BarreraJara2020}, for Langevin diffusions whose curvature equals the 
spectral gap, started in a ball of radius of order $\sqrt d$ around the mean \cite{ChafaiFathi2025},
and for mean-field processes with small increments, which include constant step SGD as the step size vanishes in fixed dimension \cite{Jonasson_MeanFieldGibbsOU}.
Our focus is high-dimensional cutoff for the biased discrete-time algorithms ULA and SGLD, whose stationary laws are generally not explicit.

\paragraph{Organization.} \Cref{sec: setting} introduces the algorithms and the assumptions for ULA, \cref{sec: results} gives the
precise statements, \cref{sec: gauss} studies Gaussian targets, and \cref{sec: conjecture} concludes with a conjecture. The proofs and the details of the experiments are in the appendix. 
\section{Setting}\label{sec: setting}
Our basic example is the \emph{unadjusted Langevin algorithm} (ULA) for sampling from $\pi\propto e^{-V}$ on $\R^d$: given a step size $h>0$ and an initial condition $X_0\sim\mu_0$, it iterates
\begin{equation}\label{eq: ULA}
    X_{n+1}=X_n-h\nabla V(X_n)+\sqrt{2h}\,\xi_n,\qquad \xi_n\sim\mathcal N(0,I_d)\ \text{ i.i.d.}
\end{equation}
This is the Euler--Maruyama discretization of the Langevin diffusion $dX_t=-\nabla V(X_t)\,dt+\sqrt2\,dB_t$.
We consider two modifications of \eqref{eq: ULA}, and their combination. In \emph{projected} ULA the target is restricted to a closed convex set $K\subseteq\R^d$, and after each step the point is projected back onto $K$.
In \emph{stochastic gradient Langevin dynamics} (SGLD) the gradient $\nabla V$ is replaced by the gradient $\nabla V_{\theta_n}$ of a random potential, where $\theta_n$ is the minibatch drawn at step $n$ and $\E_\theta V_\theta=\bar V$ is the potential of the target.
All these algorithms can be written in the form
\begin{equation}\label{eq: catena}
X_{n+1}=G\big(X_n-h\nabla V_{\theta_n}(X_n)+\sqrt{2h}\,\xi_n\big),
\end{equation}
where $G:\R^d\to K$ is a map that brings the point back to $K$, and the target is $\pi\propto e^{-\bar V}$ on $K$.
The four algorithms correspond to the following choices:
\begin{center}
\begin{tabular}{@{}lll@{}}
\toprule
algorithm & map $G$ & potential $V_\theta$\\ \midrule
ULA \eqref{eq: ULA} & identity, $K=\R^d$ & $V_\theta=\bar V=V$ for all $\theta$\\
projected ULA & projection $\Pi_K$ & $V_\theta=\bar V$ for all $\theta$\\
SGLD & identity, $K=\R^d$ & depends on the minibatch $\theta$\\
projected SGLD & projection $\Pi_K$ & depends on the minibatch $\theta$\\ \bottomrule
\end{tabular}
\end{center}
We state the main assumptions and results for ULA on $\R^d$. The assumptions for the other algorithms are collected in the appendix (see \cref{app: constants}).
Under the corresponding assumptions each chain has a unique invariant measure, denoted by $\pih$ (see \cref{lem: invariant measure}).
This invariant measure generally differs from the target, and all our mixing times and cutoff results are with respect to $\pih$.

\paragraph{Mixing time and cutoff.} Given a discrete time Markov process $(X_n)_{n\ge0}$ converging in total variation to an invariant measure $\pih$, we define
\begin{equation*}
    \mt(\varepsilon) := \inf\{n \geq 0 : \dist(\mu_n, \pih) \leq \varepsilon\},\qquad \varepsilon\in(0,1),
\end{equation*}
where $\mu_n = \Law(X_n)$ and $\dist$ is the total variation distance. The \emph{mixing
window} is $\mw(\varepsilon) := \mt(\varepsilon) - \mt(1-\varepsilon)$, for $\varepsilon\in(0,\frac12)$. Given a sequence of Markov processes
indexed by a dimensionality parameter $d$, we say that the sequence exhibits \emph{cutoff} if for all $\varepsilon \in (0, \frac1 2)$
\begin{equation}\label{eq: cutoff}
    \liminf_{d \to \infty} \mt(\varepsilon)>0\quad\text{and}\quad\lim_{d \to \infty} \frac{\mw(\varepsilon)}{\mt(1-\varepsilon)} = 0,
\end{equation}
with the convention $c/0=+\infty$ for $c>0$,
that is, if the time needed to go from total variation $1-\varepsilon$ to total variation $\varepsilon$ is negligible
with respect to the time needed to reach total variation $1-\varepsilon$, and the chain does not start already at equilibrium.
The second condition is equivalent to $\mt(\varepsilon)/\mt(1-\varepsilon)\to1$, the usual definition of cutoff \cite{Diaconis1996,LevinPeresWilmer2017}, where one often also requires $\mt(\varepsilon)\to\infty$. This holds in all our cutoff results, in which $\alpha h\,\mt(1-\varepsilon)\to\infty$ and $\alpha h\le\frac12$.

\begin{assumption}[Potentials]\label{ass: V}
    The potential $V$ is $C^2$ on $\R^d$ and
    $\alpha I_d \preceq \nabla^2 V(x) \preceq \beta I_d$ for every $x\in\R^d$, for some $0<\alpha\le \beta$.
    We denote the condition number by $\kappa:=\beta/\alpha$, and assume $0<h\leq \frac{1}{2\beta}$.
\end{assumption}

\begin{assumption}[Initial condition]\label{ass: P}
    The initial law $\mu_0$ on $\R^d$ satisfies a Poincaré inequality with constant $c_0/\alpha$, for some $c_0\in[0,1]$: for all Lipschitz $f: \R^d \to \R$,
    $\Var_{\mu_0}(f) \leq \frac{c_0}{\alpha}\, \E_{\mu_0}\abs{\nabla f}^2$.
\end{assumption}

Under \cref{ass: V} the noiseless step $x\mapsto x-h\nabla V(x)$ contracts distances by a factor $1-\alpha h$.
We call $1/(\alpha h)$ the \emph{relaxation time}, meaning this contraction scale rather than the inverse of a spectral gap.
In \cref{ass: P}, $c_0$ compares the concentration of $\mu_0$ with the scale $1/\alpha$, which bounds the Poincar\'e constant of $\pi$: a deterministic start has $c_0=0$, and $\mathcal N(x_0,s^2I_d)$ with $s^2\le1/\alpha$ has $c_0=\alpha s^2$.

\section{Main results}\label{sec: results}
In this section we state our results for ULA \eqref{eq: ULA}. After each statement, a paragraph points to its extensions in the appendix.
\subsection{The mixing window}
Our first task is an upper bound on the mixing window. This is achieved in two steps. First, we
derive a general upper bound on the mixing window of discrete time Markov processes in terms of a
\emph{discrete Poincaré gap} of the process. Then we bound this gap from below for ULA.
The first step adapts to discrete time an argument by \citet{PedrottiSalez_LocalProductCondition}.
For a continuous time Markov process they prove
$\mw(\varepsilon) \leq \frac{3}{2} C_\star \log \frac{1}{\varepsilon}$,
where $C_\star$ is the smallest constant such that $\Var_{\mu_t}(f) \leq C_\star \int \Gamma f\, d\mu_t$ for all $t \geq 0$ and all smooth $f$,
and $\Gamma$ is the carré du champ operator of the process \cite{BakryGentilLedoux2014}.
In discrete time we replace the carré du champ with the following analogue.

\begin{definition}\label{def: discrete}
    Let $P$ be a Markov kernel on a state space $\mathbb{X}$ and $\mathcal A$ the class of bounded measurable functions on $\mathbb X$.
    The \emph{discrete carré du champ} is
    \begin{equation*}
        \Gamma_P(f)(x) := \frac{1}{2} \big(P(f^2)(x) - (Pf(x))^2\big)= \frac{1}{2} \Var \big(f(X_1) \mid X_0 = x\big),\qquad f\in\mathcal A.
    \end{equation*}
    For a probability measure $\nu$, the \emph{discrete Poincaré gap} $\gamma_P(\nu)$ is the largest $\gamma\in[0,\frac12]$ such that
    \[
        \gamma\, \Var_{\nu P} (f) \leq  \int \Gamma_P(f) \, d\nu \qquad \text{for all } f \in \mathcal{A}.
    \]
    Given a Markov process $(X_n)_{n \ge0}$ with kernel $P$, laws $\mu_n$ and invariant measure $\pih$,
    we set $\gamma_\star := \min\big\{\inf_{n \geq 0} \gamma_P(\mu_n),\,\gamma_P(\pih)\big\}$.
\end{definition}

\begin{theorem}[Window of a discrete time process]\label{thm: discrete universal bound on mixing window}
    For a discrete time Markov process with $\mu_n\to\pih$ in total variation and $\gamma_\star>0$, and any $0 < \varepsilon < 1/2$,
    \begin{equation*}
        \mw(\varepsilon) \leq \left\lceil \frac{3}{2 \gamma_\star} \log \frac{1}{\varepsilon} \right\rceil.
    \end{equation*}
\end{theorem}

\begin{theorem}[Window of ULA]\label{thm: estimate of the optimal Poincaré constant}
    Under \cref{ass: V,ass: P}, ULA \eqref{eq: ULA} satisfies $\gamma_\star\ge\frac{\alpha h}{2}$ and, for $0<\varepsilon<\frac12$,
    \begin{equation}\label{eq:upper-bound-window}
        \mw(\varepsilon) \leq \left\lceil \frac{3}{\alpha h} \log \frac{1}{\varepsilon} \right\rceil.
    \end{equation}
\end{theorem}
\emph{Other algorithms.} Projections preserve the contraction used for ULA, but stochastic gradients require a new argument.
The law of SGLD is a mixture over the minibatch sequences, and a mixture need not inherit the Poincar\'e constant of its components.
We control the variance due to the minibatches with the Efron--Stein inequality, which reduces the problem to replacing a single minibatch, and we use PABI to show that the Gaussian noise of the later steps progressively hides this replacement.
Under bounded gradient noise, the window bound then holds with an additional factor $1+\eta$, where $\eta$ is explicit (see \cref{thm: window general}).

\emph{Idea of the proof.} Once $\dist(\mu_n,\pih)\le1-\varepsilon$, the two laws have a common part of mass at least $\varepsilon$.
After normalization, this common part has $\chi^2$ divergence at most $\varepsilon^{-1}-1$ relative to each law.
The discrete Poincar\'e gap contracts these two divergences along the chain, giving the window bound in \cref{thm: discrete universal bound on mixing window} (see \cref{app: window discrete}).
For ULA, contraction of the gradient step and tensorization with the Gaussian noises bound the Euclidean Poincar\'e constants along the trajectory and at stationarity:
\[
    \CP(\mu_n),\ \CP(\pih)\ \le\ \frac{2h}{1-(1-\alpha h)^2}.
\]
An integrated Stein inequality then yields $\gamma_\star\ge\alpha h/2$ (see \cref{lem:stein-int,prop: estimate of the discrete Poincaré constant}).

Since the window bound \eqref{eq:upper-bound-window} is a fixed multiple of the relaxation time $1/(\alpha h)$, cutoff follows from any lower bound on the mixing time 
with $\alpha h\,\mt(1-\varepsilon)\to\infty$ as $d\to\infty$ for each $\varepsilon\in(0,\frac12)$. The next subsection provides such bounds.
\subsection{Cutoff from a cold start}
Cutoff requires the distance to equilibrium to stay close to one for a time much longer than the window. Since this distance never increases, there is no cutoff from 
an initial distribution at distance uniformly bounded away from one from $\pih$.
This includes \emph{warm} starts whose density with respect to $\pih$ is uniformly bounded in $d$ (see \cref{prop: warm}).
Therefore our lower bounds require starts far from equilibrium: far from the minimizer (this subsection), or sufficiently more concentrated than $\pih$
(see \cref{sec: concentrated}).
\subsubsection{Strategy for the lower bounds}

All our lower bounds on the mixing time rely on the following elementary test. Two measures are almost singular as soon as some statistic has very different means 
under them, compared with its fluctuations.

\begin{lemma}[Chebyshev's test]\label{lem: chebyshev}
    Let $\mu,\nu$ be probability measures and $f$ a measurable function with finite variance under both, and let $\Delta:=\abs{\E_\mu f-\E_\nu f}>0$. Then
    \[
        \dist(\mu,\nu)\ge1-\frac{4\,(\Var_\mu f+\Var_\nu f)}{\Delta^2}.
    \]
\end{lemma}

\begin{proof}
    By symmetry we may assume $\E_\mu f>\E_\nu f$. Let $s:=\E_\nu f+\frac\Delta2=\E_\mu f-\frac\Delta2$ and $A:=\{f\ge s\}$.
    By Chebyshev's inequality, $\mu(A^c)\le\frac{4\Var_\mu f}{\Delta^2}$ and $\nu(A)\le\frac{4\Var_\nu f}{\Delta^2}$,
    so that $\dist(\mu,\nu)\ge\mu(A)-\nu(A)=1-\mu(A^c)-\nu(A)$ gives the claim.
\end{proof}

\subsubsection{Starting far from the minimizer}
The first lower bound holds when the chain starts far from the minimizer $\xs:=\argmin V$ of the potential. We write $R_0:=\E\abs{X_0-\xs}$ for the initial distance 
from it. 

\begin{theorem}[Lower bound for ULA, cold start]\label{thm: A}
    Under \cref{ass: V,ass: P}, consider ULA \eqref{eq: ULA} and let $\varepsilon\in(0,1)$. If
    \begin{equation}\label{eq: A condition}
        (1-\beta h)^n \sqrt\alpha\,R_0>\sqrt{2d}+\frac4{\sqrt\varepsilon},
    \end{equation}
    then $\dist(\mu_n,\pih)>1-\varepsilon$. Consequently
    \begin{equation}\label{eq: A tmix}
        \mt(1-\varepsilon)\ \ge\ \frac1{2\beta h}\log\frac{\sqrt\alpha\,R_0}{\sqrt{2d}+4/\sqrt\varepsilon}.
    \end{equation}
\end{theorem}
In units of $1/\sqrt\alpha$, the two terms on the right-hand side of \eqref{eq: A condition} are the radius of $\pih$ and the fluctuations.
The proof uses the statistic $f(x)=\abs{x-\xs}$. Under $\mu_n$ it is still of order
$(1-\beta h)^nR_0$, under $\pih$ it is at most $\sqrt{2d/\alpha}$, and its fluctuations are of order $1/\sqrt{\alpha}$ under both.

\emph{Other algorithms.} Here the difficulty is that $\xs$ is no longer the centre of the dynamics: a minibatch step moves it, the gradient does not vanish there if the constraint is active, and projecting the noise can bring the chain closer to it.
We quantify these three effects separately, and they enter the lower bound as additive corrections to the radius of $\pih$ (see \cref{thm: A general,cor: A general}).

\begin{corollary}[Cold-start cutoff for ULA]\label{cor: A}
    Consider, for each dimension $d$, ULA \eqref{eq: ULA} satisfying \cref{ass: V,ass: P}. If
    \begin{equation}\label{eq: A cutoff}
        \frac1\kappa\log\frac{\alpha R_0^2}{d}\longrightarrow\infty,
    \end{equation}
    then there is cutoff in total variation toward $\pih$, with a window of order $1/(\alpha h)$.
\end{corollary}
The start must lie outside the bulk of $\pih$, $R_0\gg\sqrt{d/\alpha}$.
The condition number is allowed to diverge, as long as the logarithm diverges faster.

\subsubsection{Location of the cutoff}
Cutoff says that the distance to equilibrium drops abruptly, but not when. The next definition makes this precise.
\begin{definition}[Location of the cutoff]\label{def: location}
    The \emph{location} of the cutoff is the time $n^\ast:=\mt(\frac12)$.
\end{definition}
When there is cutoff, $\mt(1-\varepsilon)$ and $\mt(\varepsilon)$ are both $n^\ast(1+o(1))$ for every $\varepsilon\in(0,\frac12)$. The drop takes place around $n^\ast$, so $n^\ast$ is, to leading order, the burn-in a practitioner needs.
\Cref{thm: A} bounds $n^\ast$ from below, the following result bounds it from above.

\begin{theorem}[ULA mixing-time upper bound]\label{thm: upper}
    Under \cref{ass: V,ass: P}, for ULA \eqref{eq: ULA} and $\varepsilon\in(0,1)$,
    \[
        \mt(\varepsilon)\le\left\lceil\frac1{2\alpha h}\log\Big(1+\frac{\big(\sqrt\alpha\,R_0+2\sqrt{d}\big)^2}{4\varepsilon^2}\Big)\right\rceil.
    \]
\end{theorem}
\emph{Other algorithms.} The corresponding upper bound for projected and stochastic-gradient algorithms is stated in the appendix (see \cref{thm: upper general}).
The proof combines a discrete Harnack-type inequality in Kullback--Leibler divergence, obtained by PABI as in \cite{AltschulerChewi_ShiftedCompositionI},
with Pinsker's inequality. Together with \eqref{eq: A tmix}, it shows that from a cold start the location $n^\ast$ satisfies
\[
    \frac1{2\beta h}\log\frac{\sqrt\alpha\,R_0}{\sqrt{d}}\ \lesssim\ n^\ast\ \lesssim\ \frac1{\alpha h}\log\big(\sqrt\alpha\,R_0\big).
\]
These bounds locate $n^\ast$ up to the factor $2\kappa\log(\sqrt\alpha R_0)/ \log(\sqrt{\alpha} R_0/\sqrt{d})$. The factor $\kappa$ arises because the lower bound uses the fastest contraction toward
$\xs$, at rate $1-\beta h$ per step, while the upper bound must wait for the slowest contraction, at rate $1-\alpha h$.

\subsection{Cutoff from any concentrated start}\label{sec: concentrated}
When the chain starts near the minimizer, its distance from the minimizer may not distinguish it from equilibrium, and we instead compare the widths $\E|X-\E X|^2$ of $\mu_n$ and $\pih$.

\begin{theorem}[ULA lower bound under quasi-isotropy]\label{thm: B}
    Under \cref{ass: V,ass: P}, consider ULA \eqref{eq: ULA} and let $\varepsilon\in(0,1)$. If
    \begin{equation}\label{eq: B condition}
        (1-c_0)\,(1-\alpha h)^{2n}>(\kappa-1)+\frac{8}{\sqrt{d\varepsilon}},
    \end{equation}
    then $\dist(\mu_n,\pih)>1-\varepsilon$. Consequently
    \begin{equation}\label{eq: B tmix}
        \mt(1-\varepsilon)\ge\frac1{4\alpha h}\log\frac{1-c_0}{(\kappa-1)+8/\sqrt{d\varepsilon}}.
    \end{equation}
\end{theorem}
The two terms on the right-hand side of \eqref{eq: B condition} are the anisotropy and the fluctuations.
The statistic is now $f(x)=\abs{x-\E X_n}^2$. Its mean is the width of $\mu_n$ under $\mu_n$ and at least the width of $\pih$ under $\pih$,
and its fluctuations are controlled through the Poincaré inequalities satisfied by $\mu_n$ and $\pih$.
The resulting variance estimates give the $d^{-1/2}$ fluctuation term in \eqref{eq: B condition}.

\emph{Other algorithms.} Gradient noise can widen $\mu_n$ and a projection can narrow $\pih$. Both reduce the gap between the widths on which the test relies, and must be controlled separately (see \cref{thm: B general,cor: B general}).

\begin{corollary}[ULA cutoff from concentrated starts]\label{cor: B}
    Consider, for each dimension $d$, ULA \eqref{eq: ULA} satisfying \cref{ass: V,ass: P}, with
    \[
        d\to\infty,\qquad\kappa\to1,\qquad c_0\le\bar c\ \text{ for some fixed }\bar c<1.
    \]
    Then there is cutoff toward $\pih$, even when the chain starts from the minimizer $\xs$.
\end{corollary}
The condition $\kappa\to1$ comes from the test, which compares the width of $\mu_n$, bounded from above using $\alpha$, with the width of $\pih$, bounded from below using $\beta$. The two bounds match only when $\kappa$ is close to $1$.
For Gaussian targets and deterministic starts, the condition can be relaxed to $\kappa=o(\log d)$ (see \cref{sec: gauss}).

\section{Application to Gaussian targets}\label{sec: gauss}
\Cref{cor: B} proves cutoff from the minimizer only when $\kappa\to1$, while \cref{fig: logistic}(b) suggests that this condition may not be necessary.
In this section we show that, for Gaussian targets, cutoff from the minimizer is characterized by a spectral quantity. In particular, if only $\kappa$ is known, $\kappa=o(\log d)$ is the weakest condition that guarantees cutoff.  

\begin{figure}[!t]
    \centering
    \includegraphics[width=0.85\textwidth]{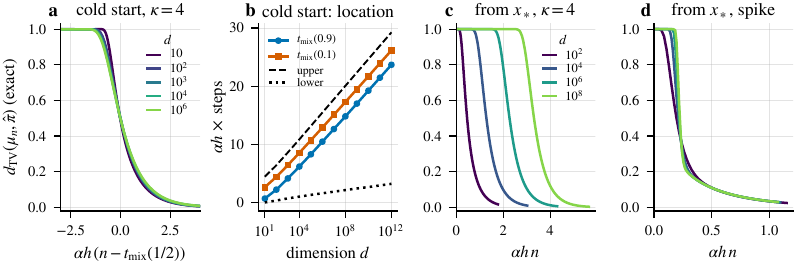}
    \caption{ULA on Gaussian targets, $h=0.1/\beta$, total variation evaluated numerically from the exact Gaussian laws.
    (a)~Cold start, eigenvalues of $H$ spread in $[\alpha,4\alpha]$: centred at $\mt(\frac12)$ and in the time scale $\alpha h n$, the curves approximately align, consistently with the uniform window bound (see \cref{thm: estimate of the optimal Poincaré constant}).
    (b)~Same setting: $\mt(0.9)$ and $\mt(0.1)$ lie between the lower and upper bounds of \cref{thm: A,thm: upper}.
    (c)~Start at $\xs$, same spectrum: cutoff (see \cref{thm: gauss}).
    (d)~Start at $\xs$, one eigenvalue $\alpha$ and $d-1$ eigenvalues $\alpha\log d$: no cutoff.}
    \label{fig: gauss}
\end{figure}

Let $V(x)=\frac12\inner{x-\xs}{H(x-\xs)}$, where $H$ is a symmetric positive definite matrix with eigenvalues $\alpha=\lambda_1\le\dots\le\lambda_d=\beta$, and let $h\beta\le\frac12$. ULA started at $X_0=\xs$ is a Gaussian autoregressive chain:
in the eigenbasis of $H$, the $i$-th coordinate $Y_n$ of $X_n-\xs$ satisfies $Y_{n+1}=(1-h\lambda_i)Y_n+\sqrt{2h}\,\xi_{n+1}$ and $Y_0=0$, so that
\[
    \Var(Y_n)=2h\sum_{k=0}^{n-1}(1-h\lambda_i)^{2k}=\sigma_i^2\big(1-v_i(n)\big),\qquad v_i(n):=(1-h\lambda_i)^{2n},
\]
where $\sigma_i^2=\frac{2}{\lambda_i(2-h\lambda_i)}$ is the variance of $\pih$ in that direction.
Thus the chain starts as a point mass, narrower than $\pih$, and $v_i(n)$ is the fraction of the stationary variance still missing in the $i$-th direction after $n$ steps. It decreases from $1$ to $0$, quickly in the fast directions and slowly in the slow ones.
After rescaling each coordinate by $\sigma_i$, $\mu_n$ and $\pih$ become $\bigotimes_i\mathcal N(0,1-v_i(n))$ and $\mathcal N(0,1)^{\otimes d}$. We write $v_i(n)=e^{-2nr_i}$, with $r_i:=-\log(1-h\lambda_i)$, and let
\[
    S(n):=\sum_{i=1}^dv_i(n)^2=\Tr(I-hH)^{4n},\qquad m(H):=\max_{1\le i\le d}\frac{\log\#\{j:\ r_j\le r_i\}}{4r_i}.
\]
This means that $k$ directions which relax at rate $r$ remain distinguishable from equilibrium up to a time of order $\frac{\log k}{4r}$, and $m(H)$ is the largest of these times over the groups of slowest directions.

\begin{theorem}[Gaussian targets]\label{thm: gauss}
    For ULA with a quadratic potential, started at $X_0=\xs$:
    \begin{enumerate}[label=(\roman*)]
        \item $1-e^{-S(n)/16}\le\dist(\mu_n,\pih)$ for every $n$, and $\dist(\mu_n,\pih)\le\frac12\sqrt{S(n)}$ as soon as $(1-h\alpha)^{2n}\le\frac12$;
        \item for each fixed $\varepsilon\in(0,\frac12)$, $\mt(\varepsilon)$ and $\mt(1-\varepsilon)$ equal $m(H)+O_\varepsilon\big(\frac{1+\log(1+h\alpha\,m(H))}{h\alpha}\big)$;
        \item as $d\to\infty$, there is cutoff if and only if $h\alpha\,m(H)\to\infty$. In this case $\mt(\varepsilon)=m(H)(1+o(1))$, and the profile is
        \[
            \sup_{n\ge0}\Big|\dist(\mu_n,\pih)-\Big(2\Phi\big(\sqrt{S(n)/8}\big)-1\Big)\Big|\longrightarrow0,
        \]
        where $\Phi$ is the distribution function of the standard normal law.
    \end{enumerate}
\end{theorem}

\begin{figure}[!t]
    \centering
    \includegraphics[width=0.9\textwidth]{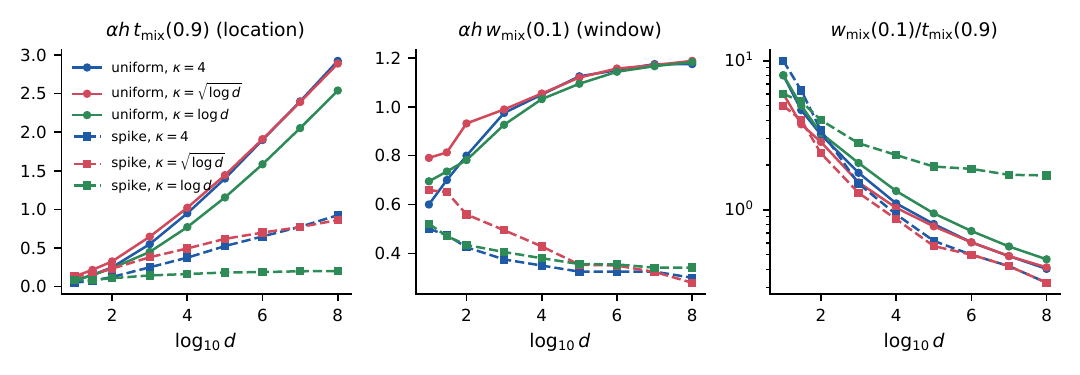}
    \caption{ULA on Gaussian targets started at $\xs$, $h=0.1/\beta$, total variation evaluated numerically from the exact Gaussian laws, $\kappa\in\{4,\sqrt{\log d},\log d\}$.
    Solid: eigenvalues of $H$ uniformly spaced in $[\alpha,\beta]$; dashed: one eigenvalue $\alpha$ and $d-1$ equal to $\beta$.
    Left to right: location $\alpha h\,\mt(0.9)$, window $\alpha h\,\mw(0.1)$, and their ratio, which tends to zero (cutoff) except for the dashed spectrum with $\kappa=\log d$.}
    \label{fig: gauss phase}
\end{figure}

Since $\frac{\log d}{8\kappa}\le h\alpha\,m(H)\le\frac{\log d}4$, there is cutoff from the minimizer as soon as $\kappa=o(\log d)$.
The condition on $\kappa$ alone cannot be improved. With $\kappa=\log d$ there is no cutoff if $H$ has one eigenvalue $\alpha$ and $d-1$ eigenvalues $\beta$, since then $h\alpha\,m(H)$ stays bounded (see \cref{fig: gauss}(d)), and there is cutoff if the eigenvalues are uniformly spaced in $[\alpha,\beta]$ (see \cref{fig: gauss phase}).

Finally, the same spectral condition $h\alpha\,m(H)\to\infty$ is sufficient for cutoff from every deterministic start. A mean shift preserves the lower bound $1-e^{-S(n)/16}$ on the TV distance (see \cref{prop: gauss any start}). In particular, $\kappa=o(\log d)$ gives cutoff from every deterministic start.

\emph{Location of the cutoff.} \Cref{thm: A,thm: upper} locate the cutoff from a cold start only up to a factor of order $\kappa$, and no bound that depends on the start only through $R_0$ can do better.
For a Gaussian target the mean of $\mu_n$ is $\xs+(I-hH)^n(x_0-\xs)$: a start along the slowest eigenvector of $H$ forgets its position at the rate $1-\alpha h$, and a start along the fastest one at the rate $1-\beta h$.
Accordingly, as $R_0\to\infty$ in fixed dimension with fixed step size, the mixing times from these two starts are, to leading order, $\frac{\log(\sqrt\alpha R_0)}{-\log(1-h\alpha)}$ and $\frac{\log(\sqrt\alpha R_0)}{-\log(1-h\beta)}$ (see \cref{app: exp gauss}). They differ by a factor of order $\kappa$, although both starts have the same $R_0$.
For the cold start shown in \cref{fig: gauss}(b), both $\mt(0.9)$ and $\mt(0.1)$ grow with a slope close to that of the upper bound of \cref{thm: upper}.

\section{Conclusion}\label{sec: conjecture}
For Gaussian targets started at the minimizer, the chain is narrower than $\pih$ in every eigendirection of $H$. Each direction contributes only a small variance deficit, but summed over many directions the deficit stays detectable for about $\log d$ relaxation times (see \cref{sec: gauss}).
For a general potential the Hessian varies with position, so there are no fixed eigendirections and this argument is only a heuristic.
We formulate the corresponding conjecture for deterministic starts.
\begin{conjecture}\label{conj}
    Consider, for each dimension $d$, ULA \eqref{eq: ULA} on $\R^d$ satisfying \cref{ass: V}, with a deterministic initial condition $X_0=x_{0,d}$, in particular $x_{0,d}=\xs$.
    If $d\to\infty$ and $\kappa=o(\log d)$, then there is cutoff in total variation toward $\pih$.
\end{conjecture}

Simulations of ULA started at the minimizer are consistent with the conjecture, both for logistic regression with $\kappa\approx2.4$ (see \cref{fig: logistic}(b,c)) and for non-Gaussian, non-separable ridge potentials with $\kappa\in\{2,5,10\}$ (see \cref{app: exp ridge}).
In both cases the time at which the empirical KS discrepancy between the chain and equilibrium drops grows roughly linearly in $\log d$, for $d$ up to $3000$.
Since the KS distance between the laws is a lower bound on total variation, these simulations suggest that the mixing time grows at least like $\log d$ in units of the relaxation time $1/(\alpha h)$.
Together with the window bound of order $1/(\alpha h)$, which is proved (see \cref{thm: estimate of the optimal Poincaré constant}), this is the cutoff mechanism predicted by the conjecture.

\bibliography{refs}

\clearpage
\appendix
\crefalias{section}{appendix}\crefalias{subsection}{appendix}\crefalias{subsubsection}{appendix}
\begin{center}
    {\Large\bfseries Appendix}
\end{center}
\vspace{1em}

\providecommand{\Cinf}{C_\infty}              %
\providecommand{\GP}{\Gamma_P}                %
\providecommand{\Lip}{\mathrm{Lip}}

\newenvironment{restatement}[1]{\par\medskip\noindent\textbf{#1.}\ \itshape\ignorespaces}{\par\medskip}

\section{Overview of the appendix and notation}\label{app: overview}

The main text states the results for ULA.
Here we state each result in its general form, for the four algorithms of \eqref{eq: catena}, and prove it.
The general statements involve some constants which measure the effect of the gradient noise and of the map $G$; they all vanish for ULA ($G=\Id$, $K=\R^d$, $V_\theta=V$),
and after each general statement we explain in a few lines how it reduces to the statement of the main text.
\vspace{3mm}
\paragraph{\textbf{Organization.}}
\begin{itemize}[leftmargin=*,itemsep=1pt]
    \item \Cref{app: overview}: notation (see \cref{app: constants}), and existence and uniqueness of the invariant measure $\pih$, with the convergence of the chain to it in total variation (see \cref{app: invariant measure}).
    \item \Cref{app: window}: the upper bound on the mixing window. \Cref{app: window discrete} bounds the window of a general discrete time Markov chain in terms of its discrete Poincaré gap, and \cref{app: window algorithms} bounds this gap for the four algorithms, using PABI.
    \item \Cref{app: cutoff in different regimes}: bounds on the mixing time, and cutoff.
    \begin{itemize}[leftmargin=*,itemsep=1pt]
        \item \Cref{app: common tools}: the constants that appear in the statements (see \cref{app: spill}), and a discrete Harnack inequality with the resulting upper bound on the mixing time (see \cref{app: upper}).
        \item \Cref{app: warm}: there is no cutoff from a warm start.
        \item \Cref{app: A}: lower bound on the mixing time and cutoff from a start far from the minimizer.
        \item \Cref{app: B}: lower bound on the mixing time and cutoff from any concentrated start, for quasi-isotropic potentials.
    \end{itemize}
    \item \Cref{app: exact profile in the Gaussian case and a conjecture}: Gaussian targets, with the exact location, the cutoff criterion and the profile (see \cref{app: gauss}).
    \item \Cref{app: experiments}: details of the numerical experiments, and additional experiments.
\end{itemize}
The following table lists, for each result of the main text, its general statement and where it is proved.

\begin{center}
\small
\begin{tabular}{@{}lll@{}}
\toprule
main text & general statement & proof\\ \midrule
--- & \cref{prop: spill} & \cref{app: spill}\\
\cref{thm: discrete universal bound on mixing window} & --- & \cref{app: window discrete}\\
\cref{thm: estimate of the optimal Poincaré constant} & \cref{thm: window general} & \cref{app: window algorithms}\\
--- & \cref{cor: criterion general} & \cref{app: window algorithms}\\
\cref{thm: A} & \cref{thm: A general} & \cref{app: A}\\
\cref{cor: A} & \cref{cor: A general} & \cref{app: A}\\
\cref{thm: B} & \cref{thm: B general} & \cref{app: B}\\
\cref{cor: B} & \cref{cor: B general} & \cref{app: B}\\
\cref{thm: upper} & \cref{thm: upper general} & \cref{app: upper}\\
--- & \cref{prop: warm} & \cref{app: warm}\\
\cref{thm: gauss} & \cref{prop: gauss sandwich,thm: gauss location,thm: gauss criterion,thm: gauss profile} & \cref{app: gauss}\\
--- & \cref{prop: gauss any start} & \cref{app: gauss}\\ \bottomrule
\end{tabular}
\end{center}

\subsection{Notation}\label{app: constants}

$\abs{\cdot}$ is the Euclidean norm, $\norm{\cdot}$ the operator norm of a matrix, $\gamma_d=\mathcal N(0,I_d)$ the standard Gaussian measure on $\R^d$.
For a Lipschitz function $f$ on $K$ we write $\Lip(f)$ for its Lipschitz constant and $\abs{\nabla f}(x):=\limsup_{y\to x,\,y\in K}\abs{f(y)-f(x)}/\abs{y-x}$ for its
local slope, which coincides with the norm of the gradient where $f$ is differentiable; this is the meaning of $\abs{\nabla f}$ in \cref{ass: P general}.
For a probability measure $\nu$, $\CP(\nu)$ denotes the smallest constant $C$ such that $\Var_\nu(f)\le C\,\E_\nu\abs{\nabla f}^2$ for every Lipschitz $f$.
$\mathcal P (K)$ is the set of probability measures on $K$,
$\mathcal P_2(K)$ is the set of probability measures on $K$ with finite second moment, and $\Wass$ the quadratic Wasserstein distance.

For the general update \eqref{eq: catena}, the minibatches $(\theta_n)$ are i.i.d., the noises $(\xi_n)$ are i.i.d. standard Gaussian, and $X_0$, $(\theta_n)$ and $(\xi_n)$ are independent.
We use the following hypotheses, which extend the ULA assumptions of the main text to random potentials and a map $G$.

\begin{assumption}[Potentials for the general algorithms]\label{ass: V general}
    For all $\theta$, $V_\theta$ is $C^2$ in a neighbourhood of $K$ and
    $\alpha I_d\preceq\nabla^2V_\theta\preceq\beta I_d$ on $K$, for some $0<\alpha\le\beta$.
    We write $\kappa:=\beta/\alpha$ and assume $0<h\le1/(2\beta)$.
\end{assumption}

\begin{assumption}[Map]\label{ass: G}
    $K\subseteq\R^d$ is nonempty, closed and convex, and $G:\R^d\to K$ is $1$-Lipschitz and does not depend on $\theta$.
\end{assumption}

\begin{assumption}[General initial condition]\label{ass: P general}
    $X_0\in K$ almost surely, and $\mu_0$ satisfies a Poincaré inequality with constant $c_0/\alpha$, for some $c_0\in[0,1]$:
    for every Lipschitz $f:K\to\R$,
    $\Var_{\mu_0}(f)\le(c_0/\alpha)\,\E_{\mu_0}\abs{\nabla f}^2$, with the local slope defined above.
\end{assumption}

With $G=\Id$ we recover ULA and SGLD. With $G=\Pi_K$, the Euclidean projection onto $K$, we obtain projected Langevin algorithms for convex supports
\cite{BubeckEldanLehec2018,AltschulerTalwar2023}, as well as the noisy projected gradient methods studied in differential privacy
\cite{FeldmanMironovTalwarThakurta2018,AltschulerTalwar2022}. Coordinate-wise clipping and Euclidean norm constraints correspond to projections onto a box and a ball, respectively.
The framework also permits proximal maps of convex functions, as used in proximal Langevin algorithms \cite{Pereyra2016}; for such maps the results concern their own invariant laws, and the intended target depends on the choice of $G$.
We only require $G$ to take values in $K$, and use projection geometry when controlling its effect on the lower bounds (see \cref{prop: spill}).
Renormalisation onto a sphere is not covered, since it is not $1$-Lipschitz.

We write the update \eqref{eq: catena} as
\[
    X_{n+1}=G\big(T_{\theta_n}(X_n)+\sigma\xi_n\big),\qquad T_\theta(x):=x-h\nabla V_\theta(x),\qquad \sigma:=\sqrt{2h},
\]
The minibatches take values in a measurable space $\Theta$ and have law $\mathfrak m$, and $\bar V:=\int V_\theta\,\mathfrak m(d\theta)$.
We define $\bar T:=\Id-h\nabla\bar V$. 
The Markov kernel of the chain is
\begin{equation}\label{eq: Markov kernel}
        Pf(x)=\int_\Theta\int_{\R^d}f\big(G(T_\theta(x)+\sigma z)\big)\,\gamma_d(dz)\,\mathfrak m(d\theta).  
\end{equation}
We write $P(x,A):=P \mathbf{1}_A (x)$ for the probability that the chain starting at $x$ enters the set $A$ after one step, and $\mu P:=\int P(x,\cdot)\,\mu(dx)$ for the law after one step from $X_0\sim\mu$.
The results of the main text are stated for ULA. For SGLD and projected SGLD some of them also need a bound on the gradient noise.
\begin{assumption}[Bounded gradient noise]\label{ass: noise}
    There exists $M\ge0$ such that, for all $x\in K$ and all $\theta,\theta'$, we have $\abs{\nabla V_\theta(x) - \nabla V_{\theta'}(x)} \leq 2M$.
\end{assumption}
\Cref{ass: noise} is trivially true for ULA and projected ULA ($M=0$). For SGLD it depends on the model.
\begin{itemize}[leftmargin=*,itemsep=1pt]
    \item \emph{Logistic regression} is covered, even on $K=\R^d$. For $N$ data points with features $a_i$ and labels $y_i\in\{\pm1\}$, minibatches of size $B$ and
    $V_\theta(w)=\frac12\abs w^2+\frac NB\sum_{i\in\theta}\log(1+e^{-y_i\inner{a_i}{w}})$, the quadratic term cancels in $\nabla V_\theta-\nabla V_{\theta'}$ and the gradient of the $i$-th logistic term has norm at most $\abs{a_i}$.
    Hence the assumption holds with $M=N\max_i\abs{a_i}$. This constant is finite for a fixed data set, but it can grow with $N$ and $d$: the cutoff results also require $\sup_d\eta<\infty$ in \cref{thm: window general}, which restricts the step size.
    \item \emph{Linear regression} is in general not covered on $K=\R^d$: the gradient noise is affine in $w$, hence unbounded unless all minibatches have the same Gram matrix (see \cref{app: exp sgld}).
    \item If $K$ is bounded and the family of continuous gradients is finite, the assumption always holds, so that projected SGLD for linear regression on a bounded set is covered. In this sense the constraint helps.
\end{itemize}
For SGLD and projected SGLD, it is used to bound the window (see \cref{thm: window general}) and in the lower bound for quasi-isotropic potentials (see \cref{thm: B general}); the lower bound from a cold start and the upper bound on the mixing time (see \cref{thm: A general,thm: upper general}) do not need it, so they also hold when the gradient noise is unbounded.

In addition to the hypotheses specified in each result, we use the following technical conditions for the general algorithms.

\begin{assumption}[Technical conditions]\label{ass: technical}
    \emph{(i)} The maps $(\theta,x)\mapsto\nabla V_\theta(x)$ and $(\theta,x)\mapsto\nabla^2V_\theta(x)$ are measurable, and there is an open set $U\supseteq K$ on which every $V_\theta$ is $C^2$ with
    $\sup_\theta\sup_{x\in U}\norm{\nabla^2V_\theta(x)}<\infty$ and $\sup_\theta\abs{\nabla V_\theta(x_0)}<\infty$ for some $x_0\in K$.
    \emph{(ii)} $\mu_0$ has finite second moment.
\end{assumption}
Condition (i) permits differentiation under the average in $\theta$ and guarantees finite moments. Under \cref{ass: V general}, it holds when $\theta$ takes finitely many values, as for minibatches of a finite data set.
When $K=\R^d$, the Hessian bound follows from \cref{ass: V general}, but the uniform bound on $\nabla V_\theta(x_0)$ must still be imposed for an infinite family of potentials.
Condition (ii) follows from \cref{ass: P general}, using bounded truncations of the $1$-Lipschitz function $x\mapsto\abs x$. In particular, both conditions hold for ULA under \cref{ass: V,ass: P}, the assumptions of the main text.

We define
\[
    L:=1-\alpha h,\qquad \ell:=1-\beta h .
\]
Since $h\beta\le\frac12$, we have $\frac12\le\ell\le L<1$. By \cref{ass: V general}, for every $\theta$ the map $T_\theta$ is $L$-Lipschitz and $\ell$-co-Lipschitz on $K$, i.e.
\begin{equation*}
    \ell\,\abs{x-y}\le\abs{T_\theta(x)-T_\theta(y)}\le L\,\abs{x-y}\qquad\text{for all }x,y\in K,
\end{equation*}
since $DT_\theta=I-h\nabla^2V_\theta$ is symmetric with eigenvalues in $[\ell,L]$ on the convex set $K$. Since $G$ is $1$-Lipschitz, the one-step map $x\mapsto G(T_\theta(x)+\sigma z)$ is also $L$-Lipschitz on $K$, for every $z\in\R^d$.
The unprojected gradient step therefore contracts distances by a factor between $\ell$ and $L$.
The upper contraction bound remains valid after applying $G$ and governs convergence and the window. The co-Lipschitz bound need not survive the map $G$; its effect on the lower bounds is quantified by the correction terms introduced in \cref{app: spill,app: B}.
We shall also use $\alpha h\le\log\frac1L\le2\alpha h$ and $\beta h\le\log\frac1\ell\le2\beta h$, which follow from $x\le\log\frac1{1-x}\le2x$ for $x\in[0,\frac12]$.

\subsection{The invariant measure}\label{app: invariant measure}

We prove the existence and uniqueness of the invariant measure $\pih$ of the chain.
Two copies of the chain driven by the same minibatches and the same Gaussian noises are called \emph{synchronously coupled}.

\begin{lemma}[Invariant measure]\label{lem: invariant measure}
    Under \cref{ass: V general,ass: G,ass: technical}, the kernel $P$ maps $\mathcal P_2(K)$ into itself, and for all $\mu,\nu\in\mathcal P_2(K)$
    \[
        W_2(\mu P,\nu P)\le L\,W_2(\mu,\nu),\qquad \dist(\mu P,\nu P)\le\frac{L}{\sqrt{2\pi}\,\sigma}\,W_2(\mu,\nu).
    \]
    Consequently, the chain has a unique invariant probability measure $\pih$ on $K$, which belongs to $\mathcal P_2(K)$, and for every $\mu_0\in\mathcal P_2(K)$ and $n\ge1$
    \[
        W_2(\mu_n,\pih)\le L^n\,W_2(\mu_0,\pih),\qquad \dist(\mu_n,\pih)\le\frac{L^n}{\sqrt{2\pi}\,\sigma}\,W_2(\mu_0,\pih).
    \]
\end{lemma}

\begin{proof}
    \emph{Contraction in $W_2$.}
    Let $(X_0,Y_0)$ be an optimal coupling of $\mu$ and $\nu$, and let $X_1,Y_1$ be obtained by one synchronously coupled step.
    For every $\theta$ and $z$, the one-step map $x\mapsto G(T_\theta(x)+\sigma z)$ is $L$-Lipschitz on $K$, so $\abs{X_1-Y_1}\le L\abs{X_0-Y_0}$ and
    \[
        W_2(\mu P, \nu P) \le \E\big[\abs{X_1 - Y_1}^2\big]^{1/2} \le L\,\E\big[\abs{X_0 - Y_0}^2\big]^{1/2} = L\,W_2(\mu, \nu).
    \]
    This shows the contraction in $W_2$.

    \emph{$P$ preserves $\mathcal P_2(K)$.}
    Let $x_0\in K$ be as in \cref{ass: technical}(i). For $x\in K$, $\theta\in\Theta$ and $z\in\R^d$, we have that
    \begin{align*}
        \abs{G(T_\theta(x) + \sigma z) - x_0} &\le \abs{G(T_\theta(x) + \sigma z) - G(T_\theta(x))} + \abs{G(T_\theta(x)) - G(T_\theta(x_0))}\\
        &\quad + \abs{G(T_\theta(x_0)) - G(x_0)} + \abs{G(x_0) - x_0}.
    \end{align*}
    Since $G$ is $1$-Lipschitz and $G\circ T_\theta$ is $L$-Lipschitz on $K$, the right-hand side is at most
    $\sigma\abs z+L\abs{x-x_0}+A$, where $A:=\sup_\theta h\abs{\nabla V_\theta(x_0)}+\abs{G(x_0)-x_0}<\infty$ by \cref{ass: technical}(i).
    Hence, if $X_0\sim\mu\in\mathcal P_2(K)$ and $X_1$ is obtained by one step,
    \[
        \E\abs{X_1 - x_0}^2 \le 3\big(\sigma^2d + L^2\,\E\abs{X_0 - x_0}^2 + A^2\big)<\infty,
    \]
    that is, $\mu P \in \mathcal P_2(K)$.

    \emph{Contraction in total variation.}
    We first compare the laws after one step from two fixed points $x,y\in K$, and then average over the minibatches and over the initial distributions.
    For $\theta\in\Theta$, let $P_\theta(x,\cdot)$ be the law of $G(T_\theta(x)+\sigma\xi)$ with $\xi\sim\gamma_d$, that is, the image under $G$ of $\mathcal N(T_\theta(x),\sigma^2I_d)$; thus $P(x,\cdot)=\E_\theta\,P_\theta(x,\cdot)$.
    Two Gaussian measures with covariance $\sigma^2I_d$ and means $a,b$ are at total variation distance $2\Phi\big(\frac{\abs{a-b}}{2\sigma}\big)-1\le\frac{\abs{a-b}}{\sqrt{2\pi}\,\sigma}$, where $\Phi$ is the standard Gaussian distribution function, and taking the image under $G$ does not increase this distance. Since $T_\theta$ is $L$-Lipschitz,
    \[
        \dist\big(P_\theta(x,\cdot),P_\theta(y,\cdot)\big)\le\frac{\abs{T_\theta(x)-T_\theta(y)}}{\sqrt{2\pi}\,\sigma}\le\frac{L\,\abs{x-y}}{\sqrt{2\pi}\,\sigma}.
    \]
    The minibatch $\theta$ has the same law whatever the starting point, so $P(x,\cdot)-P(y,\cdot)=\E_\theta\big[P_\theta(x,\cdot)-P_\theta(y,\cdot)\big]$, and by the convexity of the total variation distance
    \[
        \dist\big(P(x,\cdot),P(y,\cdot)\big)\le\E_\theta\,\dist\big(P_\theta(x,\cdot),P_\theta(y,\cdot)\big)\le\frac{L\,\abs{x-y}}{\sqrt{2\pi}\,\sigma}.
    \]
    Finally, let $\pi$ be an optimal coupling of $\mu$ and $\nu$ for $W_2$. Then
    \[
        \mu P=\int P(x,\cdot)\,\pi(dx,dy),\qquad \nu P=\int P(y,\cdot)\,\pi(dx,dy),
    \]
    so that, for every measurable $A\subseteq K$,
    \begin{align*}
        \abs{\mu P(A)-\nu P(A)}&\le\int\abs{P(x,A)-P(y,A)}\,\pi(dx,dy)\le\int\dist\big(P(x,\cdot),P(y,\cdot)\big)\,\pi(dx,dy)\\
        &\le\frac{L}{\sqrt{2\pi}\,\sigma}\int\abs{x-y}\,\pi(dx,dy)\le\frac{L}{\sqrt{2\pi}\,\sigma}\,W_2(\mu,\nu),
    \end{align*}
    where the last step is the Cauchy--Schwarz inequality $\int\abs{x-y}\,d\pi\le\big(\int\abs{x-y}^2\,d\pi\big)^{1/2}=W_2(\mu,\nu)$. Taking the supremum over $A$ gives the bound on $\dist(\mu P,\nu P)$.

    \emph{Existence and convergence.}
    Since $K$ is closed, $(\mathcal P_2(K),W_2)$ is a complete metric space, and $P$ is a contraction on it because $L<1$.
    By the Banach fixed point theorem, $P$ has a unique fixed point $\pih\in\mathcal P_2(K)$, and $W_2(\mu_n,\pih)\le L^nW_2(\mu_0,\pih)$.
    For $n\ge1$, the contraction in total variation, applied with $\mu=\mu_{n-1}$ and $\nu=\pih=\pih P$, gives
    \[
        \dist(\mu_n,\pih)\le\frac{L}{\sqrt{2\pi}\,\sigma}\,W_2(\mu_{n-1},\pih)\le\frac{L^n}{\sqrt{2\pi}\,\sigma}\,W_2(\mu_0,\pih).
    \]

    \emph{Uniqueness among all probability measures on $K$.}
    Let $\pi'$ be an invariant probability measure on $K$, not necessarily in $\mathcal P_2(K)$.
    Let $X_0\sim\pi'$ and $Y_0\sim\pih$ be independent, and run the two chains synchronously, so that $X_n\sim\pi'$, $Y_n\sim\pih$ and $\abs{X_n-Y_n}\le L^n\abs{X_0-Y_0}$.
    For every $1$-Lipschitz $f$ with $\abs f\le1$,
    \[
        \Big|\int f\,d\pi'-\int f\,d\pih\Big|\le\E\min\{2,L^n\abs{X_0-Y_0}\}\xrightarrow[n\to\infty]{}0
    \]
    by dominated convergence, hence $\pi'=\pih$.
\end{proof}

\section{The upper bound on the mixing window}\label{app: window}

In this section we prove \cref{thm: discrete universal bound on mixing window,thm: estimate of the optimal Poincaré constant}.
In \cref{app: window discrete} we adapt to discrete time the argument of \citet{PedrottiSalez_LocalProductCondition}, which bounds the window in terms of the
discrete Poincaré gap $\gamma_\star$ of \cref{def: discrete}. In \cref{app: window algorithms} we bound $\gamma_\star$ from below for the algorithms we consider, using
the Privacy Amplification by Iteration technique (PABI) \cite{FeldmanMironovTalwarThakurta2018,AltschulerTalwar2023}.

\subsection{A general upper bound on the mixing window}\label{app: window discrete}

Throughout this subsection, $P$ is a Markov kernel on a measurable space $\mathbb X$, $\mathcal A$ is the class of bounded measurable functions on $\mathbb X$.
In this section, we give a universal upper bound on the mixing window, which is an adaptation
to discrete time processes of the proof of the upper bound for the mixing window
for continuous time processes given by \citet{PedrottiSalez_LocalProductCondition}.
The proof of Pedrotti and Salez relies on the $\Gamma$-calculus for continuous time Markov semigroups (cf. \cite{BakryGentilLedoux2014}). A cornerstone identity in
the $\Gamma$-calculus is the following: 
\begin{equation}\label{eq: continuous carré identity}
    P_t(f^2)-(P_tf)^2=2\int_0^tP_s\big(\Gamma P_{t-s}f\big)\,ds .
\end{equation}

\noindent We recall here our definition of the discrete carré du champ.

\begin{definition}\label{def: discrete carré du champ}
    Let $P$ be a Markov kernel on a state space $\mathbb{X}$ and $\mathcal A$ the class of bounded measurable functions on $\mathbb X$.
    The \emph{discrete carré du champ} is
    \begin{equation*}
        \Gamma_P(f)(x) := \frac{1}{2} \big(P(f^2)(x) - (Pf(x))^2\big)= \frac{1}{2} \Var \big(f(X_1) \mid X_0 = x\big),\qquad f\in\mathcal A.
    \end{equation*}
\end{definition}

\noindent To motivate our definition of the discrete carré du champ, we observe
that it satisfies an identity analogous to \eqref{eq: continuous carré identity}.

\begin{lemma}\label{lem: discrete cornerstone}
    For every $f\in\mathcal A$ and $n\ge1$,
    \begin{equation*}
        P^n(f^2)-(P^nf)^2=2\sum_{j=0}^{n-1}P^j\,\Gamma_P\big(P^{n-1-j}f\big).
    \end{equation*}
\end{lemma}

\begin{proof}
    For $0\le j\le n-1$, by the definition of $\Gamma_P$ applied to $P^{n-1-j}f$,
    \[
        \begin{aligned}
            P^{j+1}\big((P^{n-1-j}f)^2\big)-P^j\big((P^{n-j}f)^2\big)&=P^j\Big[P\big((P^{n-1-j}f)^2\big)-\big(P(P^{n-1-j}f)\big)^2\Big]\\
            &=2P^j\,\Gamma_P\big(P^{n-1-j}f\big).
        \end{aligned}
    \]
    Summing over $j$, the left-hand side telescopes to $P^n(f^2)-(P^nf)^2$.
\end{proof}

We recall here also the definition of the discrete Poincaré gap.

\begin{definition}\label{eq: discrete Poincaré constant}
     For a probability measure $\nu$, the \emph{discrete Poincaré gap} $\gamma_P(\nu)$ is the largest $\gamma\in[0,1/2]$ such that
    \[
        \gamma\, \Var_{\nu P} (f) \leq  \int \Gamma_P(f) \, d\nu \qquad \text{for all } f \in \mathcal{A}.
    \]
    Given a Markov process $(X_n)_{n \ge0}$ with kernel $P$, laws $\mu_n$ and invariant measure $\pih$,
    we set $\gamma_\star := \min\big\{\inf_{n \geq 0} \gamma_P(\mu_n),\,\gamma_P(\pih)\big\}$, and we call this 
    quantity the \emph{discrete Poincaré gap of the process}.
\end{definition}

\noindent Note that, compared with the continuous time Poincaré inequality, in the definition of $\gamma_P(\nu)$ the measure on the left-hand side is shifted by one step.
The restriction $\gamma\le1/2$ fixes the convention when $\nu P$ is a Dirac measure; otherwise it follows from the variance decomposition below.
In continuous time, a Poincaré inequality for the invariant measure $\pi$ with constant $C$ implies the exponential decay of the variance along the semigroup,
$\Var_\pi(P_tf)\le e^{-2t/C}\Var_\pi(f)$. The discrete gap gives the analogous decay.

\begin{lemma}[Variance decomposition]\label{lem: variance decomposition}
    For every probability measure $\nu$ on $\mathbb X$ and every $f\in\mathcal A$,
    \begin{equation}\label{eq: variance decomposition}
        \Var_{\nu P}(f)=\Var_\nu(Pf)+2\int\Gamma_P(f)\,d\nu .
    \end{equation}
    Consequently,
    \[
        \Var_\nu(Pf)\le\big(1-2\gamma_P(\nu)\big)\Var_{\nu P}(f).
    \]
    In particular, if $\pi$ is invariant, $\Var_\pi(Pf)\le(1-2\gamma_P(\pi))\Var_\pi(f)$.
\end{lemma}

\begin{proof}
    Since $\int g\,d(\nu P)=\int Pg\,d\nu$,
    \begin{align*}
        \Var_{\nu P}(f)&=\int P(f^2)\,d\nu-\Big(\int Pf\,d\nu\Big)^2\\
        &=\underbrace{\int(Pf)^2\,d\nu-\Big(\int Pf\,d\nu\Big)^2}_{\Var_\nu(Pf)}+\underbrace{\int\big(P(f^2)-(Pf)^2\big)\,d\nu}_{2\int\Gamma_P(f)\,d\nu}.
    \end{align*}
    Therefore, by definition of $\gamma_P(\nu)$, we have that
    \begin{equation*}
        \textup{Var}_{\nu}(P f) = \textup{Var}_{\nu P}(f) - 2 \int \Gamma_P(f) \, d\nu \leq (1 - 2 \gamma_P(\nu)) \textup{Var}_{\nu P}(f).
    \end{equation*}
\end{proof}

From now on, $(X_n)_{n\ge0}$ is a Markov process with kernel $P$, laws $\mu_n$ and invariant measure $\pih$.
Since $\gamma_\star$ only controls the gaps at the measures $\mu_m$ and $\pih$, the decay can be iterated only along the orbit and at equilibrium.

\begin{corollary}\label{cor: multiple steps decay of variance}
    For every $f\in\mathcal A$ and $m,n\ge0$,
    \[
        \Var_{\mu_m}(P^nf)\le(1-2\gamma_\star)^n\,\Var_{\mu_{m+n}}(f),\qquad\Var_{\pih}(P^nf)\le(1-2\gamma_\star)^n\,\Var_{\pih}(f).
    \]
\end{corollary}

\begin{proof}
    By \cref{lem: variance decomposition} applied with $\nu=\mu_m$ to the function $P^{n-1}f\in\mathcal A$, and since $\mu_mP=\mu_{m+1}$ and $\gamma_P(\mu_m)\ge\gamma_\star$,
    \[
        \Var_{\mu_m}(P^nf)\le(1-2\gamma_\star)\,\Var_{\mu_{m+1}}(P^{n-1}f).
    \]
    The first claim follows by induction on $n$. The second one is proved in the same way, with $\pih$ in place of every $\mu_k$.
\end{proof}

\begin{lemma}[Local decay of $\chi^2$]\label{lem: local exponential decay discrete}
    Let $\mu\in\{\mu_m:m\ge0\}\cup\{\pih\}$, and let $\nu$ be a probability measure with $\nu\ll\mu$ and $\frac{d\nu}{d\mu}$ bounded. Then, for every $n\ge0$,
    \[
        \chi^2(\nu P^n\|\mu P^n)\le(1-2\gamma_\star)^n\,\chi^2(\nu\|\mu).
    \]
\end{lemma}

\begin{proof}
    Let us suppose that $\chi^2(\nu \| \mu)$ is finite, otherwise the claim is trivial.
    Let $c:=\norm{d\nu/d\mu}_\infty$. Since $\nu\le c\,\mu$, also $\nu P^n\le c\,\mu P^n$, so $f:=\frac{d(\nu P^n)}{d(\mu P^n)}$ exists and $0\le f\le c$; in particular $f\in\mathcal A$.
    Since $\int f\,d(\mu P^n)=1$,
    \begin{align*}
        \chi^2(\nu P^n \| \mu P^n) &= \textup{Var}_{\mu P^n}(f) = \int f^2 \, d (\mu P^n) - \left( \int f \, d (\mu P^n) \right)^2 \\
        &= \int f \, d (\nu P^n) - \int f \, d (\mu P^n) = \int P^n f \, d \nu - \int P^n f \, d \mu. 
    \end{align*}
    Writing $g:=\frac{d\nu}{d\mu}$, the right-hand side is $\int\big(P^nf-\int P^nf\,d\mu\big)(g-1)\,d\mu$, so by the Cauchy--Schwarz inequality and \cref{cor: multiple steps decay of variance}
    (note that $\mu P^n=\mu_{m+n}$ if $\mu=\mu_m$, and $\mu P^n=\pih$ if $\mu=\pih$),
    \begin{align*}
        \chi^2(\nu P^n\|\mu P^n)^2& \leq \left(\int \left(P^n f - \int P^n f d \mu\right)^2 \,d \mu\right) \, \left( \int (g-1)^2\,  d\mu\right)\\
        &= \Var_\mu(P^nf)\,\chi^2(\nu\|\mu) \\
        & \le(1-2\gamma_\star)^n\,\Var_{\mu P^n}(f)\,\chi^2(\nu\|\mu)\\
        &=(1-2\gamma_\star)^n\,\chi^2(\nu P^n\|\mu P^n)\,\chi^2(\nu\|\mu).
    \end{align*}
    If $\chi^2(\nu P^n\|\mu P^n)=0$ there is nothing to prove; otherwise we divide by it and obtain the desired inequality.
\end{proof}

The last ingredient is the following lemma, which we borrow from \cite{PedrottiSalez_TransportApproach}.

\begin{lemma}[Interpolation]\label{lemma: interpolation}
    Let $\mu,\pi$ be probability measures with $\dist(\mu,\pi)<1$. There exists a probability measure $\nu$, absolutely continuous with respect to both $\mu$ and $\pi$, such that
    \[
        \Big\|\frac{d\nu}{d\mu}\Big\|_\infty\lor\Big\|\frac{d\nu}{d\pi}\Big\|_\infty\le\frac1{1-\dist(\mu,\pi)}.
    \]
\end{lemma}

\noindent We can finally prove our universal bound on the mixing window. 

\begin{theorem}[Window of a discrete time process]\label{thm: universal bound on mixing window for discrete processes}
    For a discrete time Markov process whose laws converge in total variation to $\pih$, with $\gamma_\star>0$, and any $0 < \varepsilon < 1/2$,
    \begin{equation*}
        \mw(\varepsilon) \leq \left\lceil \frac{3}{2 \gamma_\star} \log \frac{1}{\varepsilon} \right\rceil.
    \end{equation*}
\end{theorem}

\begin{proof}
    Fix $\varepsilon\in(0,\frac12)$ and let $n_0:=\mt(1-\varepsilon)<\infty$. Since $\dist(\mu_{n_0},\pih)\le1-\varepsilon$, by \cref{lemma: interpolation}
    there is a probability measure $\nu$ whose densities with respect to $\mu_{n_0}$ and $\pih$ are bounded by $\frac1\varepsilon$. Hence
    \[
        \chi^2(\nu\|\pih)=\int\Big(\frac{d\nu}{d\pih}\Big)^2d\pih-1\le\frac1\varepsilon,\qquad\text{and similarly}\qquad\chi^2(\nu\|\mu_{n_0})\le\frac1\varepsilon .
    \]
    By \cref{lem: local exponential decay discrete}, applied with $\mu=\pih$ and with $\mu=\mu_{n_0}$, for every $n\ge0$
    \[
        \chi^2(\nu P^n\|\pih)\lor\chi^2(\nu P^n\|\mu_{n_0+n})\le\frac{(1-2\gamma_\star)^n}{\varepsilon}.
    \]
    Since $\dist(\rho,\rho')\le\frac12\sqrt{\chi^2(\rho\|\rho')}$ by the Cauchy--Schwarz inequality, the triangle inequality gives
    \[
        \dist(\mu_{n_0+n},\pih)\le\dist(\mu_{n_0+n},\nu P^n)+\dist(\nu P^n,\pih)\le\frac{(1-2\gamma_\star)^{n/2}}{\sqrt\varepsilon}\le\frac{e^{-\gamma_\star n}}{\sqrt\varepsilon},
    \]
    where we used $1-x\le e^{-x}$. For $n:=\big\lceil\frac{3}{2\gamma_\star}\log\frac1\varepsilon\big\rceil$ the right-hand side is at most $\varepsilon$, so
    $\mt(\varepsilon)\le n_0+n$, that is, $\mw(\varepsilon)\le n$.
\end{proof}

\subsection{The discrete Poincaré gap of the algorithms}\label{app: window algorithms}

We now come back to the algorithms \eqref{eq: catena}, with the kernel $P$ of \cref{app: constants}. 
To give an upper bound on the mixing window for these processes, we want to
apply the general upper bound we just proved. In order to do this, we need to 
estimate the constant $\gamma_\star$ for these processes. 

\begin{theorem}[General form of \cref{thm: estimate of the optimal Poincaré constant}]\label{thm: window general}
    Let $M$ be the constant of \cref{ass: noise}, and set
    \[
        \eta:=hM^2e^{2hM^2}\Big(3+\log\frac1{1-L^2}\Big)\le hM^2e^{2hM^2}\Big(3+\log\frac1{\alpha h}\Big).
    \]
    Under \cref{ass: V general,ass: G,ass: noise,ass: P general,ass: technical},
    the Poincaré gap of the processes \eqref{eq: catena} satisfies
    \begin{equation*}
        \gamma_\star \geq \frac{1 - L^2}{2(1+\eta L^2)} \geq \frac{h\alpha}{2(1+\eta)}.
    \end{equation*}
    Therefore, the mixing window of the algorithms we consider satisfies the bound
    \begin{equation*}
        w_{\mathrm{mix}}(\varepsilon) \leq \left\lceil \frac{3(1+\eta)}{h\alpha} \log \frac{1}{\varepsilon} \right\rceil.
    \end{equation*}
\end{theorem}

For ULA and projected ULA, $\eta=0$ and we recover the first part of \cref{thm: estimate of the optimal Poincaré constant}.

\begin{remark}[Continuous-time limit]\label{rem: window continuous limit}
    For ULA, $\eta=0$ and \cref{thm: window general} gives $\gamma_\star\ge\frac{1-L^2}2=\frac{\alpha h(2-\alpha h)}2$, hence $\mw(\varepsilon)\le\big\lceil\frac{3}{\alpha h(2-\alpha h)}\log\frac1\varepsilon\big\rceil$.
    Since $n$ steps of ULA correspond to the time $nh$ of the Langevin diffusion $dY_t=-\nabla V(Y_t)\,dt+\sqrt2\,dB_t$, the window in units of time satisfies
    \[
        h\,\mw(\varepsilon)\le\frac{3}{\alpha(2-\alpha h)}\log\frac1\varepsilon+h\ \xrightarrow[h\to0]{}\ \frac{3}{2\alpha}\log\frac1\varepsilon .
    \]
    The limit is the bound of \cite{PedrottiSalez_LocalProductCondition} for the diffusion: if $\mu_0$ satisfies a Poincaré inequality with constant at most $\frac1\alpha$, then by the Bakry--Émery criterion so does $\Law(Y_t)$ for every $t\ge0$,
    so that $C_\star\le\frac1\alpha$ and their bound reads $\frac32C_\star\log\frac1\varepsilon\le\frac{3}{2\alpha}\log\frac1\varepsilon$.
    Hence the discretization costs nothing in the limit: the factor $2$ between $\frac3{\alpha h}$ in \cref{thm: estimate of the optimal Poincaré constant} and the limit only comes from the simplification $1-L^2\ge\alpha h$.
    The same comparison holds for projected ULA and the Langevin diffusion reflected at the boundary of $K$, since the Bakry--Émery criterion holds on convex domains.
\end{remark}

\begin{corollary}[Cutoff criterion]\label{cor: criterion general}
    Consider, for each dimension $d$, one of the algorithms \eqref{eq: catena} satisfying \cref{ass: V general,ass: G,ass: noise,ass: P general,ass: technical}, with $\sup_d\eta<\infty$.
    If $\alpha h\,\mt(1-\varepsilon)\to\infty$ for every $\varepsilon\in(0,\frac12)$, then there is cutoff, with window $\mw(\varepsilon)=O\big(\frac1{\alpha h}\log\frac1\varepsilon\big)$.
\end{corollary}

\begin{proof}
    By \cref{thm: window general}, $\alpha h\,\mw(\varepsilon)\le3(1+\sup\eta)\log\frac1\varepsilon+\alpha h$, which is bounded.
    Hence 
    \[\frac{\mw(\varepsilon)}{\mt(1-\varepsilon)}\to0.\]
\end{proof}

The proof of \cref{thm: window general} has two steps. First, for any measure $\nu$ on $K$ we bound the discrete gap $\gamma_P(\nu)$ in terms of the Euclidean Poincaré constant $\CP(\nu)$
(see \cref{prop: estimate of the discrete Poincaré constant}); then we bound $\CP(\mu_n)$ and $\CP(\pih)$ (see \cref{prop: poincare orbit}).

\begin{lemma}[Integrated Stein inequality]\label{lem:stein-int}
    Let $F:\R^d\to\R$ be bounded and measurable, and $\xi\sim\gamma_d$. Then $\abs{\E[F(\xi)\,\xi]}^2\le\Var F(\xi)$.
\end{lemma}

\begin{proof}
  Let $v:=\E[F(\xi)\xi]$. If $v=0$ there is nothing to prove; otherwise let $u:=v/\abs v$.
  Since $\inner{\xi}{u}\sim\mathcal N(0,1)$, then for all constants $c$ we have
  $\mathbb{E}[c \inner{\xi}{u}] =0$, hence
  we have $\abs v=\inner{v}{u}=\E[F(\xi)\inner{\xi}{u}]=\E[(F(\xi)-\E F(\xi))\inner{\xi}{u}]$.
  By Cauchy--Schwarz, we obtain
  \[
    \abs v\le\sqrt{\Var F(\xi)}\,\sqrt{\E\inner{\xi}{u}^2}=\sqrt{\Var F(\xi)}.
  \]
  Squaring gives the claim.
\end{proof}

\begin{proposition}\label{prop: estimate of the discrete Poincaré constant}
    Let $P$ be a kernel as \eqref{eq: Markov kernel}. Under \cref{ass: V general,ass: G,ass: technical}, for every probability measure $\nu$ on $K$,
    \[
        \gamma_P(\nu)\ge\frac{1}{2\big(1+L^2\,\CP(\nu)/\sigma^2\big)} .
    \]
\end{proposition}

\begin{proof}
    Fix $f\in\mathcal A$ and let $\theta\sim\mathfrak m$ and $\xi\sim\gamma_d$ be independent. By \eqref{eq: variance decomposition},
    \[
        \Var_{\nu P}(f) = \Var_{\nu} (P f) + 2 \int \Gamma_P(f) \,d\nu.
    \]
    To bound $\Var_{\nu P}(f)$ in terms of the Dirichlet energy $\int \Gamma_P(f) \,d\nu$, we first control $\Var_\nu(Pf)$ using the Euclidean Poincaré inequality for $\nu$:
    \begin{equation}\label{eq: poincare nu}
        \Var_\nu(Pf) \leq \CP(\nu) \int \abs{\nabla Pf}^2 \,d\nu.
    \end{equation}
    Hence, our task has been reduced to estimating $\abs{\nabla P f(x)}^2$ by
    the discrete carré du champ.

    For $y \in \R^d$, let $F_y(z) := f(G(y + \sigma z))$ and $Q f(y) := \E [F_y(\xi)]$.
    By Gaussian integration by parts, the gradient of $Qf$ satisfies
    \[
        \nabla Q f(y) = \frac{1}{\sigma} \E [F_y(\xi)\,\xi].
    \]
    Applying \cref{lem:stein-int} to $F_y$ yields
    \[
        \abs{\nabla Q f(y)}^2 \leq \frac{1}{\sigma^2} \Var F_y(\xi).
    \]
    Now, $Pf(x) = \E [Qf(T_\theta(x))]$, so the chain rule gives $\nabla Pf(x) = \E [DT_\theta(x)^\top \nabla Q f(T_\theta(x))]$, where $DT_\theta$ is the Jacobian matrix of $T_\theta$. Since $\norm{DT_\theta(x)} \leq L$ by \cref{ass: V general}, Jensen's inequality and the law of total variance give
    \begin{align*}
        \abs{\nabla P f(x)}^2
        &\leq \Big( \E \big[\norm{DT_\theta(x)} \, \abs{\nabla Q f(T_\theta(x))}\big] \Big)^2
        \leq L^2 \, \E \big[ \abs{\nabla Q f(T_\theta(x))}^2 \big] \\
        &\leq \frac{L^2}{\sigma^2} \E \big[ \Var \big(F_{T_\theta(x)}(\xi)\mid\theta\big) \big]
        \leq \frac{L^2}{\sigma^2} \Var \big( f(G(T_\theta(x) + \sigma \xi)) \big)
        = \frac{2 L^2}{\sigma^2} \Gamma_P(f)(x),
    \end{align*}
    where, setting $Z:=f(G(T_\theta(x) + \sigma \xi))$, the last inequality follows from the law of total variance:
    \[
        \Var(Z) = \E [\Var(Z \mid \theta)] + \Var (\E[Z \mid \theta]) \geq \E [\Var(Z \mid \theta)].
    \]
    Integrating over $\nu$ and combining with~\eqref{eq: poincare nu}, we obtain
    \[
        \Var_\nu(Pf) \leq \frac{2 L^2 \CP(\nu)}{\sigma^2} \int \Gamma_P(f) \,d\nu.
    \]
    Substituting this back into the variance decomposition yields
    \[
        \Var_{\nu P}(f) \leq 2 \Big( 1 + \frac{L^2 \CP(\nu)}{\sigma^2} \Big) \int \Gamma_P(f) \,d\nu,
    \]
    which implies the claim by the definition of $\gamma_P(\nu)$.
\end{proof}

\begin{proposition}[Poincaré inequality along the orbit]\label{prop: poincare orbit}
    Let $\eta$ be as in \cref{thm: window general} and set
    \[
        \Cinf:=\frac{\sigma^2}{1-L^2}.
    \]
    Under \cref{ass: V general,ass: G,ass: noise,ass: P general,ass: technical}, $\CP(\mu_n)\le(1+\eta)\,\Cinf$ for every $n\ge0$, and $\CP(\pih)\le(1+\eta)\,\Cinf$.
\end{proposition}

\noindent Combining Proposition \ref{prop: estimate of the discrete Poincaré constant} and 
Proposition \ref{prop: poincare orbit}, we can obtain our estimate on $\gamma_\star$ and
on the mixing window.

\begin{proof}[Proof of \cref{thm: window general}, given \cref{prop: poincare orbit}]
    Let $\nu\in\{\mu_n:n\ge0\}\cup\{\pih\}$. By \cref{prop: poincare orbit}, $\CP(\nu)\le(1+\eta)\Cinf=(1+\eta)\sigma^2/(1-L^2)$, so \cref{prop: estimate of the discrete Poincaré constant} gives
    \[
        \gamma_P(\nu)\ge\frac{1}{2\big(1+(1+\eta)L^2/(1-L^2)\big)}=\frac{1-L^2}{2(1+\eta L^2)}\ge\frac{1-L^2}{2(1+\eta)}.
    \]
    Taking the infimum over $\nu$ and using $1-L^2=\alpha h(2-\alpha h)\ge\alpha h$ gives the bound on $\gamma_\star$. The bound on $\mw(\varepsilon)$ then follows from \cref{thm: discrete universal bound on mixing window}.
\end{proof}

It remains to prove \cref{prop: poincare orbit}. Let $\bth:=(\theta_0,\dots,\theta_{n-1})$ be the minibatches drawn up to time $n$. By the law of total variance, for every Lipschitz $g:K\to\R$,
\begin{equation}\label{eq: total variance minibatches}
    \Var_{\mu_n}(g)=\E_{\bth}\big[\Var(g(X_n)\mid\bth)\big]+\Var_{\bth}\big(\E[g(X_n)\mid\bth]\big).
\end{equation}
Conditionally on $\bth$, $X_n$ is a function of the initial condition $X_0$ and of the Gaussian noises $\xi_0,\dots,\xi_{n-1}$, and the first term is controlled by the following lemma.

\begin{lemma}[Conditional Poincaré inequality]\label{lem: conditional poincare}
    Let $C_0:=\CP(\mu_0)$ be the Poincaré constant of the initial distribution and $C_n:=C_0L^{2n}+\Cinf(1-L^{2n})$. Under \cref{ass: V general,ass: G,ass: P general,ass: technical}, for every $n\ge0$, every sequence $\bth$ and every Lipschitz $f:K\to\R$, with $\abs{\nabla f}$ its local slope,
    \[
        \Var\big(f(X_n)\mid\bth\big)\le C_n\,\E\big[\abs{\nabla f}^2(X_n)\mid\bth\big],
    \]
    and $C_n\le\Cinf$.
\end{lemma}

\begin{proof}
    Conditionally on $\bth$, $X_n=\Phi(X_0,\xi_0,\dots,\xi_{n-1})$ for a map $\Phi$ which, by the Lipschitz bound on the one-step map in \cref{app: constants}, is $L^n$-Lipschitz in $X_0$
    and $\sigma L^{n-1-j}$-Lipschitz in $\xi_j$. The law of $(X_0,\xi_0,\dots,\xi_{n-1})$ is the product of $\mu_0$, which satisfies a Poincaré inequality with constant $C_0$,
    and of $n$ copies of $\gamma_d$, which satisfies a Poincaré inequality with constant $1$. By the tensorization property of the Poincaré inequality, applied to $f\circ\Phi$,
    \[
        \Var\big(f(X_n)\mid\bth\big)\le\Big(C_0L^{2n}+\sigma^2\sum_{j=0}^{n-1}L^{2(n-1-j)}\Big)\,\E\big[\abs{\nabla f}^2(X_n)\mid\bth\big],
    \]
    and $\sigma^2\sum_{j=0}^{n-1}L^{2j}=\Cinf(1-L^{2n})$. Finally, $C_0\le\frac{c_0}\alpha\le\frac1\alpha\le\Cinf$ by \cref{ass: P general}, and $C_n$ is a convex combination of $C_0$ and $\Cinf$.
\end{proof}

For the second term in \eqref{eq: total variance minibatches} there is no Poincaré inequality available, since the minibatches are not Gaussian, and we use PABI instead.
We recall the main notions, as presented in \cite{AltschulerTalwar2023}.

\begin{definition}[Rényi divergence]
    Let $\mu,\nu$ be probability measures and let $q>1$. If $\mu\ll\nu$, the Rényi divergence of order $q$ is
    \[
        D_q(\mu\|\nu):=\frac1{q-1}\log\int\Big(\frac{d\mu}{d\nu}\Big)^q\,d\nu .
    \]
    Otherwise, $D_q(\mu\|\nu):=+\infty$. Similarly, $\chi^2(\mu\|\nu):=\int\big(\frac{d\mu}{d\nu}-1\big)^2d\nu$ if $\mu\ll\nu$, and $+\infty$ otherwise.
\end{definition}
Note that $\chi^2(\mu\|\nu)=e^{D_2(\mu\|\nu)}-1$.

\begin{definition}[$W_\infty$ distance]
    For probability measures $\mu,\nu$ on $\R^d$,   
    \[
        W_\infty(\mu,\nu):=\inf_{(X,X')\sim (\mu, \nu)}\ \|X-X'\|_\infty,
    \]
    where the infimum runs over all couplings $(X,X')$ of $\mu$ and $\nu$.
\end{definition}

The shift is measured in $W_\infty$, and the following variant of the Rényi divergence allows the first measure to be moved before it is compared with the second one \cite[Definition~2.8]{AltschulerTalwar2023}.

\begin{definition}[Shifted Rényi divergence]
    For $q>1$, $z\ge0$ and probability measures $\mu,\nu$ on $\R^d$,
    \[
        D_q^{(z)}(\mu\|\nu):=\inf\big\{D_q(\mu'\|\nu):\ W_\infty(\mu,\mu')\le z\big\}.
    \]
\end{definition}
Clearly $D_q^{(0)}=D_q$, and $D_q^{(z)}(\mu\|\nu)=0$ whenever $W_\infty(\mu,\nu)\le z$, even if $\mu$ and $\nu$ are mutually singular.
We write $\sigma\gamma_d$ for the law of $\sigma\xi$, $\xi\sim\gamma_d$. We use the following facts from \cite{AltschulerTalwar2023}.

\begin{lemma}\label{lem: renyi facts}
    Let $q>1$, $z,a\ge0$ and let $\mu,\nu$ be probability measures on $\R^d$.
    \begin{enumerate}[label=(\alph*)]
        \item Data processing: for every Markov kernel $R$, $D_q(\mu R\|\nu R)\le D_q(\mu\|\nu)$.
        \item Gaussian shifts: $D_q\big(\mathcal N(u,\sigma^2I_d)\,\|\,\mathcal N(v,\sigma^2I_d)\big)=\frac{q\abs{u-v}^2}{2\sigma^2}$.
        \item Contraction reduction: if $\varphi:\R^d\to\R^d$ is $L$-Lipschitz, then
        \[
            D_q^{(Lz)}(\varphi_\#\mu\|\varphi_\#\nu)\le D_q^{(z)}(\mu\|\nu).
        \]
        \item Shift reduction:
        \[
            D_q^{(z)}(\mu*\sigma\gamma_d\,\|\,\nu*\sigma\gamma_d)\le D_q^{(z+a)}(\mu\|\nu)+\frac{q\,a^2}{2\sigma^2}.
        \]
    \end{enumerate}
\end{lemma}

\noindent Parts (c) and (d) follow from \citet[Lemmas~A.1 and~A.2]{AltschulerTalwar2023}; parts (a) and (b) follow from
\citet[Theorem~9 and Equation~10]{vanErvenHarremoes2014}.
In words, (c) says that a common Lipschitz map contracts the admissible shift for free, while (d) says that Gaussian noise converts a part $a$ of the shift into divergence, at the price $q a^2/(2\sigma^2)$.
Alternating the two, the initial shift is absorbed by the noise of all the subsequent steps.

\begin{proposition}[PABI]\label{prop: pabi}
    Let $A,B$ be probability measures on $\R^d$ with $W_\infty(A,B)\le\delta$, let $m\ge0$ and let $\varphi_1,\dots,\varphi_m:\R^d\to\R^d$ be $L$-Lipschitz. Let $\mathcal K$ be the operation
    \[
        \text{noise},\ \varphi_1,\ \text{noise},\ \varphi_2,\ \dots,\ \varphi_m,\ \text{noise},
    \]
    where each noise is the convolution with $\sigma\gamma_d$. Then, for every $q>1$,
    \[
        D_q\big(\mathcal K(A)\,\|\,\mathcal K(B)\big)\le\frac{q\,\delta^2}{2\sigma^2}\,\omega_m,\qquad\omega_m:=\frac{L^{2m}}{\sum_{j=0}^mL^{2j}}=\frac{L^{2m}(1-L^2)}{1-L^{2(m+1)}} .
    \]
\end{proposition}

We give an informal explanation of \cref{prop: pabi}; the bookkeeping is summarized in \cref{tab: pabi accounting}. We fix in advance the amounts $a_0,\dots,a_m\ge0$ of shift that are paid to each noise, and we track the admissible shift $s$ and an upper bound $\mathcal D$ on the shifted divergence $D_q^{(s)}$.
At the start the shift is $\delta$ and the divergence vanishes, since $W_\infty(A,B)\le\delta$. Each noise converts the amount $a_j$ of shift into divergence, at the price $\frac{q}{2\sigma^2}a_j^2$, while each map multiplies the remaining shift by $L$ and does not change the divergence.
If the amounts are chosen so that the final shift is $0$, then at the end the shifted divergence is the true divergence, and it is at most $\frac{q}{2\sigma^2}\sum_{j\le m}a_j^2$.
The final shift is $L^m\delta-\sum_{j\le m}L^{m-j}a_j$, because an amount $a_j$ paid at the $j$-th noise would otherwise have been contracted by the $m-j$ subsequent maps. Hence the condition reads
\[
    \sum_{j\le m}L^{m-j}a_j=L^m\delta ,
\]
and we choose the $a_j$ that minimize $\sum_{j\le m}a_j^2$ under this constraint.

\begin{table}[ht]
    \centering
    \renewcommand{\arraystretch}{1.25}
    \begin{tabular}{@{}llll@{}}
        \toprule
        operation & lemma & admissible shift $s$ & divergence bound $\mathcal D$\\
        \midrule
        start & & $\delta$ & $0$\\
        noise & \cref{lem: renyi facts}(d) & $s_0=\delta-a_0$ & $\frac{q}{2\sigma^2}\,a_0^2$\\
        $\varphi_1$ & \cref{lem: renyi facts}(c) & $L s_0$ & $\frac{q}{2\sigma^2}\,a_0^2$\\
        noise & \cref{lem: renyi facts}(d) & $s_1=Ls_0-a_1$ & $\frac{q}{2\sigma^2}\,(a_0^2+a_1^2)$\\
        $\vdots$ & & $\vdots$ & $\vdots$\\
        $\varphi_m$ & \cref{lem: renyi facts}(c) & $L s_{m-1}$ & $\frac{q}{2\sigma^2}\sum_{j<m}a_j^2$\\
        noise & \cref{lem: renyi facts}(d) & $s_m=Ls_{m-1}-a_m=0$ & $\frac{q}{2\sigma^2}\sum_{j\le m}a_j^2$\\
        \bottomrule
    \end{tabular}
    \caption{Shift accounting in PABI. Each noise turns the amount $a_j$ of shift into divergence, at the price $\frac{q}{2\sigma^2}a_j^2$; each map multiplies the remaining shift by $L$ and leaves the divergence unchanged.}
    \label{tab: pabi accounting}
\end{table}

\begin{proof}[Proof of Proposition~\ref{prop: pabi}]
    This is \cite[Proposition~2.10]{AltschulerTalwar2023} with the optimized choice of the shifts of \cite[Remark~A.4]{AltschulerTalwar2023}; the only difference is that here the first noise acts before the first map. We give the short argument for completeness.
    Fix $a_0,\dots,a_m\ge0$ with $\sum_{j=0}^mL^{m-j}a_j=L^m\delta$, and let $s_j:=L^j\delta-\sum_{i=0}^jL^{j-i}a_i$. Then $s_m=0$, and $s_j\ge0$ for every $j$, since $L^{m-j}s_j=L^m\delta-\sum_{i\le j}L^{m-i}a_i$ is the full sum in the constraint minus a partial sum of nonnegative terms.
    We start from $D_q^{(\delta)}(A\|B)=0$. Applying \cref{lem: renyi facts}(d) to the $j$-th noise, with shift $z+a=Ls_{j-1}$ (with $Ls_{-1}:=\delta$) and $a=a_j$, and \cref{lem: renyi facts}(c) to each map, we obtain by induction that after the $j$-th noise the divergence with shift $s_j$ is at most $\frac{q}{2\sigma^2}\sum_{i\le j}a_i^2$.
    Since $s_m=0$,
    \[
        D_q\big(\mathcal K(A)\,\|\,\mathcal K(B)\big)\le\frac{q}{2\sigma^2}\sum_{j=0}^ma_j^2 .
    \]
    It remains to minimize $\sum_{j\le m}a_j^2$ under the constraint. By the Cauchy--Schwarz inequality,
    \[
        L^{2m}\delta^2=\Big(\sum_{j\le m}L^{m-j}a_j\Big)^2\le\sum_{j\le m}L^{2(m-j)}\,\sum_{j\le m}a_j^2=\sum_{j\le m}L^{2j}\,\sum_{j\le m}a_j^2,
    \]
    with equality if and only if $a_j=\lambda L^{m-j}$ for some $\lambda\ge0$. The constraint gives $\lambda=L^m\delta/\sum_{j\le m}L^{2j}$, hence
    \[
        \sum_{j\le m}a_j^2=\lambda^2\sum_{j\le m}L^{2j}=\frac{L^{2m}\delta^2}{\sum_{j\le m}L^{2j}}=\omega_m\,\delta^2 .
    \]
\end{proof}

In the proof of \cref{prop: poincare orbit}, changing the minibatch $\theta_{n-1-m}$ changes the law of $X_n$ by an amount proportional to $\omega_m$, in $\chi^2$ (see \cref{lem: chi2 minibatch} below),
and the effects of all the past minibatches add up. The total effect is therefore controlled by $\sum_m\omega_m$, which must be bounded independently of $n$.
The following lemma shows that it grows only logarithmically with $\frac1{1-L^2}$. 

\begin{lemma}[Sum of the PABI weights]\label{lem: weights}
    $\omega_m\le\min\{L^{2m},\frac1{m+1}\}$ for every $m\ge0$, and $\sum_{m\ge0}\omega_m\le3+\log\frac1{1-L^2}$.
\end{lemma}

\begin{proof}
    Recall that $\omega_m=L^{2m}/\sum_{j=0}^mL^{2j}$. The sum in the denominator is at least $1$, its term with $j=0$, and at least $(m+1)L^{2m}$, since each of its $m+1$ terms is at least $L^{2m}$. This gives the first claim.

    For the second claim, we split the sum at $N:=\lceil1/(1-L^2)\rceil$. Since $\frac1{1-L^2}\ge1$, we have $N\le\frac1{1-L^2}+1\le\frac2{1-L^2}$.

    \emph{Short times, $m<N$.} By the first claim, $\omega_m\le\frac1{m+1}$, hence
    \[
        \sum_{m<N}\omega_m\le\sum_{k=1}^N\frac1k\le1+\log N\le1+\log2+\log\frac1{1-L^2}.
    \]
    where we bounded the harmonic sum by comparison with $\int_1^N\frac{dx}x$, and used $N\le\frac2{1-L^2}$.

    \emph{Long times, $m\ge N$.} Since $L^2\le e^{-(1-L^2)}$ and $N(1-L^2)\ge1$, we have $L^{2(m+1)}\le L^{2N}\le e^{-N(1-L^2)}\le e^{-1}$. By the second expression of $\omega_m$ in \cref{prop: pabi},
    \[
        \omega_m=\frac{(1-L^2)\,L^{2m}}{1-L^{2(m+1)}}\le\frac{(1-L^2)\,L^{2m}}{1-e^{-1}},
    \]
    and summing the geometric series,
    \[
        \sum_{m\ge N}\omega_m\le\frac{L^{2N}}{1-e^{-1}}\le\frac{e^{-1}}{1-e^{-1}}=\frac1{e-1}.
    \]

    Adding the two bounds, and since $1+\log2+\frac1{e-1}\approx2.28\le3$, we obtain the claim.
\end{proof}

For $n\ge1$, let $\mu_n^{\bth}:=\Law(X_n\mid\bth)$ be the law of $X_n$ for fixed minibatches and, for $k\in\{0,\dots,n-1\}$, let $\bth^{(k)}$ be the sequence $\bth$ with $\theta_k$ replaced by an independent copy $\theta_k'$.

\begin{lemma}\label{lem: chi2 minibatch}
    Under \cref{ass: V general,ass: G,ass: noise,ass: technical}, for every $k\in\{0,\dots,n-1\}$, every $\bth$ and every $\theta_k'$,
    \[
        \chi^2\big(\mu_n^{\bth^{(k)}}\,\big\|\,\mu_n^{\bth}\big)\le2hM^2e^{2hM^2}\,\omega_{n-1-k}.
    \]
\end{lemma}

\begin{proof}
    The two chains use the same minibatches up to time $k-1$, hence they have the same law $\mu_k^{\bth}$ at time $k$, which is concentrated on $K$.
    Before the noise of step $k$, their laws are $A:=(T_{\theta_k'})_\#\mu_k^{\bth}$ and $B:=(T_{\theta_k})_\#\mu_k^{\bth}$. Coupling them through the same point $X\sim\mu_k^{\bth}$, \cref{ass: noise} gives
    \[
        \abs{T_{\theta_k'}(X)-T_{\theta_k}(X)}=h\abs{\nabla V_{\theta_k}(X)-\nabla V_{\theta_k'}(X)}\le2hM=:\delta,
    \]
    so that $W_\infty(A,B)\le\delta$.
    After that, both chains apply the same operations: the operation $\mathcal K$ of \cref{prop: pabi} with the $m:=n-1-k$ maps $\varphi_i:=T_{\theta_{k+i}}\circ G$, which are $L$-Lipschitz on $\R^d$ 
    because $G$ is $1$-Lipschitz with values in $K$, followed by a final application of $G$.
    By \cref{prop: pabi} with $q=2$ and \cref{lem: renyi facts}(a),
    \[
        D_2\big(\mu_n^{\bth^{(k)}}\,\big\|\,\mu_n^{\bth}\big)\le\frac{\delta^2}{\sigma^2}\,\omega_m=2hM^2\omega_m\le2hM^2,
    \]
    since $\omega_m\le1$. The claim follows from $\chi^2=e^{D_2}-1$ and $e^x-1\le xe^x$ for $x\ge0$.
\end{proof}

We are finally ready to prove \cref{prop: poincare orbit}.

\begin{proof}[Proof of \cref{prop: poincare orbit}]
    We prove the inequality separately for the measures $\mu_n$ and for the measure $\hat{\pi}$.

    \emph{Poincaré inequality for $\mu_n$.}
    Let us start with the measures $\mu_n$. 
    For $n=0$ the claim is $\CP(\mu_0)\le(1+\eta)\Cinf$, which holds because $\CP(\mu_0)\le\frac{c_0}{\alpha}\le\Cinf$.
    Fix $n\ge1$ and a Lipschitz $g:K\to\R$, and let $Z(\bth):=\E[g(X_n)\mid\bth]=\int g\,d\mu_n^{\bth}$, so that the second term in \eqref{eq: total variance minibatches} is $\Var_{\bth}(Z)$.
    Since $Z$ is a function of the independent variables $\theta_0,\dots,\theta_{n-1}$, the Efron--Stein inequality gives
    \[
        \Var_{\bth}(Z)\le\frac12\sum_{k=0}^{n-1}\E\big(Z(\bth)-Z(\bth^{(k)})\big)^2 .
    \]
    By \cref{lem: chi2 minibatch}, $\chi^2\big(\mu_n^{\bth^{(k)}}\,\big\|\,\mu_n^{\bth}\big)<\infty$; in particular $\mu_n^{\bth^{(k)}}\ll\mu_n^{\bth}$, and the density $\psi:=d\mu_n^{\bth^{(k)}}/d\mu_n^{\bth}$ exists. Then
    \[
        Z(\bth^{(k)})-Z(\bth)=\int g\,\psi\,d\mu_n^{\bth}-\int g\,d\mu_n^{\bth}=\int g\,(\psi-1)\,d\mu_n^{\bth}=\int\big(g-Z(\bth)\big)(\psi-1)\,d\mu_n^{\bth},
    \]
    where in the last step we subtracted from $g$ its mean $Z(\bth)$, which does not change the integral since $\int(\psi-1)\,d\mu_n^{\bth}=0$.
    By the Cauchy--Schwarz inequality in $L^2(\mu_n^{\bth})$,
    \[
        \big(Z(\bth^{(k)})-Z(\bth)\big)^2\le\int\big(g-Z(\bth)\big)^2\,d\mu_n^{\bth}\cdot\int(\psi-1)^2\,d\mu_n^{\bth}=\Var\big(g(X_n)\mid\bth\big)\,\chi^2\big(\mu_n^{\bth^{(k)}}\,\big\|\,\mu_n^{\bth}\big),
    \]
    since the first integral is the variance of $g$ under $\mu_n^{\bth}$ and the second one is, by definition, the $\chi^2$ divergence.
    By \cref{lem: chi2 minibatch}, the $\chi^2$ divergence is at most $2hM^2e^{2hM^2}\,\omega_{n-1-k}$, uniformly in $\bth$ and $\theta_k'$.
    Substituting in the Efron--Stein inequality, and bounding $\sum_{k<n}\omega_{n-1-k}$ by \cref{lem: weights},
    \[
        \Var_{\bth}(Z)\le hM^2e^{2hM^2}\Big(\sum_{m\ge0}\omega_m\Big)\,\E_{\bth}\big[\Var(g(X_n)\mid\bth)\big]\le\eta\,\E_{\bth}\big[\Var(g(X_n)\mid\bth)\big].
    \]
    By \eqref{eq: total variance minibatches} and \cref{lem: conditional poincare},
    \[
        \Var_{\mu_n}(g)\le(1+\eta)\,\E_{\bth}\big[\Var(g(X_n)\mid\bth)\big]\le(1+\eta)\,C_n\,\E_{\mu_n}\abs{\nabla g}^2\le(1+\eta)\,\Cinf\,\E_{\mu_n}\abs{\nabla g}^2 .
    \]
    Since $g$ is arbitrary, $\CP(\mu_n)\le(1+\eta)\Cinf$.

    \emph{Poincaré inequality for $\pih$.}
        Fix $x_*\in K$ and consider the chain started at $X_0=x_*$, with laws $\mu_n$. A Dirac mass has Poincaré constant $0$, so the first part of the proof gives
    \[
        \Var_{\mu_n}(g)\le(1+\eta)\,\Cinf\int\abs{\nabla g}^2\,d\mu_n\qquad\text{for every }n\ge0\text{ and every Lipschitz }g.
    \]
    Fix a Lipschitz $g$; we let $n\to\infty$ on both sides, using the two convergences of \cref{lem: invariant measure}.

    For the left-hand side, $\Var_{\mu_n}(g)=\int g^2\,d\mu_n-\big(\int g\,d\mu_n\big)^2$.
    The functions $g$ and $g^2$ are continuous and grow at most quadratically, since $\abs{g(x)}\le\abs{g(x_*)}+\Lip(g)\abs{x-x_*}$.
    Since $W_2(\mu_n,\pih)\to0$, and convergence in $W_2$ implies the convergence of the integrals of continuous functions with at most quadratic growth, we get $\Var_{\mu_n}(g)\to\Var_{\pih}(g)$.

    For the right-hand side, $\abs{\nabla g}^2$ is measurable and bounded by $\Lip(g)^2$, but in general not continuous, so we use the convergence in total variation instead:
    \[
        \Big|\int\abs{\nabla g}^2\,d\mu_n-\int\abs{\nabla g}^2\,d\pih\Big|\le2\Lip(g)^2\,\dist(\mu_n,\pih)\xrightarrow[n\to\infty]{}0 .
    \]
    Hence $\Var_{\pih}(g)\le(1+\eta)\Cinf\int\abs{\nabla g}^2\,d\pih$, and since $g$ is arbitrary, $\CP(\pih)\le(1+\eta)\Cinf$.
\end{proof}

\section{The cutoff phenomenon in different regimes}\label{app: cutoff in different regimes}
In this section we prove the general forms of the lower bounds on the mixing time of \cref{thm: A,thm: B}, which together with the bound on the window (see \cref{app: window}) give the cutoff results of \cref{cor: A,cor: B}, and of the upper bound on the mixing time of \cref{thm: upper}, which locates the cutoff time.
All the lower bounds rely on Chebyshev's test (see \cref{lem: chebyshev}), which reduces them to the choice of a statistic whose means under $\mu_n$ and $\pih$ are far apart compared with its fluctuations.

The section is organized as follows.
In \cref{app: common tools} we collect the tools shared by the different regimes:
\begin{itemize}
    \item the constants that appear in the statements, together with their meaning;
    \item a discrete Harnack inequality, which extends \cite[Theorem~3.10]{AltschulerChewi_ShiftedCompositionI} to the four algorithms, and the resulting upper bound on the mixing time.
\end{itemize}
In \cref{app: no cutoff from a warm start} we show that there is no cutoff from a warm start, which explains why the initial condition has to be concentrated.
Finally, we prove cutoff in the two regimes of the main text: in \cref{app: initialization far from the minimizer} when the chain starts far from the minimizer $\xs$ (see \cref{thm: A}), and in \cref{app: quasi-isotropic potentials} from any concentrated start when the potential is quasi-isotropic (see \cref{thm: B}).

\subsection{Common tools}\label{app: common tools}

\subsubsection{Constants}\label{app: spill}

Let $\xs$ be the fixed point in $K$ of the noiseless averaged step $G\circ\bar T$.
It exists and is unique by the Banach fixed point theorem, since $G\circ\bar T$ maps the closed set $K$ into itself and is $L$-Lipschitz.
If $G=\Pi_K$, the fixed point equation is the first-order optimality condition for $\bar V$ on $K$, so that $\xs=\argmin_K\bar V$; for a general $G$ we keep the name \emph{minimizer} by analogy.
The lower bounds compare the position of the chain with $\xs$.

\begin{figure}[ht]
    \centering
    \includegraphics[width=\textwidth]{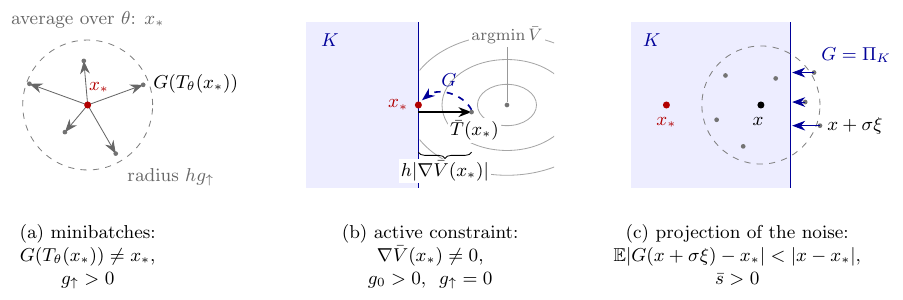}
    \caption{The three ways in which $\xs$ stops being the centre of the dynamics.
    (a) With minibatches, each noiseless step moves $\xs$, by at most $hg_\uparrow$, and only the average step fixes it.
    (b) If the constraint is active at $\xs$, the gradient step leaves $K$ and the projection brings it back to $\xs$: $g_\uparrow=0$, but $g_0>0$.
    (c) Near the boundary, the projection pushes back the part of the noise that leaves $K$, and the mean distance from $\xs$ decreases: $\bar s>0$.}
    \label{fig: constants}
\end{figure}

For ULA, $\xs$ is the centre of the dynamics in three distinct senses:
\begin{enumerate}[label=(\alph*)]
    \item every noiseless step fixes it: $G(T_\theta(\xs))=\xs$ for all $\theta$;
    \item even the gradient step alone fixes it: $\nabla V_\theta(\xs)=0$ for all $\theta$;
    \item a pure noise step does not bring the chain closer to $\xs$ on average: $\E\abs{G(x+\sigma\xi)-\xs}\ge\abs{x-\xs}$ for $x\in K$, by Jensen's inequality.
\end{enumerate}
Minibatches break (a) and (b); an active constraint breaks (b) only, since the projection brings the gradient step back to $\xs$; a projection breaks (c) (see \cref{fig: constants}).
Property (a) enters the upper bound, through the radius of $\pih$, while (b) and (c) enter the lower bounds, whose proof separates the gradient step from the map $G$.
Each defect is measured by one of the following constants:
\begin{itemize}
    \item the \emph{fixed-point defect} $g_\uparrow:=\frac1h\sup_\theta\abs{G(T_\theta(\xs))-\xs}$, measuring (a): the largest displacement of $\xs$ under a single noiseless step, per unit of step size;
    \item the \emph{gradient at $\xs$}, $g_0:=\sup_\theta\abs{\nabla V_\theta(\xs)}$, measuring (b): the gradient step alone moves $\xs$ by at most $hg_0$, before the map $G$ is applied;
    \item the \emph{spill} $\bar s:=\sup_{x\in K}\big(\abs{x-\xs}-\E\abs{G(x+\sigma\xi)-\xs}\big)_+$, measuring (c): the largest amount by which a pure noise step, followed by $G$, can decrease the mean distance from $\xs$.
\end{itemize}

The general statements of the lower bounds and of the cutoff results are written in terms of $g_\uparrow$, $g_0$ and $\bar s$, which quantify how much the other algorithms differ from ULA in these respects. They all vanish for ULA; for projected ULA, $g_\uparrow=0$; for SGLD, $\bar s=0$ and $g_\uparrow=g_0$.
The spill is explicit for the most common constraints.

\begin{lemma}[Spill of the projection]\label{prop: spill}
    Let $G=\Pi_K$. Depending on the geometry of $K$, the spill $\bar s$ satisfies:
    \begin{enumerate}
        \item if $K$ is a half-space, $\bar s\le\sqrt{h/\pi}$;
        \item if $K$ is defined by constraints with $m$ orthonormal normals (e.g.\ a box in $m$ coordinates), $\bar s\le\sqrt{2mh}$;
        \item if $K$ is a ball of radius $r$, $\bar s\le\sqrt{h/\pi}+\frac{hd}r$.
    \end{enumerate}
\end{lemma}

\begin{proof}[Proof of \cref{prop: spill}]
    Fix $x\in K$, let $\xi\sim\gamma_d$ and $y:=x+\sigma\xi$, where $\sigma=\sqrt{2h}$. By the triangle inequality, $\abs{G(y)-\xs}\ge\abs{y-\xs}-\abs{G(y)-y}$.
    Since $z\mapsto\abs{z-\xs}$ is convex and $\E y=x$, Jensen's inequality gives $\E\abs{y-\xs}\ge\abs{x-\xs}$. Taking expectations, and since $\abs{G(y)-y}=\operatorname{dist}(y,K)$ for $G=\Pi_K$,
    \[
        \abs{x-\xs}-\E\abs{G(y)-\xs}\le\E\operatorname{dist}(y,K).
    \]
    The right-hand side is nonnegative, so taking the supremum over $x\in K$ gives
    \[
        \bar s\le\sup_{x\in K}\E\operatorname{dist}(x+\sigma\xi,K).
    \]
    It suffices to show that, uniformly in $x\in K$, $\E\operatorname{dist}(y,K)$ is at most $\sigma/\sqrt{2\pi}$ in case 1, $\sigma\sqrt m$ in case 2, and $\sigma/\sqrt{2\pi}+\sigma^2d/(2r)$ in case 3.
    Since $\sigma^2=2h$, these are the bounds of the statement.
    We use repeatedly that, for a unit vector $u$, $\inner u\xi$ is a standard Gaussian, so that $\E\inner u\xi_+=1/\sqrt{2\pi}$ and $\E\inner u\xi^2=1$.

    \emph{1. Half-space.} Let $K=\{z:\inner\nu z\le c\}$ with $\abs\nu=1$.
    The projection onto $K$ moves a point $y\notin K$ along $-\nu$ until it reaches the boundary hyperplane $\{\inner\nu z=c\}$, so the distance from $y$ to $K$ is the amount by which $y$ exceeds the constraint in the direction $\nu$:
    \[
        \operatorname{dist}(y,K)=(\inner\nu y-c)_+ .
    \]
    Since $x\in K$ we have $\inner\nu x-c\le0$. Hence
    \[
        \operatorname{dist}(y,K)=\big(\inner\nu x-c+\sigma\inner\nu\xi\big)_+\le\sigma\inner\nu\xi_+ ,
    \]
    Since $\inner\nu\xi$ is a standard Gaussian, taking expectations gives $\E\operatorname{dist}(y,K)\le\sigma\,\E\inner\nu\xi_+=\sigma/\sqrt{2\pi}$.

    \emph{2. Orthonormal normals.} Let $K=\{z:\inner{\nu_i}z\in I_i,\ i=1,\dots,m\}$, where $\nu_1,\dots,\nu_m$ are orthonormal and $I_1,\dots,I_m$ are closed intervals, possibly unbounded on one side. For instance, a box in $m$ coordinates corresponds to $\nu_i=e_i$ and $I_i=[a_i,b_i]$.
    Complete $\nu_1,\dots,\nu_m$ to an orthonormal basis of $\R^d$. In this basis $K=I_1\times\dots\times I_m\times\R^{d-m}$, so the projection onto $K$ acts coordinatewise and
    \[
        \operatorname{dist}(y,K)^2=\sum_{i=1}^m\operatorname{dist}\big(\inner{\nu_i}y,I_i\big)^2 .
    \]
    Since $\inner{\nu_i}x\in I_i$, each term is at most $\abs{\inner{\nu_i}y-\inner{\nu_i}x}^2=\sigma^2\inner{\nu_i}\xi^2$. By Jensen's inequality,
    \[
        \E\operatorname{dist}(y,K)\le\Big(\sum_{i=1}^m\sigma^2\,\E\inner{\nu_i}\xi^2\Big)^{1/2}=\sigma\sqrt m .
    \]

    \emph{3. Ball.} Let $K$ be the closed ball of centre $c$ and radius $r$. Then $\operatorname{dist}(y,K)=(\abs{y-c}-r)_+$, and when $\abs{y-c}\ge r$ we have $\abs{y-c}^2-r^2=(\abs{y-c}-r)(\abs{y-c}+r)\ge2r(\abs{y-c}-r)$; hence
    \[
        \operatorname{dist}(y,K)\le\frac{(\abs{y-c}^2-r^2)_+}{2r}.
    \]
    Expanding the square and using $\abs{x-c}\le r$,
    \[
        \abs{y-c}^2-r^2=\abs{x-c}^2-r^2+2\sigma\inner{x-c}\xi+\sigma^2\abs\xi^2\le2\sigma\inner{x-c}\xi+\sigma^2\abs\xi^2 .
    \]
    Since $(a+b)_+\le a_++b$ for $b\ge0$, the positive part of the right-hand side is at most $2\sigma\inner{x-c}\xi_++\sigma^2\abs\xi^2$.
    Now $\E\inner{x-c}\xi_+=\abs{x-c}/\sqrt{2\pi}\le r/\sqrt{2\pi}$ and $\E\abs\xi^2=d$, so
    \[
        \E\operatorname{dist}(y,K)\le\frac1{2r}\Big(\frac{2\sigma r}{\sqrt{2\pi}}+\sigma^2d\Big)=\frac\sigma{\sqrt{2\pi}}+\frac{\sigma^2d}{2r}.
    \]
\end{proof}

\subsubsection{A discrete Harnack inequality and the upper bound on the mixing time}\label{app: upper}
In this section, we prove the upper bound on the mixing time of \cref{thm: upper general}, which allows us to locate the cutoff time.
\Cref{lem: invariant measure} already gives an upper bound on the mixing time: by its bound in total variation and since $\log\frac1L\ge\alpha h$, we have $\dist(\mu_n,\pih)\le\varepsilon$ as soon as
\[
    n\ge\frac1{\alpha h}\log\frac{W_2(\mu_0,\pih)}{\sqrt{2\pi}\,\sigma\,\varepsilon}.
\]
This bound has a drawback, which becomes visible once the logarithm is split into two terms.
Inside the logarithm, the distance $W_2(\mu_0,\pih)$ is measured in units of $\sigma$, the standard deviation of the noise of a single step, which is small since $\sigma^2=2h$ for ULA.
The natural unit is instead $\sqrt\Cinf$, the standard deviation of $\pih$ in each direction, which is of order $\frac1{\sqrt\alpha}$.
Multiplying and dividing by $\sqrt\Cinf$ inside the logarithm, the right-hand side above is
\[
    \underbrace{\frac1{\alpha h}\log\frac{W_2(\mu_0,\pih)}{\sqrt{2\pi\Cinf}\,\varepsilon}}_{\text{(A)}}+\underbrace{\frac1{2\alpha h}\log\frac{\Cinf}{\sigma^2}}_{\text{(B)}}.
\]
The term (A) measures how far $\mu_0$ is from $\pih$, in units of the size of $\pih$; a term of the same form appears in the bound of \cref{thm: upper general} below.
The term (B) is an additional cost: since $\Cinf=\frac{\sigma^2}{1-L^2}$ and $1-L^2\le2\alpha h$,
\[
    \frac{\Cinf}{\sigma^2}=\frac1{1-L^2}\ge\frac1{2\alpha h},\qquad\text{hence}\qquad\text{(B)}\ge\frac1{2\alpha h}\log\frac1{2\alpha h},
\]
which depends neither on the initial distribution nor on the dimension.

The term (B) makes the bound not uniform in the step size. In the time scale of the 
diffusion $t = nh$, that is, after multiplying by $h$, the term (A) remains 
bounded as $h\to0$, while (B) is at least $\frac1{2\alpha}\log\frac1{2\alpha h}\to\infty$. 
Since the chain approximates the Langevin diffusion, which mixes in a finite 
time, the bound cannot be accurate for small step sizes.

This drawback comes from the way the bound is obtained: the first $n-1$ steps are only used to contract the Wasserstein distance, and only the Gaussian noise of the last step, of variance $\sigma^2$, is used to pass from $W_2$ to the total variation distance.
We obtain a better bound through a discrete Harnack inequality, whose proof takes into account the noise accumulated along all the $n$ steps: the resulting upper bound on the mixing time (see \cref{thm: upper general}) does not blow up as $h\to0$.

For $x\in K$ we denote by $X^x_n$ the chain started at $X_0=x$, and for $n\ge1$ we set
\[
    c_n:=\frac{L^{2n}}{2\Cinf\,(1-L^{2n})}=\frac{(1-L^2)\,L^{2n}}{2\sigma^2\,(1-L^{2n})}.
\]
The following inequality says that two copies of the chain started at different points become indistinguishable at the rate $L^{2n}$, and it is an equality for ULA with $V(x)=\frac\alpha2\abs x^2$.
For ULA it is \cite[Theorem~3.10]{AltschulerChewi_ShiftedCompositionI}; we extend it to the four algorithms.

\begin{theorem}[Discrete Harnack inequality]\label{thm: harnack}
    Under \cref{ass: V general,ass: G,ass: technical}, for every $n\ge1$:
    \begin{enumerate}[label=(\alph*)]
        \item for every sequence of minibatches $\bth$, every $x,y\in K$ and every $q>1$,
        \[
            D_q\big(\Law(X^x_n\mid\bth)\,\big\|\,\Law(X^y_n\mid\bth)\big)\le q\,c_n\,\abs{x-y}^2 ;
        \]
        \item for all $\mu,\nu\in\mathcal P_2(K)$,
        \[
            \KL(\mu P^n\,\|\,\nu P^n)\le c_n\,W_2^2(\mu,\nu).
        \]
    \end{enumerate}
\end{theorem}

\begin{proof}
    (a) Fix $\bth=(\theta_0,\dots,\theta_{n-1})$ and $x,y\in K$. Starting from $X_0=x$, the chain applies successively the maps
    \[
        T_{\theta_0},\ \text{noise},\ G,\ T_{\theta_1},\ \text{noise},\ G,\ \dots,\ T_{\theta_{n-1}},\ \text{noise},\ G,
    \]
    where each noise is the convolution with $\sigma\gamma_d$. Grouping each $G$ with the following gradient step, we can write
    \[
        \Law(X^x_n\mid\bth)=G_\#\,\mathcal K\big(\delta_{T_{\theta_0}(x)}\big),
    \]
    where $\mathcal K$ is the operation
    \[
        \text{noise},\ \varphi_1,\ \text{noise},\ \varphi_2,\ \dots,\ \varphi_{n-1},\ \text{noise},\qquad\varphi_i:=T_{\theta_i}\circ G ,
    \]
    and the same holds for $y$, with the same operation $\mathcal K$.
    We observe that the maps $\varphi_i$ are $L$-Lipschitz on $\R^d$ and that since $x,y\in K$, $|T_{\theta_0}(x)-T_{\theta_0}(y)|\le L|x-y|$, from which it
    follows that $W_\infty\big(\delta_{T_{\theta_0}(x)},\delta_{T_{\theta_0}(y)}\big)\le L|x-y|$.
    Hence, by \cref{prop: pabi} and by the fact that the final map $G$ can only decrease the divergence (see \cref{lem: renyi facts}(a)), we have that
    \[
        D_q\big(\Law(X^x_n\mid\bth)\,\big\|\,\Law(X^y_n\mid\bth)\big)\le D_q\Big(\mathcal K\big(\delta_{T_{\theta_0}(x)}\big)\,\Big\|\,\mathcal K\big(\delta_{T_{\theta_0}(y)}\big)\Big)\le\frac{q\,\delta^2}{2\sigma^2}\,\omega_{n-1}.
    \]
    It remains to compute the right-hand side: with $\delta=L\abs{x-y}$ and $\omega_{n-1}=\frac{L^{2(n-1)}(1-L^2)}{1-L^{2n}}$,
    \[
        \frac{q\,L^2\abs{x-y}^2}{2\sigma^2}\cdot\frac{L^{2(n-1)}(1-L^2)}{1-L^{2n}}=q\,\frac{(1-L^2)\,L^{2n}}{2\sigma^2(1-L^{2n})}\,\abs{x-y}^2=q\,c_n\abs{x-y}^2 .
    \]

    (b) We proceed in three steps: from the Rényi divergence to $\KL$, from fixed minibatches to the kernel $P^n$, and from Dirac masses to general initial measures.

    \emph{From Rényi to $\KL$.} The Rényi divergence $D_q$ is nondecreasing in the order $q$, and $D_1=\KL$ \cite[Theorem~3]{vanErvenHarremoes2014}. Hence, by (a), for every $q>1$
    \[
        \KL\big(\Law(X^x_n\mid\bth)\,\big\|\,\Law(X^y_n\mid\bth)\big)\le D_q\big(\Law(X^x_n\mid\bth)\,\big\|\,\Law(X^y_n\mid\bth)\big)\le q\,c_n\abs{x-y}^2,
    \]
    and letting $q\downarrow1$ we obtain the same bound with $c_n$ in place of $q\,c_n$.

    \emph{Averaging over the minibatches.} The minibatches $\bth$ are independent of the initial point and have the same law $\mathfrak m^{\otimes n}$ for the two chains, so that
    \[
        \delta_xP^n=\int\Law(X^x_n\mid\bth)\,\mathfrak m^{\otimes n}(d\bth),\qquad\delta_yP^n=\int\Law(X^y_n\mid\bth)\,\mathfrak m^{\otimes n}(d\bth)
    \]
    are mixtures of the conditional laws with the same weights. Since $\KL$ is jointly convex,
    \[
        \KL(\delta_xP^n\,\|\,\delta_yP^n)\le\int\KL\big(\Law(X^x_n\mid\bth)\,\big\|\,\Law(X^y_n\mid\bth)\big)\,\mathfrak m^{\otimes n}(d\bth)\le c_n\abs{x-y}^2
    \]
    for all $x,y\in K$.

    \emph{General initial measures.} Let $\mu,\nu\in\mathcal P_2(K)$, and let $\gamma$ be an optimal coupling for $W_2(\mu,\nu)$, which exists since $K$ is closed. Writing $\mu=\int\delta_x\,\gamma(dx,dy)$ and $\nu=\int\delta_y\,\gamma(dx,dy)$, joint convexity again gives
    \[
        \KL(\mu P^n\,\|\,\nu P^n)\le\int\KL(\delta_xP^n\,\|\,\delta_yP^n)\,\gamma(dx,dy)\le c_n\int\abs{x-y}^2\,\gamma(dx,dy)=c_n\,W_2^2(\mu,\nu).
    \]
    This is the convexity principle of \cite[Lemma~3.6]{AltschulerChewi_ShiftedCompositionI}.
\end{proof}

To apply \cref{thm: harnack} with $\nu=\pih$ we need to know how far $\pih$ is from $\xs$.
We define the \emph{radius of the invariant measure}
\[
    D_\ast:=\sqrt{d\,\Cinf}+\frac{g_\uparrow}{\alpha}:
\]
the first term is the radius of the cloud created by the noise, and the second one is the displacement of its centre due to the fixed-point defect $g_\uparrow$. For ULA, $D_\ast=\sqrt{d\Cinf}$.

\begin{lemma}[Radius of the invariant measure]\label{lem: radius}
    Under \cref{ass: V general,ass: G,ass: technical}, 
    \[
        \E_{Y\sim\pih}\abs{Y-\xs}^2\le D_\ast^2.
    \]
\end{lemma}

\begin{proof}
    The idea of the proof is to bound the second moment around $\xs$ of the chain started at $\xs$, uniformly in time, and then to pass to the limit, since this chain converges to $\pih$.
    
    Let $Z_k$ be the chain started at $Z_0=\xs$, fix the minibatches $\bth$, and let
    \[
        D_k:=\E\big[\abs{Z_k-\xs}^2\,\big|\,\bth\big]^{1/2},\qquad\text{so that }D_0=0 .
    \]
    We split one step of the chain into a part that compares two trajectories and a part that measures the defect of $\xs$ as a fixed point:
    \[
        Z_{k+1}-\xs=\underbrace{G\big(T_{\theta_k}(Z_k)+\sigma\xi_k\big)-G\big(T_{\theta_k}(\xs)\big)}_{=:A}+\underbrace{G\big(T_{\theta_k}(\xs)\big)-\xs}_{=:B}.
    \]

    We note that, by definition of the fixed-point defect, $\abs B\le h\,g_\uparrow$.
    Moreover, since $G$ is $1$-Lipschitz, $\abs A\le\abs{T_{\theta_k}(Z_k)-T_{\theta_k}(\xs)+\sigma\xi_k}$.
    To estimate the $L^2$ norm of $A$ given $\bth$, we observe that the noise $\xi_k$ is centred and independent of $Z_k$ given $\bth$, so the cross term vanishes in expectation, and $\E\abs{\xi_k}^2=d$.
    Since $Z_k,\xs\in K$ and $T_{\theta_k}$ is $L$-Lipschitz on $K$, we get
    \[
        \E\big[\abs A^2\,\big|\,\bth\big]\le\E\big[\abs{T_{\theta_k}(Z_k)-T_{\theta_k}(\xs)}^2\,\big|\,\bth\big]+\sigma^2d\le L^2D_k^2+\sigma^2d .
    \]
    By Minkowski's inequality in $L^2$, we obtain
    \[
        D_{k+1}\le\E\big[\abs A^2\,\big|\,\bth\big]^{1/2}+\abs B\le\varphi(D_k),\qquad\varphi(D):=\sqrt{L^2D^2+\sigma^2d}+h\,g_\uparrow ,
    \]
    and $\varphi$ is nondecreasing on $[0,\infty)$.
    
    Now, write $D_\ast=a+b'$, with $a:=\sqrt{d\,\Cinf}$ the noise radius and $b':=g_\uparrow/\alpha$ the displacement of the centre. These two quantities are characterised by
    \[
        L^2a^2+\sigma^2d=a^2\quad\Big(\text{since }\Cinf=\tfrac{\sigma^2}{1-L^2}\Big),\qquad Lb'+h\,g_\uparrow=b'\quad(\text{since }1-L=\alpha h).
    \]
    By the triangle inequality in $\R^2$, applied to the vectors $v_1 := (La,\sigma\sqrt d)$ and $v_2 :=(Lb',0)$,
    \[
        \sqrt{L^2(a+b')^2+\sigma^2d} = |v_1+v_2|\le|v_1|+|v_2|=\sqrt{L^2a^2+\sigma^2d}+Lb'=a+Lb',
    \]
    hence $\varphi(D_\ast)\le a+Lb'+h\,g_\uparrow=a+b'=D_\ast$.

    Since $D_0=0\le D_\ast$, $\varphi$ is nondecreasing and $\varphi(D_\ast)\le D_\ast$, we get $D_k\le D_\ast$ for every $k$. This bound does not depend on $\bth$, so averaging over the minibatches gives $\E\abs{Z_k-\xs}^2\le D_\ast^2$ for every $k$.

    By \cref{lem: invariant measure}, $\Law(Z_k)\to\pih$ weakly. Since $y\mapsto\abs{y-\xs}^2$ is continuous and nonnegative, it is lower semicontinuous and bounded below, so that by Portmanteau theorem
    \[
        \E_{Y\sim\pih}\abs{Y-\xs}^2\le\liminf_{k\to\infty}\E\abs{Z_k-\xs}^2\le D_\ast^2 .
    \]
\end{proof}

\begin{theorem}[General form of \cref{thm: upper}]\label{thm: upper general}
    Under \cref{ass: V general,ass: G,ass: technical}, for every $n\ge1$
    \[
        \KL(\mu_n\,\|\,\pih)\le c_n\,W_2^2(\mu_0,\pih),
    \]
    and for every $\varepsilon\in(0,1)$
    \[
        \mt(\varepsilon)\le\left\lceil\frac1{2\alpha h}\log\Big(1+\frac{W_2^2(\mu_0,\pih)}{4\Cinf\,\varepsilon^2}\Big)\right\rceil .
    \]
    Moreover $W_2(\mu_0,\pih)\le R_2+D_\ast$, where $R_2:=\big(\E\abs{X_0-\xs}^2\big)^{1/2}$.
\end{theorem}

\begin{proof}
    By \cref{ass: technical}(ii), $\mu_0\in\mathcal P_2(K)$, and $\pih\in\mathcal P_2(K)$ by \cref{lem: invariant measure}. Since $\pih$ is invariant, $\pih=\pih P^n$, and \cref{thm: harnack}(b) with $\mu=\mu_0$ and $\nu=\pih$ gives
    \[
        \KL(\mu_n\,\|\,\pih)=\KL(\mu_0P^n\,\|\,\pih P^n)\le c_n\,W_2^2(\mu_0,\pih).
    \]

    Let $W:=W_2(\mu_0,\pih)$. If $W=0$, then $\mu_0=\pih$, so $\mt(\varepsilon)=0$ and there is nothing to prove; assume $W>0$ and let $n\ge1$.
    By Pinsker's inequality, $\dist(\mu_n,\pih)\le\sqrt{\KL(\mu_n\|\pih)/2}$, so $\dist(\mu_n,\pih)\le\varepsilon$ as soon as $\KL(\mu_n\|\pih)\le2\varepsilon^2$.
    By the first part and the definition of $c_n$, this holds if
    \[
        \frac{L^{2n}}{2\Cinf(1-L^{2n})}\,W^2\le2\varepsilon^2,\qquad\text{that is,}\qquad\frac{L^{2n}}{1-L^{2n}}\le\frac1A,\quad A:=\frac{W^2}{4\Cinf\varepsilon^2}.
    \]
    Multiplying by $A(1-L^{2n})>0$, the last inequality is equivalent to $(1+A)L^{2n}\le1$, that is,
    \[
        2n\log\frac1L\ge\log(1+A).
    \]
    Since $\log\frac1L\ge1-L=\alpha h$, this holds as soon as $n\ge\frac1{2\alpha h}\log(1+A)$, and in particular for $n$ equal to the right-hand side of the claim rounded up.

    Finally, by the triangle inequality for $W_2$ and \cref{lem: radius}
    \[
        W_2(\mu_0,\pih)\le W_2(\mu_0,\delta_{\xs})+W_2(\delta_{\xs},\pih) \leq R_2+D_\ast .
    \]
\end{proof}

\emph{The case of ULA.} \Cref{thm: upper} follows from \cref{thm: upper general}, since $W_2(\mu_0,\pih)/\sqrt\Cinf\le\sqrt\alpha\,R_0+2\sqrt d$ for ULA under \cref{ass: P}.
Indeed, $\frac1\Cinf=\frac{\alpha(2-\alpha h)}2\le\alpha$; moreover $R_2^2=R_0^2+\Var\abs{X_0-\xs}\le R_0^2+\frac1\alpha$, by \cref{ass: P} applied to the $1$-Lipschitz function $x\mapsto\abs{x-\xs}$;
finally $g_\uparrow=0$, so that $D_\ast=\sqrt{d\,\Cinf}$. Hence
\[
    \frac{R_2+D_\ast}{\sqrt\Cinf}\le\sqrt\alpha\,R_2+\sqrt d\le\sqrt\alpha\,R_0+1+\sqrt d\le\sqrt\alpha\,R_0+2\sqrt d .
\]
For the other algorithms, under \cref{ass: P general}, the same estimate follows with the additional term $g_\uparrow/\alpha$ in $D_\ast$: since $\frac1\Cinf\le\alpha$, the same bound holds with $g_\uparrow/\sqrt\alpha$ added inside the square.

The bounds of \cref{thm: A general,thm: upper general} quantify the effects of the initial distance and the curvature bounds. For ULA, a uniform comparison of their ratio in a dimension-dependent regime also requires control of
$\log(\sqrt\alpha R_0)/\log(\sqrt\alpha R_0/\sqrt d)$.
The following fixed-dimensional example shows that the leading large-$R_0$ coefficient necessarily depends on the initial direction through the condition number, even when $\alpha,\beta,d,h$ and $R_0$ are specified.

\begin{example}[Dependence on orientation]\label{ex: kappa}
    Consider ULA for $V(x)=\frac12\inner x{Hx}$, where $H$ is symmetric with eigenvalues in $[\alpha,\beta]$, and both $\alpha$ and $\beta$ are eigenvalues, with unit eigenvectors $e_\alpha$ and $e_\beta$; thus $\xs=0$.
    We start from $x_0=R_0e$, where $e\in\{e_\alpha,e_\beta\}$ has eigenvalue $\lambda\in\{\alpha,\beta\}$, and we let $a:=1-\lambda h$.
    With $A:=I-hH$, we have $X_n=A^nx_0+\sigma\sum_{k<n}A^{n-1-k}\xi_k$, so that
    \[
        \mu_n=\mathcal N\big(a^nR_0\,e,\ \Sigma_\infty(I-A^{2n})\big),\qquad\pih=\mathcal N(0,\Sigma_\infty),\qquad\Sigma_\infty:=\sigma^2(I-A^2)^{-1}.
    \]
    Let $s^2:=\frac{\sigma^2}{1-a^2}$ be the variance of $\pih$ in the direction $e$. We show that, for every $\varepsilon\in(0,1)$, as $R_0\to\infty$ with everything else fixed,
    \[
        \mt(\varepsilon)=\frac{\log R_0}{\log(1/a)}+O(1).
    \]

    \emph{Lower bound.} Under $\mu_n$, $\inner xe\sim\mathcal N\big(a^nR_0,s^2(1-a^{2n})\big)$, and under $\pih$, $\inner xe\sim\mathcal N(0,s^2)$. Testing the event $\{\inner xe>a^nR_0/2\}$ and using the Gaussian tail bound, we get $\dist(\mu_n,\pih)\ge1-2e^{-a^{2n}R_0^2/(8s^2)}$, which is larger than $\varepsilon$ as long as $a^nR_0>c_\varepsilon s$, with $c_\varepsilon:=\sqrt{8\log\frac2{1-\varepsilon}}$. Hence
    \[
        \mt(\varepsilon)\ge\frac1{\log(1/a)}\log\frac{R_0}{c_\varepsilon s} .
    \]

    \emph{Upper bound.} The covariances commute, and $\Sigma_\infty^{-1}\Sigma_\infty(I-A^{2n})=I-A^{2n}$. The formula for the relative entropy between Gaussian measures gives, with $a_1,\dots,a_d$ the eigenvalues of $A$ and $\psi(u):=-u-\log(1-u)$,
    \[
        \KL(\mu_n\,\|\,\pih)=\frac12\sum_{i=1}^d\psi(a_i^{2n})+\frac{a^{2n}R_0^2}{2s^2}.
    \]
    The first term does not depend on $R_0$ and tends to $0$: let $n_\varepsilon$ be such that it is at most $\varepsilon^2$ for $n\ge n_\varepsilon$. The second term is at most $\varepsilon^2$ as soon as $a^nR_0\le\sqrt2\,\varepsilon s$. By Pinsker's inequality, $\dist(\mu_n,\pih)\le\sqrt{\KL(\mu_n\|\pih)/2}\le\varepsilon$ for these $n$, hence
    \[
        \mt(\varepsilon)\le\max\Big\{n_\varepsilon,\ \Big\lceil\frac1{\log(1/a)}\log\frac{R_0}{\sqrt2\,\varepsilon s}\Big\rceil\Big\}.
    \]

    \emph{Conclusion.} The two starts have the same $R_0$, and the same $\alpha$, $\beta$, $d$ and $h$. Started along $e_\alpha$, the leading coefficient of $\log R_0$ in the mixing time is $\frac1{\log(1/(1-\alpha h))}$; started along $e_\beta$, it is $\frac1{\log(1/(1-\beta h))}$.
    Hence a lower bound depending only on these quantities has leading coefficient at most the second one, an upper bound at least the first one, and their ratio is at least
    \[
        \frac{\log(1/(1-\beta h))}{\log(1/(1-\alpha h))}\ge\kappa,
    \]
    since $u\mapsto\frac1u\log\frac1{1-u}$ is nondecreasing.
    The unrounded sufficient condition in \cref{thm: A general} gives a lower bound with leading coefficient $\frac1{\log(1/\ell)}=\frac1{\log(1/(1-\beta h))}$.
    The leading coefficient in the upper bound of \cref{thm: upper general} is $\frac1{\alpha h}$, which is asymptotic to $\frac1{\log(1/(1-\alpha h))}$ as $\alpha h\to0$.
    These are statements about $R_0\to\infty$ at fixed dimension; they do not provide a uniform factor-$\kappa$ bracket for every dimension-dependent distant start.
\end{example}

\subsection{No cutoff from a warm start}\label{app: no cutoff from a warm start}\label{app: warm}

Cutoff requires the distance to equilibrium to stay close to $1$ for a long time. Since this distance never increases, this is impossible if the chain starts from a measure which is already at distance bounded away from $1$ from $\pih$.
This simple observation holds for any sequence of Markov chains, and it explains why in \cref{thm: A,thm: B} the initial condition has to become colder and colder.

\begin{proposition}[No cutoff from a warm start]\label{prop: warm}
    Let $P^{(d)}$ be Markov kernels with invariant measures $\pih^{(d)}$ and initial distributions $\mu_0^{(d)}$, indexed by $d\ge1$. Write $\mu_n^{(d)}:=\mu_0^{(d)}(P^{(d)})^n$.
        Assume that there is $\delta\in(0,1]$ such that
        \[
            \dist\big(\mu_0^{(d)},\pih^{(d)}\big)\le1-\delta\qquad\text{for every }d.
        \]
        Then the sequence does not exhibit cutoff.
        
        The condition above holds whenever the initial distributions are uniformly warm, in any of the following senses: there is $M\ge0$ such that, for every $d$,
        \begin{enumerate}[label=(\roman*)]
            \item $\frac{\mathrm d\mu_0^{(d)}}{\mathrm d\pih^{(d)}}\le M$, and then $\delta=\frac1M$;
            \item $\chi^2(\mu_0^{(d)}\|\pih^{(d)})\le M$, and then $\delta=\frac1{2(1+M)}$;
            \item $\KL(\mu_0^{(d)}\|\pih^{(d)})\le M$, or $D_q(\mu_0^{(d)}\|\pih^{(d)})\le M$ for some $q>1$, and then $\delta=\frac12e^{-M}$.
        \end{enumerate}
\end{proposition}

\begin{proof}
    We drop the index $d$ when it plays no role.

    Fix $\varepsilon\in(0,\min\{\delta,\frac12\})$. Since $\varepsilon<\delta$, the chain is already at distance at most $1-\varepsilon$ from equilibrium at time $0$:
    \[
        \dist\big(\mu_0^{(d)},\pih^{(d)}\big)\le1-\delta<1-\varepsilon,\qquad\text{hence}\qquad\mt^{(d)}(1-\varepsilon)=0\quad\text{for every }d.
    \]
    We distinguish two cases. If $\dist(\mu_0^{(d)},\pih^{(d)})\le\varepsilon$ for infinitely 
    many $d$, then $\mt^{(d)}(\varepsilon)=0$ for those $d$, so that $\liminf_d\mt^{(d)}(\varepsilon)=0$ and the first condition in \eqref{eq: cutoff} fails. Otherwise, for $d$ large
    $\dist(\mu_0, \pih)>\varepsilon$, so $\mt(\varepsilon) \ge 1$ and $\mt(1-\varepsilon)=0$, hence for those $d$
    \[
    \frac{\mw(\varepsilon)}{\mt(1-\varepsilon)} = \frac{\mt(\varepsilon)}{\mt(1-\varepsilon)} = \infty
    \]
    and the second condition in \eqref{eq: cutoff} fails.

    It remains to show that each of the conditions (i)--(iii) gives a lower bound on $1-\dist(\mu_0,\pih)$.
    In each case $\mu_0$ is absolutely continuous with respect to $\pih$, since otherwise the divergences are infinite; let $\varphi:=\mathrm d\mu_0/\mathrm d\pih$. We use two facts.
    \begin{itemize}
        \item \emph{Overlap.} The total variation distance is the mass that $\mu_0$ and $\pih$ do not share:
        \begin{equation}\label{eq: tv overlap}
            1-\dist(\mu_0,\pih)=\int\min\{\varphi,1\}\,d\pih .
        \end{equation}
        \item \emph{Bhattacharyya coefficient.} The quantity $B:=\int\sqrt\varphi\,d\pih$ satisfies
        \begin{equation}\label{eq: bhattacharyya}
            B^2\le2\big(1-\dist(\mu_0,\pih)\big).
        \end{equation}
        Indeed, writing $\sqrt\varphi=\sqrt{\min\{\varphi,1\}\max\{\varphi,1\}}$, the Cauchy--Schwarz inequality gives
        \[
            B^2\le\int\min\{\varphi,1\}\,d\pih\cdot\int\max\{\varphi,1\}\,d\pih .
        \]
        The first integral is $1-\dist(\mu_0,\pih)$ by \eqref{eq: tv overlap}. Since $\max\{\varphi,1\}=\varphi+1-\min\{\varphi,1\}$, the second one is $1+\dist(\mu_0,\pih)\le2$.
    \end{itemize}
    By \eqref{eq: bhattacharyya}, in cases (ii) and (iii) it suffices to bound $B$ from below.

    \emph{(i) Bounded density.} Since $\int\varphi\,d\pih=1$, the bound $\varphi\le M$ forces $M\ge1$. Then
    \[
        \min\{\varphi,1\}\ge\frac\varphi M :
    \]
    this is clear if $\varphi\le1$, and if $\varphi>1$ it follows from $\varphi\le M$. Integrating and using \eqref{eq: tv overlap},
    \[
        1-\dist(\mu_0,\pih)\ge\frac1M\int\varphi\,d\pih=\frac1M .
    \]

    \emph{(ii) Warm start in $\chi^2$.} We write $1=\int\varphi\,d\pih=\int\varphi^{1/3}\varphi^{2/3}\,d\pih$ and apply Hölder's inequality with exponents $\frac32$ and $3$:
    \[
        1\le\Big(\int\sqrt\varphi\,d\pih\Big)^{2/3}\Big(\int\varphi^2\,d\pih\Big)^{1/3}=B^{2/3}\big(1+\chi^2(\mu_0\|\pih)\big)^{1/3}.
    \]
    Raising to the power $3$ and using \eqref{eq: bhattacharyya},
    \[
        1-\dist(\mu_0,\pih)\ge\frac{B^2}2\ge\frac1{2\big(1+\chi^2(\mu_0\|\pih)\big)}\ge\frac1{2(1+M)} .
    \]

    \emph{(iii) Warm start in $\KL$ or Rényi.} We write $B$ as an expectation under $\mu_0$ and apply Jensen's inequality to the concave function $\log$:
    \[
        \log B=\log\int\varphi^{-1/2}\,d\mu_0\ge-\frac12\int\log\varphi\,d\mu_0=-\frac12\KL(\mu_0\|\pih).
    \]
    Hence, by \eqref{eq: bhattacharyya},
    \[
        1-\dist(\mu_0,\pih)\ge\frac{B^2}2\ge\frac12e^{-\KL(\mu_0\|\pih)}\ge\frac12e^{-M},
    \]
    which is the Bretagnolle--Huber inequality.
    The case of the Rényi divergence follows, since $\KL\le D_q$ for $q>1$ \cite{vanErvenHarremoes2014}.
\end{proof}

\subsection{Starting far from the minimizer}\label{app: initialization far from the minimizer}\label{app: A}

In this subsection we prove \cref{thm: A,cor: A}: a lower bound on the mixing time when the chain starts far from the minimizer $\xs$.

In this regime the most visible difference between $\mu_n$ and $\pih$ is their position: $\pih$ is concentrated around $\xs$, at distance of order $\sqrt{d/\alpha}$, while $\mu_n$ needs time to get there. The statistic is therefore the distance from the minimizer,
\[
    f(x):=\abs{x-\xs}.
\]
The proof of \cref{thm: A general} combines three estimates:
\begin{itemize}
    \item under $\mu_n$, the mean of $f$ is at least $\ell^nR_0-\frac{g_0}\beta-\frac{\bar s}{h\beta}$ (see \cref{lem: lower recursion}): the mean distance from $\xs$ decreases at most by the factor $\ell=1-\beta h$ per step, up to an additive loss due to the gradient at $\xs$ and to the constraint;
    \item under $\pih$, the mean of $f$ is at most $D_\ast$, which is of order $\sqrt{d/\alpha}$ (see \cref{lem: radius});
    \item since $f$ is $1$-Lipschitz, its fluctuations are of order $\sqrt\Cinf$ under both measures, independently of the dimension (see \cref{lem: conditional poincare}).
\end{itemize}
For the last estimate we condition on the minibatches: given them, $X_n$ is a Lipschitz function of the initial condition and of the Gaussian noises, to which the Poincaré inequality applies.

The statistic only sees the distance from $\xs$, and therefore stops working when the chain enters the ball of radius about $D_\ast$ around $\xs$, where most of the mass of $\pih$ lies: from then on, $f$ takes values of the same order under $\mu_n$ and under $\pih$.
This is why \cref{thm: A} requires the start to be far from $\xs$ compared with $\sqrt{d/\alpha}$. Distinguishing $\mu_n$ from $\pih$ close to $\xs$ requires a different statistic, which we use in \cref{app: B}.

We set
\[
    D_A:=D_\ast+\frac{g_0}{\beta}+\frac{\bar s}{h\beta},
\]
where the constants are those of \cref{app: spill}.

\begin{lemma}[Lower recursion]\label{lem: lower recursion}
    Under \cref{ass: V general,ass: G,ass: technical}, assume that $X_0\in K$ almost surely and let $R_0:=\E\abs{X_0-\xs}$. Then, for every sequence of minibatches $\bth$ and every $n\ge0$,
    \[
        \E\big[\abs{X_n-\xs}\,\big|\,\bth\big]\ge\ell^nR_0-(1-\ell^n)\Big(\frac{g_0}\beta+\frac{\bar s}{h\beta}\Big).
    \]
\end{lemma}

\begin{proof}
    We compare each step of the chain with a pure noise step from the same point. The gradient brings the chain closer to $\xs$ by at most $h\beta\abs{X_k-\xs}+hg_0$, while the pure noise step, followed by $G$, decreases the mean distance from $\xs$ by at most $\bar s$. This gives a linear recursion for the mean distance, conditionally on the minibatches.

    Fix $k\ge0$ and let $\tilde X_{k+1}:=G(X_k+\sigma\xi_k)$ be the point reached from $X_k$ with the same noise, but without the gradient step.
    The arguments of $G$ in $X_{k+1}=G\big(T_{\theta_k}(X_k)+\sigma\xi_k\big)$ and in $\tilde X_{k+1}$ differ by $T_{\theta_k}(X_k)-X_k=-h\nabla V_{\theta_k}(X_k)$, and $G$ is $1$-Lipschitz, so
    \[
        \abs{X_{k+1}-\tilde X_{k+1}}\le h\abs{\nabla V_{\theta_k}(X_k)} .
    \]

    We compare it with the gradient at $\xs$. Both $X_k$ and $\xs$ lie in $K$.
    Since $K$ is convex, the whole segment between them lies in $K$, where $\alpha I_d\preceq\nabla^2V_{\theta_k}\preceq\beta I_d$ by \cref{ass: V general}, so that $\norm{\nabla^2V_{\theta_k}}\le\beta$ on the segment. By the fundamental theorem of calculus,
    \[
        \abs{\nabla V_{\theta_k}(X_k)-\nabla V_{\theta_k}(\xs)}=\abs{\int_0^1\nabla^2V_{\theta_k}\big(\xs+t(X_k-\xs)\big)(X_k-\xs)\,dt}\le\beta\abs{X_k-\xs}.
    \]
    By the triangle inequality and the definition $g_0=\sup_\theta\abs{\nabla V_\theta(\xs)}$,
    \[
        \abs{\nabla V_{\theta_k}(X_k)}\le\abs{\nabla V_{\theta_k}(X_k)-\nabla V_{\theta_k}(\xs)}+\abs{\nabla V_{\theta_k}(\xs)}\le\beta\abs{X_k-\xs}+g_0 .
    \]

    By the reverse triangle inequality and the two previous bounds,
    \[
        \abs{X_{k+1}-\xs}\ge\abs{\tilde X_{k+1}-\xs}-\abs{X_{k+1}-\tilde X_{k+1}}\ge\abs{\tilde X_{k+1}-\xs}-h\beta\abs{X_k-\xs}-hg_0 .
    \]

    Given $\bth$, the position $X_k$ is determined by $(X_0,\xi_0,\dots,\xi_{k-1})$, of which $\xi_k$ is independent.
    Since $X_k\in K$, the definition of the spill, applied at the point $x=X_k$, gives
    \[
        \E\big[\abs{\tilde X_{k+1}-\xs}\,\big|\,\bth,X_0,\xi_0,\dots,\xi_{k-1}\big]\ge\abs{X_k-\xs}-\bar s .
    \]
    Taking the same conditional expectation in the bound of the previous step, and then the expectation given $\bth$, we obtain, with $a_k:=\E\big[\abs{X_k-\xs}\,\big|\,\bth\big]$ and $\ell=1-\beta h$,
    \[
        a_{k+1}\ge\ell\,a_k-(hg_0+\bar s).
    \]

    Since $X_0$ is independent of $\bth$, $a_0=R_0$. Hence by induction
    \[
        a_n\ge\ell^nR_0-(hg_0+\bar s)\sum_{j=0}^{n-1}\ell^j=\ell^nR_0-(hg_0+\bar s)\,\frac{1-\ell^n}{1-\ell}.
    \]
    The claim follows from $1-\ell=h\beta$, which gives $\frac{hg_0+\bar s}{1-\ell}=\frac{g_0}\beta+\frac{\bar s}{h\beta}$.
\end{proof}

The following example shows that the loss $g_0/\beta$ in \cref{lem: lower recursion} cannot be improved: without noise, the bound of the lemma is attained with equality.

\begin{example}[The constraint term is sharp]\label{ex: sharp}
    Let $d=1$, $K=[0,\infty)$ and $V(x)=\frac\beta2(x+m)^2$ with $m>0$.
    The unconstrained minimizer $-m$ of $V$ lies outside $K$, so the constraint is active at $\xs=0$, and $g_0=\abs{V'(\xs)}=\beta m$, that is, $\frac{g_0}\beta=m$.
    Consider the projected gradient iteration without noise, $x_{n+1}=\Pi_K\big(x_n-hV'(x_n)\big)$, started at $x_0=R_0>0$.
    As long as $x_n-hV'(x_n)\ge0$ the projection does not act, and since $h\beta=1-\ell$,
    \[
        x_{n+1}=x_n-h\beta(x_n+m)=\ell\,x_n-(1-\ell)\,m,\qquad\text{that is,}\qquad x_{n+1}+m=\ell\,(x_n+m).
    \]
    Thus the gradient step contracts the distance from the unconstrained minimizer $-m$, not from $\xs$. Hence $x_n+m=\ell^n(R_0+m)$, and
    \[
        \abs{x_n-\xs}=x_n=\ell^nR_0-(1-\ell^n)\,\frac{g_0}\beta,
    \]
    which is the bound of \cref{lem: lower recursion}, without the spill term, attained with equality.
    The iteration approaches $\xs$ faster than at rate $\ell$, because it is attracted by a point at distance $\frac{g_0}\beta$ beyond $\xs$.
\end{example}

\begin{theorem}[General form of \cref{thm: A}]\label{thm: A general}
    Under \cref{ass: V general,ass: G,ass: P general,ass: technical}, let $\varepsilon\in(0,1)$. If
    \begin{equation}\label{eq: A condition general}
        \ell^nR_0>D_A+\sqrt{8\Cinf/\varepsilon},
    \end{equation}
    then $\dist(\mu_n,\pih)>1-\varepsilon$. Consequently, whenever the logarithm is positive,
    \[
        \mt(1-\varepsilon)\ge\frac1{\log(1/\ell)}\log\frac{R_0}{D_A+\sqrt{8\Cinf/\varepsilon}}\ge\frac1{2\beta h}\log\frac{R_0}{D_A+\sqrt{8\Cinf/\varepsilon}}.
    \]
\end{theorem}

\begin{proof}
    We apply Chebyshev's test (see \cref{lem: chebyshev}) to the laws conditional on $\bth$, with the event $\{f>u\}$; the fluctuations of $f$ are controlled by \cref{lem: conditional poincare}. The threshold $u$ and the bounds that we use on the conditional means and variances do not depend on $\bth$, so we can then average over $\bth$.

    Let
    \[
        a:=\ell^nR_0-\frac{g_0}\beta-\frac{\bar s}{h\beta},\qquad\Delta:=a-D_\ast,\qquad u:=\frac{a+D_\ast}2 .
    \]
    We will see that $\mathbb{E}_{\mu_n} f \geq a$ and $\E_{\pih} f \leq D_\ast$, so that $\E_{\mu_n}f - \E_{\pih} f \geq\Delta$ and $u$ is its midpoint:
    $a=u+\frac\Delta2$ and $D_\ast=u-\frac\Delta2$. Since $D_A=D_\ast+\frac{g_0}\beta+\frac{\bar s}{h\beta}$, condition \eqref{eq: A condition general} reads
    \[
        \Delta>\sqrt{8\Cinf/\varepsilon},\qquad\text{that is,}\qquad\frac{4\Cinf}{\Delta^2}<\frac\varepsilon2 .
    \]
    We show that the event $\{f>u\}$ has probability larger than $1-\frac\varepsilon2$ under $\mu_n$ and smaller than $\frac\varepsilon2$ under $\pih$.

    Fix $\bth$. By \cref{lem: lower recursion}, and since $1-\ell^n\le1$,
    \[
        \E\big[f(X_n)\,\big|\,\bth\big]\ge\ell^nR_0-(1-\ell^n)\Big(\frac{g_0}\beta+\frac{\bar s}{h\beta}\Big)\ge a=u+\frac\Delta2 .
    \]
    Since $f$ is $1$-Lipschitz, \cref{lem: conditional poincare} gives $\Var(f(X_n)\mid\bth)\le\Cinf$. By Chebyshev's inequality, applied to the conditional law of $X_n$ given $\bth$,
    \[
        \P\big(f(X_n)\le u\,\big|\,\bth\big)\le\frac{4\Cinf}{\Delta^2}<\frac\varepsilon2 .
    \]
    Averaging over $\bth$ gives $\mu_n(f\le u)<\frac\varepsilon2$, hence $\mu_n(f>u)>1-\frac\varepsilon2$.

    We now want to estimate the probability of $\{f > u\}$ under $\pih$. We cannot apply \cref{lem: conditional poincare} to $\pih$ directly, so we approximate it by the chain $Z_m$ started at $Z_0=\xs$, whose law converges to $\pih$.
    Fix $\bth$. The proof of \cref{lem: radius} gives $\E[f(Z_m)^2\mid\bth]\le D_\ast^2$, hence, by Jensen's inequality,
    \[
        \E\big[f(Z_m)\,\big|\,\bth\big]\le D_\ast=u-\frac\Delta2 .
    \]
    The deterministic start $\xs$ satisfies \cref{ass: P general} with $c_0=0$. Thus \cref{lem: conditional poincare} gives $\Var(f(Z_m)\mid\bth)\le\Cinf$.
    Applying Chebyshev's inequality conditionally on $\bth$ and then averaging over $\bth$ yields
    \[
        \P\big(f(Z_m)>u\big)\le\frac{4\Cinf}{\Delta^2} \qquad\text{for every }m\ge0 .
    \]

    Since $f$ is continuous, $\{f>u\}$ is open. Since $\Law(Z_m)\to\pih$ weakly (see \cref{lem: invariant measure}), the Portmanteau theorem gives
    \[
        \pih(f>u)\le\liminf_{m\to\infty}\P\big(f(Z_m)>u\big)\le\frac{4\Cinf}{\Delta^2}<\frac\varepsilon2 .
    \]

    Therefore, testing the event $\{f>u\}$,
    \[
        \dist(\mu_n,\pih)\ge\mu_n(f>u)-\pih(f>u)>\Big(1-\frac\varepsilon2\Big)-\frac\varepsilon2=1-\varepsilon .
    \]

    Condition \eqref{eq: A condition general} holds for every integer $n$ with
    \[
        n<\frac1{\log(1/\ell)}\log\frac{R_0}{D_A+\sqrt{8\Cinf/\varepsilon}},
    \]
    and for all these $n$ we have $\dist(\mu_n,\pih)>1-\varepsilon$; hence $\mt(1-\varepsilon)$ is at least the right-hand side. The second inequality of the claim follows from $\log\frac1\ell\le\frac{\beta h}{1-\beta h}\le2\beta h$, since $\beta h\le\frac12$.
\end{proof}

Of the initial distribution, the theorem only uses the mean distance $R_0$ and the bound $\CP(\mu_0)\le\Cinf$ of \cref{ass: P general}.
The gradient noise only enters through its value at the single point $\xs$, in $g_0$ and $g_\uparrow$, and the constraint through $\bar s$ and $g_0$.

\emph{The case of ULA.} For ULA, $g_0=\bar s=g_\uparrow=0$, so that $D_A=\sqrt{d\,\Cinf}$. Since $\Cinf=\frac2{\alpha(2-\alpha h)}\le\frac2\alpha$, we have $\sqrt\alpha\,D_A\le\sqrt{2d}$ and $\sqrt{8\alpha\Cinf/\varepsilon}\le4/\sqrt\varepsilon$.
Hence \eqref{eq: A condition} implies \eqref{eq: A condition general}, and \cref{thm: A} follows from \cref{thm: A general}.
For the other algorithms, $\sqrt\alpha\,D_A\le\sqrt{2d}+\mathcal E$, with $\mathcal E$ as in \cref{cor: A general}: the same conclusion holds with $\mathcal E$ added to the right-hand side of \eqref{eq: A condition}.

\begin{corollary}[General form of \cref{cor: A}]\label{cor: A general}
    Consider, for each dimension $d$, one of the algorithms \eqref{eq: catena} satisfying \cref{ass: V general,ass: G,ass: noise,ass: P general,ass: technical}, with $\sup_d\eta<\infty$. Let
    \[
        \mathcal E:=\sqrt\alpha\,\Big(\frac{g_\uparrow}\alpha+\frac{g_0}\beta+\frac{\bar s}{h\beta}\Big).
    \]
    If $\frac1\kappa\log\frac{\sqrt\alpha\,R_0}{\sqrt d+\mathcal E}\to\infty$, then there is cutoff, with window $\mw(\varepsilon)=O\big(\frac1{\alpha h}\log\frac1\varepsilon\big)$.
\end{corollary}

\begin{proof}
    Fix $\varepsilon\in(0,\frac12)$. As in the proof of \cref{thm: A}, and using $d\ge1$,
    \[
        \sqrt\alpha\,\Big(D_A+\sqrt{8\Cinf/\varepsilon}\Big)\le\sqrt{2d}+\mathcal E+\frac4{\sqrt\varepsilon}\le c_\varepsilon\big(\sqrt d+\mathcal E\big),\qquad c_\varepsilon:=\sqrt2+\frac4{\sqrt\varepsilon}.
    \]
    By \cref{thm: A general}, eventually
    \[
        \alpha h\,\mt(1-\varepsilon)\ge\frac{\alpha h}{2\beta h}\log\frac{\sqrt\alpha\,R_0}{c_\varepsilon(\sqrt d+\mathcal E)}=\frac1{2\kappa}\log\frac{\sqrt\alpha\,R_0}{\sqrt d+\mathcal E}-\frac{\log c_\varepsilon}{2\kappa}\longrightarrow\infty,
    \]
    since $\kappa\ge1$. \Cref{cor: criterion general} gives the claim.
\end{proof}

For ULA, $\eta=0$ and $\mathcal E=0$, and the condition of \cref{cor: A general} reads $\frac1{2\kappa}\log\frac{\alpha R_0^2}d\to\infty$, which is \eqref{eq: A cutoff}: this proves \cref{cor: A}.
The start must lie outside the bulk of $\pih$, $R_0\gg\sqrt{d/\alpha}$, by a margin that grows like $e^{\kappa}$.
For SGLD, $\bar s=0$ and $g_\uparrow=g_0$, so $\mathcal E\le2g_0/\sqrt\alpha$, and the condition is equivalent to $\frac1\kappa\log\frac{\alpha R_0^2}{d+g_0^2/\alpha}\to\infty$: the displacement $g_0/\alpha$ caused by the gradient noise at $\xs$ must also be small compared with $R_0$.

\begin{remark}[Small step sizes]\label{rem: small step sizes}
    By \cref{prop: spill}, the term $\frac{\bar s}{h\beta}$ is at most of order $\frac1{\beta\sqrt h}$, a bound which blows up as $h\to0$.
    As a consequence, for the projected algorithms \cref{cor: A general}, with the error term $\mathcal E$ bounded through \cref{prop: spill}, does not apply if $h$ is sent to $0$ too fast:
    for a half-space, its condition requires in addition $\frac1\kappa\log(\beta R_0\sqrt h)\to\infty$, which fails, for instance, if $h\le1/(\beta R_0)^2$.
    We believe this is an artefact of our proof rather than a feature of the algorithm.
    The loss comes from \cref{lem: lower recursion}, which charges the worst-case spill $\bar s$ at every step, as if the chain always sat on $\partial K$.
    For a sufficiently regular boundary, we expect the cumulative push of the projection to behave like the local time at $\partial K$ of the reflected Langevin diffusion, which does not depend on $h$.
\end{remark}

\subsection{Quasi-isotropic potentials}\label{app: quasi-isotropic potentials}\label{app: B}

In this subsection we prove \cref{thm: B,cor: B}: a lower bound on the mixing time from initial distributions satisfying the Poincaré bound, in particular from $X_0=\xs$.

When the chain starts close to the minimizer, the statistic $\abs{x-\xs}$ of \cref{app: A} may no longer distinguish its law from equilibrium.
We instead compare their \emph{widths}: the initial Poincaré bound controls the width of $\mu_n$ from above, while the curvature bounds control that of $\pih$ from below. For quasi-isotropic potentials these estimates leave a detectable deficit of width for sufficiently concentrated starts.
We measure the width of a probability measure $\nu$ by
\[
    \Tr\Cov(\nu)=\sum_{i=1}^d\Var_\nu(x_i)=\E_\nu\abs{x-\E_\nu x}^2,
\]
that is, by the variance summed over all directions or, equivalently, by the mean squared distance from the centre of $\nu$. Accordingly, the statistic is the squared distance from the centre of $\mu_n$,
\[
    f(x):=\abs{x-m_n}^2,\qquad m_n:=\E X_n .
\]
Its mean is $\Tr\Cov(\mu_n)$ under $\mu_n$, and $\Tr\Cov(\pih)$ plus the squared distance between the two centres under $\pih$, which only increases the gap between the two means.

Consider ULA. The proof of \cref{thm: B general} combines three estimates, proved below:
\begin{itemize}
    \item $\Tr\Cov(\mu_n)\le d\,\Cinf\big[1-(1-c_0)L^{2n}\big]$ (see \cref{lem: widths}(a)): the deficit relative to the reference width $d\Cinf$ decays at the slow rate $L=1-\alpha h$;
    \item $\Tr\Cov(\pih)\ge d\rho\,\Cinf$ (see \cref{lem: widths}(b)), where $\rho\le1$ is defined below and equals $1$ for an isotropic potential;
    \item the standard deviation of $f$ is bounded on the scale $\sqrt d\,\Cinf$, together with a term due to the difference of the two means (see \cref{lem: poincare squared distance}, with the Poincaré constants of \cref{prop: poincare orbit}); the proof absorbs that extra term into the separating gap.
\end{itemize}

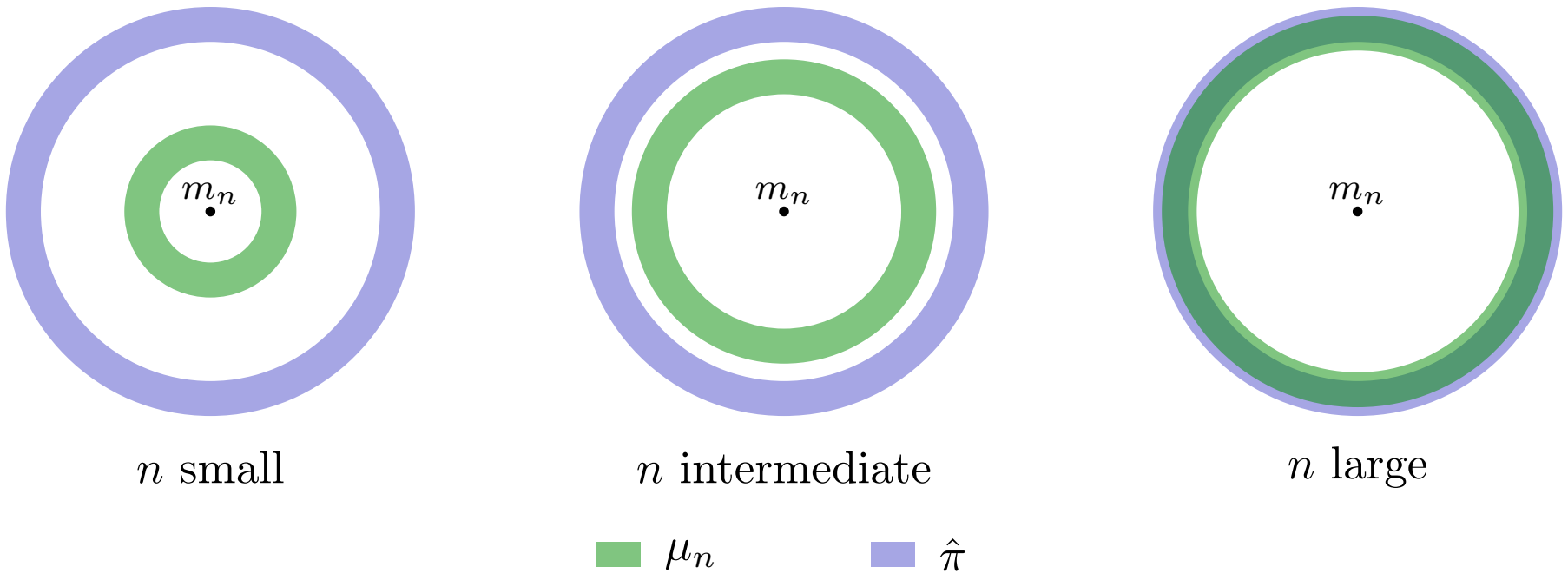
\begin{figure}[ht]
    \centering
    \begin{tikzpicture}[scale=0.95]
        \colorlet{picol}{blue!70!black}
        \colorlet{mucol}{green!55!black}
        \def\th{0.14}
        \def\R{1.5}
        \foreach \x/\r/\lab in {0/0.55/{$n$ small},4.6/1.08/{$n$ intermediate},9.2/1.43/{$n$ large}}{
            \begin{scope}[xshift=\x cm]
                \fill[picol,opacity=0.35,even odd rule] (0,0) circle ({\R+\th}) (0,0) circle ({\R-\th});
                \fill[mucol,opacity=0.5,even odd rule] (0,0) circle ({\r+\th}) (0,0) circle ({\r-\th});
                \fill (0,0) circle (0.04);
                \node[above,inner sep=1.5pt,font=\scriptsize] at (0,0) {$m_n$};
                \node[font=\small] at (0,-2.05) {\lab};
            \end{scope}
        }
        \begin{scope}[yshift=-2.75cm,xshift=3.1cm]
            \fill[mucol,opacity=0.5] (0,-0.1) rectangle (0.35,0.1);
            \node[right,font=\small] at (0.4,0) {$\mu_n$};
            \fill[picol,opacity=0.35] (2.2,-0.1) rectangle (2.55,0.1);
            \node[right,font=\small] at (2.6,0) {$\pih$};
        \end{scope}
    \end{tikzpicture}
    \caption{Schematic two-dimensional picture of the shells on which $\mu_n$ and $\pih$ concentrate in high dimension. As $n$ grows, the shell of $\mu_n$ widens towards that of $\pih$, while their thickness stays of order $\sqrt\Cinf$.
    The test distinguishes the two measures as long as the shells are disjoint.}
    \label{fig: shells}
\end{figure}

The following heuristic gives the geometric intuition behind \cref{thm: B general}; it is made rigorous by \cref{lem: widths,lem: poincare squared distance} below.
Consider the isotropic case, and the chain started at $\xs$, so that $c_0=0$ (see \cref{fig: shells}).
In high dimension, each of the two measures is concentrated near a sphere centred at $m_n$: its radius is $\sqrt{\Tr\Cov}$, of order $\sqrt{d\,\Cinf}$, while its thickness is of order $\sqrt\Cinf$ and does not grow with $d$.
The shell of $\mu_n$ is smaller than that of $\pih$, and the difference of their radii is of order $\sqrt{d\,\Cinf}\,L^{2n}$: the two shells are disjoint as long as $L^{2n}\gg d^{-1/2}$.
The statistic $f$ tells on which shell $x$ lies, so Chebyshev's test (see \cref{lem: chebyshev}) distinguishes $\mu_n$ from $\pih$ up to times of order $\frac{\log d}{4\alpha h}$, while the window is of order $\frac1{\alpha h}$ (see \cref{thm: window general}): this gives cutoff as $d\to\infty$.

For an anisotropic potential the directions relax at different rates, between $\ell=1-\beta h$ and $L=1-\alpha h$, and the trace does not see how the width is distributed among them.
Our bounds therefore use the worst rate in each case: the upper bound on $\Tr\Cov(\mu_n)$ uses the slowest rate $L$, while the lower bound on $\Tr\Cov(\pih)$ only uses the co-Lipschitz constant $\ell$ of the gradient step,
and gives $d\sigma^2/(1-\ell^2)=d\rho\,\Cinf$ instead of $d\sigma^2/(1-L^2)=d\,\Cinf$, where
\[
    \rho:=\frac{1-L^2}{1-\ell^2}=\frac{\alpha(2-\alpha h)}{\beta(2-\beta h)}\in\Big[\frac1\kappa,1\Big]
\]
(the lower bound follows from $2-\alpha h\ge2-\beta h$; in particular $1-\rho\le\kappa-1$). Hence the bounds only guarantee that the means differ by $d\,\Cinf\big[(1-c_0)L^{2n}-(1-\rho)\big]$.
The loss $1-\rho$ does not decay with $n$: the test works only while $(1-c_0)L^{2n}>1-\rho$, and gives cutoff only if $\rho\to1$, that is, if $\kappa\to1$.
The condition $c_0\le\bar c<1$ provides a fixed deficit relative to the reference scale $d\Cinf$. It guarantees a deficit relative to the stationary width only after the anisotropy and other correction terms have been taken into account.

We now explain what happens when the projection map $G$ or the gradient noise is present. There are two more losses of the same kind, and the fluctuations grow.
The gradient noise widens $\mu_n$, since the centre of the cloud moves with the minibatches (see \cref{lem: widths}(a)). The relative widening is at most
\[
    b_M:=\frac{hM^2}d ,
\]
where $M$ is the constant of \cref{ass: noise}. Applying $G$ can reduce the width relative to the law immediately before that map (see \cref{lem: widths}(b)); this loss is controlled by
\[
    \zeta:=\big(\E\abs{G(Y)-Y}^2\big)^{1/2},\qquad Y:=T_\theta(X)+\sigma\xi,\quad X\sim\pih,\ \theta\sim\mathfrak m,\ \xi\sim\gamma_d\ \text{independent},
\]
the typical displacement produced by $G$ at equilibrium; the relative loss of width is at most $2\tau$, where
\begin{equation}\label{eq: rho tau}
    \tau:=\frac{\zeta}{h\sqrt{\beta d}}
\end{equation}
is the displacement relative to the step size and to the dimension. By \cref{lem: tau small} below, $\tau$ is exponentially small when the constraint is inactive at equilibrium, that is, when $K$ contains a ball around $\xs$ of radius somewhat larger than $\sqrt{2d/\alpha}$.
Finally, the fluctuations are larger by the factor
\[
    w:=(1+\eta)(1+b_M),
\]
where $1+\eta$ comes from the Poincaré constants of \cref{prop: poincare orbit}, with $\eta$ as in \cref{thm: window general}, and $1+b_M$ from the larger width of $\mu_n$.
All these terms are collected in the quantity $\Delta_n$ of \cref{thm: B general}. For ULA, $b_M=\zeta=\tau=\eta=0$ and $w=1$; for projected ULA, $b_M=\eta=0$ and $w=1$.

\subsubsection{The widths of \texorpdfstring{$\mu_n$}{mu\_n} and \texorpdfstring{$\pih$}{pi}}

\begin{lemma}[Widths]\label{lem: widths}
    \begin{enumerate}[label=(\alph*)]
        \item Under \cref{ass: V general,ass: G,ass: noise,ass: P general,ass: technical}, for every $n\ge0$,
        \[
            \Tr\Cov(\mu_n)\le d\,\Cinf\big[c_0L^{2n}+(1-L^{2n})(1+b_M)\big],\qquad\Tr\Cov(\pih)\le d\,\Cinf(1+b_M).
        \]
        \item Under \cref{ass: V general,ass: G,ass: technical},
        \[
            \Tr\Cov(\pih)\ge d\rho\,\Cinf\,(1-\tau)_+^2\ge d\,\Cinf\,(\rho-2\tau).
        \]
    \end{enumerate}
\end{lemma}

\begin{proof}
    (a) We first show the inequality for $\mu_n$. Let $m(\bth):=\E[X_n\mid\bth]$ be the centre of the cloud for fixed minibatches. By the law of total covariance,
    \[
        \Tr\Cov(X_n)=\E\big[\Tr\Cov(X_n\mid\bth)\big]+\Tr\Cov\big(m(\bth)\big).
    \]
    The first term is the width of the cloud for fixed minibatches, the second one measures how much its centre moves when the minibatches change. We bound the two terms separately.

    For the first term, we have $\Tr\Cov(X_n\mid\bth)=\sum_{i=1}^d\Var(\inner{e_i}{X_n}\mid\bth)$, and each coordinate is $1$-Lipschitz, with local slope at most $1$.
    By \cref{lem: conditional poincare}, and since $\CP(\mu_0)\le\frac{c_0}\alpha\le c_0\Cinf$ by \cref{ass: P general} and $\Cinf\ge\frac1\alpha$,
    \[
        \Tr\Cov(X_n\mid\bth)\le d\,C_n=d\big(\CP(\mu_0)L^{2n}+\Cinf(1-L^{2n})\big)\le d\,\Cinf\big(c_0L^{2n}+1-L^{2n}\big).
    \]

    For the second term, we use that the minibatches $\theta_0,\dots,\theta_{n-1}$ are independent: the Efron--Stein inequality, applied to each coordinate of $m(\bth)$ and summed, gives
    \[
        \Tr\Cov\big(m(\bth)\big)\le\frac12\sum_{k=0}^{n-1}\E\abs{m(\bth)-m(\bth^{(k)})}^2,
    \]
    where $\bth^{(k)}$ is obtained from $\bth$ by replacing $\theta_k$ with an independent copy $\theta_k'$.
    To bound each term of the sum, we couple the two chains: we run them with minibatches $\bth$ and $\bth^{(k)}$ from the same initial point and with the same Gaussian noises, and denote by $X_n$ and $X_n^{(k)}$ their positions at time $n$.
    They coincide up to time $k$; at step $k$, both start from $X_k\in K$, and since $G$ is $1$-Lipschitz, \cref{ass: noise} gives
    \[
        \abs{G\big(T_{\theta_k}(X_k)+\sigma\xi_k\big)-G\big(T_{\theta'_k}(X_k)+\sigma\xi_k\big)}\le h\abs{\nabla V_{\theta_k}(X_k)-\nabla V_{\theta'_k}(X_k)}\le2hM .
    \]
    Afterwards the two chains apply the same $n-1-k$ one-step maps, each $L$-Lipschitz on $K$, so that $\abs{X_n-X_n^{(k)}}\le2hML^{n-1-k}$.
    The centres $m(\bth)$ and $m(\bth^{(k)})$ are the averages of $X_n$ and $X_n^{(k)}$ over the initial point and the Gaussian noises, which are the same for the two chains and independent of the minibatches. Hence $m(\bth)-m(\bth^{(k)})=\E\big[X_n-X_n^{(k)}\mid\bth,\theta'_k\big]$, and
    \[
        \abs{m(\bth)-m(\bth^{(k)})}\le\E\big[\abs{X_n-X_n^{(k)}}\,\big|\,\bth,\theta'_k\big]\le2hML^{n-1-k}.
    \]
    Substituting in the Efron--Stein inequality,
    \[
        \Tr\Cov\big(m(\bth)\big)\le\frac12\sum_{k=0}^{n-1}4h^2M^2L^{2(n-1-k)}=2h^2M^2\,\frac{1-L^{2n}}{1-L^2}=hM^2\,\Cinf\,(1-L^{2n}),
    \]
    where we used $\frac{2h}{1-L^2}=\frac{\sigma^2}{1-L^2}=\Cinf$.

    Adding the two bounds and using $hM^2=d\,b_M$,
    \[
        \Tr\Cov(\mu_n)\le d\,\Cinf\big(c_0L^{2n}+1-L^{2n}\big)+d\,b_M\Cinf(1-L^{2n})=d\,\Cinf\big[c_0L^{2n}+(1-L^{2n})(1+b_M)\big].
    \]
    We now deduce the inequality for $\pih$. We apply this bound to the chain started at $\xs$, which satisfies \cref{ass: P general} with $c_0=0$: its width is at most $d\Cinf(1+b_M)$ at every time.
    Since its law converges to $\pih$ in $W_2$ (see \cref{lem: invariant measure}), its mean and its second moment converge to those of $\pih$, and so does the trace of its covariance. Hence $\Tr\Cov(\pih)\le d\Cinf(1+b_M)$.

    (b) Let $X$, $\theta$, $\xi$ and $Y$ be as in the definition of $\zeta$, and let $s:=\big(\Tr\Cov(\pih)\big)^{1/2}$. By invariance, $G(Y)\sim\pih$. We first bound from below the width of $Y$, then we show that $G$ reduces it by at most $\zeta$, and finally we solve the resulting inequality for $s$.
    
    Since $\xi$ is centred and independent of $(\theta,X)$, $\Tr\Cov(Y)=\Tr\Cov(T_\theta(X))+d\sigma^2$.
    To bound the first term from below, we use the law of total covariance, conditioning on $\theta$:
    \[
        \Tr\Cov(T_\theta(X))\ge\E\big[\Tr\Cov(T_\theta(X)\mid\theta)\big].
    \]
    For fixed $\theta$, $X$ still has law $\pih$; if $X'$ is an independent copy of $X$, the co-Lipschitz bound gives
    \[
        \Tr\Cov\big(T_\theta(X)\mid\theta\big)=\frac12\E\big[\abs{T_\theta(X)-T_\theta(X')}^2\,\big|\,\theta\big]\ge\frac{\ell^2}2\E\abs{X-X'}^2=\ell^2s^2 .
    \]
    Hence $\Tr\Cov(Y)\ge\ell^2s^2+d\sigma^2$.

    We now compare the widths of $Y$ and of $G(Y)$. The square root of the trace of the covariance is the $L^2$ norm of the centred variable. By the triangle inequality in $L^2$, and since centring does not increase the $L^2$ norm,
    \begin{align*}
        s=\norm{G(Y)-\E G(Y)}_{L^2}&\ge\norm{Y-\E Y}_{L^2}-\norm{(G(Y)-Y)-\E[G(Y)-Y]}_{L^2}\\
        &\ge\norm{Y-\E Y}_{L^2}-\norm{G(Y)-Y}_{L^2}\ge\sqrt{\ell^2s^2+d\sigma^2}-\zeta .
    \end{align*}

    It remains to solve this inequality for $s$. Let $c:=1-\ell^2\in(0,1]$. Squaring $s+\zeta\ge\sqrt{\ell^2s^2+d\sigma^2}$ gives $cs^2+2\zeta s+\zeta^2\ge d\sigma^2$, and dividing by $c$,
    \[
        s^2+\frac{2\zeta}c\,s+\frac{\zeta^2}c\ge\frac{d\sigma^2}c .
    \]
    We complete the square: since $\big(s+\frac\zeta c\big)^2=s^2+\frac{2\zeta}c\,s+\frac{\zeta^2}{c^2}$, adding $\frac{\zeta^2}{c^2}-\frac{\zeta^2}c$ to both sides gives
    \[
        \Big(s+\frac\zeta c\Big)^2\ge\frac{d\sigma^2}c+\frac{\zeta^2}{c^2}-\frac{\zeta^2}c\ge\frac{d\sigma^2}c=d\rho\,\Cinf,
    \]
    where we used $\frac{\zeta^2}{c^2}\ge\frac{\zeta^2}c$, since $c\le1$, and $\frac{\sigma^2}c=\frac{1-L^2}{1-\ell^2}\cdot\frac{\sigma^2}{1-L^2}=\rho\,\Cinf$. Hence $s\ge\sqrt{d\rho\Cinf}-\frac\zeta c$.
    Next, we show that the correction $\frac\zeta c$ is at most a fraction $\tau$ of the main term, that is, $\frac\zeta c\le\tau\sqrt{d\rho\Cinf}$. Indeed, $d\rho\Cinf=\frac{d\sigma^2}c=\frac{2hd}c$, and $\tau=\frac{\zeta}{h\sqrt{\beta d}}$, so this inequality reads
    \[
        \frac\zeta c\le\frac{\zeta}{h\sqrt{\beta d}}\sqrt{\frac{2hd}c} .
    \]
    It is trivial if $\zeta=0$. Otherwise, dividing by $\zeta$ and squaring, it is equivalent to
    \[
        \frac1{c^2}\le\frac{2hd}{c\,h^2\beta d}=\frac2{c\,h\beta},\qquad\text{that is,}\qquad h\beta\le2c .
    \]
    Since $c=1-(1-\beta h)^2=\beta h(2-\beta h)$, this is equivalent to $1\le2(2-\beta h)$, that is, $\beta h\le\frac32$, which holds since $\beta h\le\frac12$.
    Therefore, substituting this bound in $s\ge\sqrt{d\rho\Cinf}-\frac\zeta c$,
    \[
        s\ge\sqrt{d\rho\Cinf}-\tau\sqrt{d\rho\Cinf}=\sqrt{d\rho\Cinf}\,(1-\tau).
    \]
    If $\tau\le1$, both sides are nonnegative, and squaring gives $s^2\ge d\rho\Cinf(1-\tau)^2$. If $\tau>1$, the right-hand side is negative and the bound says nothing, but $s^2\ge0=d\rho\Cinf(1-\tau)_+^2$. 
    Hence, in both cases, $\Tr\Cov(\pih)=s^2\ge d\rho\Cinf(1-\tau)_+^2$, which is the 
    first claim. 
    
    The second claim follows since $(1-\tau)_+^2\ge1-2\tau$, and 
    $\rho(1-2\tau)\ge\rho-2\tau$ since $\rho\le1$ and $\tau\ge0$.
\end{proof}

\subsubsection{Fluctuations of the squared distance}

The statistic of the test is a squared distance, which is not Lipschitz; the Poincaré inequality still applies to it.

\begin{lemma}[Poincaré inequality for $\abs{x-m}^2$]\label{lem: poincare squared distance}
    Let $\nu\in\mathcal P_2(K)$ with $\CP(\nu)<\infty$, let $m\in\R^d$ and $f(x):=\abs{x-m}^2$. Then $f\in L^2(\nu)$ and
    \[
        \Var_\nu f\le4\,\CP(\nu)\,\E_\nu f .
    \]
\end{lemma}

\begin{proof}
    For $t>0$, the truncation $f_t:=\min\{f,t\}=\big(\min\{\abs{x-m},\sqrt t\}\big)^2$ is $2\sqrt t$-Lipschitz, as the square of a $1$-Lipschitz function with values in $[0,\sqrt t]$. Since $u\mapsto\min\{u,t\}$ is $1$-Lipschitz, $\abs{f_t(y)-f_t(x)}\le\abs{f(y)-f(x)}$, so its local slope satisfies $\abs{\nabla f_t}(x)\le\abs{\nabla f}(x)=2\abs{x-m}=2\sqrt{f(x)}$. By the Poincaré inequality,
    \[
        \Var_\nu f_t\le\CP(\nu)\,\E_\nu\abs{\nabla f_t}^2\le4\,\CP(\nu)\,\E_\nu f .
    \]
    In particular $\E_\nu f_t^2\le4\CP(\nu)\E_\nu f+(\E_\nu f)^2$ for every $t$. As $t\to\infty$, $f_t\uparrow f$, and monotone convergence gives $\E_\nu f^2<\infty$, $\E_\nu f_t\to\E_\nu f$ and $\E_\nu f_t^2\to\E_\nu f^2$; hence $\Var_\nu f_t\to\Var_\nu f$, and the claim follows.
\end{proof}

\subsubsection{The lower bound}

\begin{theorem}[General form of \cref{thm: B}]\label{thm: B general}
    Under \cref{ass: V general,ass: G,ass: noise,ass: P general,ass: technical}, let $\varepsilon\in(0,1)$, $n\ge0$, and set
    \[
        \Delta_n:=(1-c_0)L^{2n}-(1-\rho)-2\tau-b_M .
    \]
    If
    \begin{equation}\label{eq: B condition general}
        \Delta_n>8\sqrt{\frac w{d\varepsilon}},
    \end{equation}
    then $\dist(\mu_n,\pih)>1-\varepsilon$. Consequently, with $Q:=(1-\rho)+2\tau+b_M+8\sqrt{w/(d\varepsilon)}$, whenever the logarithm is positive,
    \[
        \mt(1-\varepsilon)\ge\frac1{2\log(1/L)}\log\frac{1-c_0}Q\ge\frac1{4\alpha h}\log\frac{1-c_0}Q .
    \]
\end{theorem}

The quantity $\Delta_n$ is the relative advantage in width that $\pih$ still has over $\mu_n$ at time $n$.
The term $(1-c_0)L^{2n}$ is the part of the width that $\mu_n$ has not accumulated yet, and it decays at the slow rate $L$; the other three terms are losses, due to the anisotropy of the potential ($1-\rho$), to the constraint ($2\tau$) and to the gradient noise ($b_M$).
The test works as long as this advantage exceeds the relative fluctuations, which are of order $1/\sqrt d$.

\begin{proof}
    Let $m_n:=\E X_n$ and $f(x):=\abs{x-m_n}^2$; the statistic depends on $n$, which is allowed since the test is performed at the fixed time $n$.
    Let $\delta:=\abs{m_n-\E_{\pih}x}$ be the distance between the two centres. Then
    \[
        \E_{\mu_n}f=\Tr\Cov(\mu_n),\qquad\E_{\pih}f=\Tr\Cov(\pih)+\delta^2 .
    \]

    We first estimate the difference of the means. By \cref{lem: widths}(a), and since $(1-L^{2n})b_M\le b_M$,
    \[
        \E_{\mu_n}f\le d\,\Cinf\big[c_0L^{2n}+(1-L^{2n})(1+b_M)\big]\le d\,\Cinf\big[1-(1-c_0)L^{2n}+b_M\big].
    \]
    By \cref{lem: widths}(b),
    \[
        \E_{\pih}f\ge d\,\Cinf(\rho-2\tau)+\delta^2=d\,\Cinf\big[1-(1-\rho)-2\tau\big]+\delta^2 .
    \]
    Subtracting,
    \[
        \E_{\pih}f-\E_{\mu_n}f\ge d\,\Cinf\big[(1-c_0)L^{2n}-(1-\rho)-2\tau-b_M\big]+\delta^2=d\,\Cinf\,\Delta_n+\delta^2 .
    \]
    Let $\mathcal G:=d\,\Cinf\,\Delta_n$, which is positive by \eqref{eq: B condition general}.

    We now bound the variances of $f$ under the two measures through \cref{lem: poincare squared distance}, which gives $\Var_\nu f\le4\,\CP(\nu)\,\E_\nu f$. We therefore need a bound on the Poincaré constants and upper bounds on the means of $f$.
    By \cref{prop: poincare orbit}, $\CP(\mu_n)\le(1+\eta)\Cinf$ and $\CP(\pih)\le(1+\eta)\Cinf$.
    For the means, we use \cref{lem: widths}(a). Since $c_0\le1\le1+b_M$,
    \begin{align*}
        \E_{\mu_n}f&\le d\,\Cinf\big[c_0L^{2n}+(1-L^{2n})(1+b_M)\big]\\
        &\le d\,\Cinf\big[L^{2n}(1+b_M)+(1-L^{2n})(1+b_M)\big]=d\,\Cinf(1+b_M),
    \end{align*}
    and, by the bound on $\Tr\Cov(\pih)$,
    \[
        \E_{\pih}f=\Tr\Cov(\pih)+\delta^2\le d\,\Cinf(1+b_M)+\delta^2 .
    \]
    Applying \cref{lem: poincare squared distance} to both measures and summing, we obtain, with $w=(1+\eta)(1+b_M)$,
    \[
        \Var_{\mu_n}f+\Var_{\pih}f\le4(1+\eta)\Cinf\Big(2d\,\Cinf(1+b_M)+\delta^2\Big)=8w\,d\,\Cinf^2+4(1+\eta)\Cinf\,\delta^2 .
    \]
    The first term comes from the width of the two measures; the second one appears because $f$ is centred at the mean of $\mu_n$ and not at that of $\pih$, and it will be compensated by the term $\delta^2$ in the difference of the means.

    By Chebyshev's test (see \cref{lem: chebyshev}), ,
    \[
        1-\dist(\mu_n,\pih)\le\frac{32w\,d\,\Cinf^2+16(1+\eta)\Cinf\,\delta^2}{(\mathcal G+\delta^2)^2}\le\frac{32w\,d\,\Cinf^2}{\mathcal G^2}+\frac{4(1+\eta)\Cinf}{\mathcal G},
    \]
    where for the second term we used $(\mathcal G+\delta^2)^2\ge4\mathcal G\delta^2$, by the inequality between the arithmetic and the geometric mean. Substituting $\mathcal G=d\,\Cinf\,\Delta_n$,
    \[
        1-\dist(\mu_n,\pih)\le\frac{32w}{d\,\Delta_n^2}+\frac{4(1+\eta)}{d\,\Delta_n}.
    \]

    We now show that both terms in the right hand side are small. By \eqref{eq: B condition general}, $d\,\Delta_n^2>64w/\varepsilon$, so the first term is smaller than $\frac\varepsilon2$.
    For the second one, we first note that $\Delta_n\le(1-c_0)L^{2n}\le1$, since the other three terms of $\Delta_n$ are nonnegative. Hence \eqref{eq: B condition general} gives $1>8\sqrt{w/(d\varepsilon)}$, that is, $d\varepsilon>64w$. Moreover $w=(1+\eta)(1+b_M)\ge1+\eta$, so that
    \[
        d\varepsilon>64(1+\eta).
    \]
    Now, \eqref{eq: B condition general} gives $d\,\Delta_n>8\sqrt{w\,d/\varepsilon}$, and $\sqrt w\ge\sqrt{1+\eta}$, hence
    \[
        \frac{4(1+\eta)}{d\,\Delta_n}<\frac{4(1+\eta)}{8\sqrt{w\,d/\varepsilon}}\le\frac{4(1+\eta)}{8\sqrt{(1+\eta)\,d/\varepsilon}}=\frac{\sqrt{1+\eta}}{2}\sqrt{\frac\varepsilon d}=\frac\varepsilon2\sqrt{\frac{1+\eta}{d\varepsilon}},
    \]
    where in the last step we wrote $\sqrt{\varepsilon/d}=\varepsilon\sqrt{1/(d\varepsilon)}$. Since $d\varepsilon>64(1+\eta)$, the last square root is smaller than $\frac18$, and in particular the second term is smaller than $\frac\varepsilon2$.
    Hence $\dist(\mu_n,\pih)>1-\varepsilon$.

    Finally, condition \eqref{eq: B condition general} is equivalent to $(1-c_0)L^{2n}>Q$, that is, to
    \[
        n<\frac1{2\log(1/L)}\log\frac{1-c_0}Q .
    \]
    Every such $n$ satisfies $\dist(\mu_n,\pih)>1-\varepsilon$, so $\mt(1-\varepsilon)$ is at least the right-hand side. The second inequality follows from $\log\frac1L\le\frac{\alpha h}{1-\alpha h}\le2\alpha h$, since $\alpha h\le\frac12$.
\end{proof}

\emph{The case of ULA.} For ULA, $\eta=b_M=\tau=0$ and $w=1$. Since $1-\rho\le\kappa-1$, \eqref{eq: B condition} implies \eqref{eq: B condition general}, and \cref{thm: B} follows from \cref{thm: B general}.
For projected ULA the only additional loss is $2\tau$; for SGLD and projected SGLD there are also $b_M$ and the factor $w$ in the fluctuations.

\subsubsection{Cutoff}

\begin{corollary}[General form of \cref{cor: B}]\label{cor: B general}
    Consider, for each dimension $d$, one of the algorithms \eqref{eq: catena} satisfying \cref{ass: V general,ass: G,ass: noise,ass: P general,ass: technical}, with
    \[
        d\to\infty,\qquad\kappa\to1,\qquad\tau\to0,\qquad\sup_d\eta<\infty,\qquad c_0\le\bar c\ \text{ for some fixed }\bar c<1 .
    \]
    Then there is cutoff, with window $\mw(\varepsilon)=O\big(\frac1{\alpha h}\log\frac1\varepsilon\big)$. This holds in particular when the chain starts from $\xs$, which corresponds to $c_0=0$.
\end{corollary}

\begin{proof}
    By \cref{cor: criterion general}, since $\sup\eta<\infty$, it suffices to show that $\alpha h\,\mt(1-\varepsilon)\to\infty$ for every $\varepsilon\in(0,\frac12)$. We obtain this from the lower bound of \cref{thm: B general}, after showing that all the losses in it vanish.

    We first show that the gradient noise is negligible. Since $e^{2hM^2}\ge1$ and $\log\frac1{1-L^2}\ge0$, the definition of $\eta$ gives $\eta\ge3hM^2$, that is, $hM^2\le\frac{\sup\eta}3$. Hence
    \[
        b_M=\frac{hM^2}d\le\frac{\sup\eta}{3d}\longrightarrow0,
    \]
    since $d\to\infty$, and, since $d\ge1$, $w=(1+\eta)(1+b_M)\le(1+\sup\eta)\big(1+\frac{\sup\eta}3\big)$ is bounded.

    Fix $\varepsilon\in(0,\frac12)$. All the terms of
    \[
        Q:=(1-\rho)+2\tau+b_M+8\sqrt{w/(d\varepsilon)}
    \]
    tend to $0$: indeed, $1-\rho\le\kappa-1\to0$, since $\rho\ge\frac1\kappa$; $\tau\to0$ by assumption; $b_M\to0$ by the previous step; and $8\sqrt{w/(d\varepsilon)}\to0$, since $w$ is bounded and $d\to\infty$.

    Since $Q\to0$ and $1-c_0\ge1-\bar c>0$, \cref{thm: B general} gives, eventually,
    \[
        \alpha h\,\mt(1-\varepsilon)\ge\frac14\log\frac{1-c_0}{Q}\longrightarrow\infty ,
    \]
    and \cref{cor: criterion general} gives the claim.

\end{proof}

For ULA, $\eta=\tau=0$, and \cref{cor: B general} gives \cref{cor: B}.

\subsubsection{When the constraint is inactive at equilibrium}

We finally show that the condition $\tau\to0$ of \cref{cor: B general} holds when the constraint is inactive at equilibrium: $\tau$ is exponentially small when the ball of radius somewhat larger than $\sqrt{2d/\alpha}$ around $\xs$ is contained in $K$.

\begin{lemma}\label{lem: tau small}
    Under \cref{ass: V general,ass: G,ass: technical}, let $G=\Pi_K$, $t\ge0$, and assume that $K$ contains the closed ball of centre $\xs$ and radius $r\ge\sqrt{2d/\alpha}+\frac{g_\uparrow}\alpha+\frac{g_0}{2\beta}+t$. Then
    \[
        \tau\le\frac{2\,e^{-\alpha t^2/8}}{h\sqrt{\alpha\beta d}} .
    \]
\end{lemma}

\begin{proof}
    Since $G=\Pi_K$, we have $\abs{G(y)-y}=\dK(y,K)$. Since $K$ contains the ball of centre $\xs$ and radius $r$, this distance vanishes inside the ball, and outside it is at most the distance from the ball:
    \[
        \dK(y,K)\le(\abs{y-\xs}-r)_+ .
    \]
    Moreover, $D_\ast=\sqrt{d\Cinf}+\frac{g_\uparrow}\alpha\le\sqrt{2d/\alpha}+\frac{g_\uparrow}\alpha$ since $\Cinf\le\frac2\alpha$, and $hg_0\le\frac{g_0}{2\beta}$ since $h\beta\le\frac12$, so that
    \[
        r\ge D_\ast+hg_0+t .
    \]

    Hence $\zeta^2\le\E(\abs{Y-\xs}-r)_+^2$, so that it suffices to show that $\abs{Y-\xs}$ rarely exceeds $r$. Since we have no explicit description of $\pih$, we first prove this for the chain started at $\xs$, and then let the time go to infinity.
    
    Let $Z_m$ be the chain started at $Z_0=\xs$, and $Y_m:=T_{\theta_m}(Z_m)+\sigma\xi_m$ its position before the application of $G$ at step $m$. Fix $\bth$ and let $U:=\abs{Y_m-\xs}$.
    
    We first bound the mean of $U$. We write $Y_m-\xs=\big(T_{\theta_m}(Z_m)-T_{\theta_m}(\xs)\big)+\sigma\xi_m+\big(T_{\theta_m}(\xs)-\xs\big)$.
    The first two terms are orthogonal in $L^2$, since $\xi_m$ is centred and independent of $Z_m$; the first one has $L^2$ norm at most $L\,D_\ast$ by the proof of \cref{lem: radius}, and the last one has norm $h\abs{\nabla V_{\theta_m}(\xs)}\le hg_0$. By Minkowski's inequality,
    \[
        \E[U\mid\bth]\le\sqrt{L^2D_\ast^2+d\sigma^2}+hg_0\le D_\ast+hg_0\le r-t,
    \]
    since $d\sigma^2=(1-L^2)d\,\Cinf\le(1-L^2)D_\ast^2$.
    
    Next, we show that $U$ is concentrated around its mean. Conditionally on $\bth$, the chain starts from the deterministic point $\xs$, so that $Y_m=\Phi(\xi_0,\dots,\xi_m)$ for a deterministic map $\Phi$.
    Changing only $\xi_j$ changes the position at step $j$ by at most $\sigma\abs{\xi_j-\xi_j'}$, since $G$ is $1$-Lipschitz, and this difference is then multiplied by at most $L$ at each of the following $m-j$ steps. Hence $\Phi$ is $\sigma L^{m-j}$-Lipschitz in $\xi_j$.
    Changing all the noises at once, the triangle inequality and the Cauchy--Schwarz inequality give
    \begin{align*}
        \abs{\Phi(\xi)-\Phi(\xi')}&\le\sum_{j=0}^m\sigma L^{m-j}\abs{\xi_j-\xi_j'}\\
        &\le\Big(\sigma^2\sum_{j\ge0}L^{2j}\Big)^{1/2}\Big(\sum_{j=0}^m\abs{\xi_j-\xi_j'}^2\Big)^{1/2}=\sqrt\Cinf\,\abs{\xi-\xi'},
    \end{align*}
    so that $\Phi$, and hence $U=\abs{\Phi-\xs}$, is $\sqrt\Cinf$-Lipschitz in the whole Gaussian vector $\xi=(\xi_0,\dots,\xi_m)$.
    By the Gaussian concentration inequality for Lipschitz functions,
    \[
        \P\big(U>\E[U\mid\bth]+s\,\big|\,\bth\big)\le e^{-s^2/(2\Cinf)}\qquad\text{for every }s\ge0 .
    \]

    We now integrate this tail. For a nonnegative random variable $V$, $\E V^2=\int_0^\infty2s\,\P(V>s)\,ds$; we apply it to $V=(U-r)_+$, for which $\{V>s\}=\{U>r+s\}$ when $s>0$.
    Since $r\ge\E[U\mid\bth]+t$, the concentration inequality gives
    \[
        \P(U>r+s\mid\bth)\le e^{-(s+t)^2/(2\Cinf)}\le e^{-t^2/(2\Cinf)}\,e^{-s^2/(2\Cinf)},
    \]
    where we used $(s+t)^2\ge s^2+t^2$. Hence
    \[
        \begin{aligned}
            \E\big[(U-r)_+^2\,\big|\,\bth\big]&=\int_0^\infty2s\,\P(U>r+s\mid\bth)\,ds\\
            &\le e^{-t^2/(2\Cinf)}\int_0^\infty2s\,e^{-s^2/(2\Cinf)}\,ds=2\,\Cinf\,e^{-t^2/(2\Cinf)} ,
        \end{aligned}
    \]
    The right-hand side does not depend on $\bth$. Averaging over $\bth$, and since $\dK(Y_m,K)\le(U-r)_+$, we obtain $\E\,\dK(Y_m,K)^2\le2\,\Cinf\,e^{-t^2/(2\Cinf)}$ for every $m$.

    Finally, we let $m\to\infty$. Take an optimal coupling of $Z_m$ and $X\sim\pih$ for $W_2$, and build $Y_m$ and $Y$ from them with the same minibatch $\theta$ and the same noise $\xi$. The noise then cancels in the difference, and since $T_\theta$ is $L$-Lipschitz on $K$, $\abs{Y_m-Y}=\abs{T_\theta(Z_m)-T_\theta(X)}\le L\abs{Z_m-X}$. Hence
    \[
        W_2\big(\Law(Y_m),\Law(Y)\big)\le L\,W_2\big(\Law(Z_m),\pih\big)\longrightarrow0
    \]
    by \cref{lem: invariant measure}.
    Since $y\mapsto\dK(y,K)^2$ is continuous with quadratic growth, $\E\,\dK(Y_m,K)^2\to\zeta^2$, hence
    \[
        \zeta^2\le2\,\Cinf\,e^{-t^2/(2\Cinf)} .
    \]
    Since $\Cinf\le\frac2\alpha$, this gives $\zeta\le\sqrt{2\Cinf}\,e^{-t^2/(4\Cinf)}\le\frac2{\sqrt\alpha}e^{-\alpha t^2/8}$, and the bound on $\tau=\zeta/(h\sqrt{\beta d})$ follows.
\end{proof}

\section{Gaussian targets}\label{app: exact profile in the Gaussian case and a conjecture}

\subsection{Gaussian targets: proof of \texorpdfstring{\cref{thm: gauss}}{the Gaussian theorem}}\label{app: exact profile for Gaussian}\label{app: gauss}
For ULA with a quadratic potential the laws are explicit. In this subsection we show that, from the minimizer, the distance $\dist(\mu_n,\pih)$ is bounded above and below by explicit functions of $S(n)=\Tr(I-hH)^{4n}$.
From this we obtain the exact location of the cutoff, a necessary and sufficient condition for cutoff, and the limit profile of the distance.
\Cref{thm: gauss} collects these results: part (i) is \cref{prop: gauss sandwich}, part (ii) is \cref{thm: gauss location}, and part (iii) is \cref{thm: gauss criterion,thm: gauss profile}.
At the end of the subsection we also give a lower bound on the mixing time from an arbitrary deterministic start (see \cref{prop: gauss any start}).

\subsubsection{Setting}
Let $V(x)=\frac12\inner{x-\xs}{H(x-\xs)}$, where $H$ is symmetric positive definite with eigenvalues $\alpha=\lambda_1\le\lambda_2\le\dots\le\lambda_d=\beta$, and let $h\beta\le\frac12$.
The chain is ULA, $X_{n+1}=X_n-hH(X_n-\xs)+\sigma\xi_n$ with $\sigma=\sqrt{2h}$. We write
\[
    A:=I-hH,\qquad a_i:=1-h\lambda_i\in\big[\tfrac12,1\big),\qquad r_i:=\log\frac1{a_i},
\]
so that $r_{\min}:=r_1=\log\frac1L$ and $r_{\max}:=r_d=\log\frac1\ell$, with $L=1-h\alpha$ and $\ell=1-h\beta$. The number $r_i$ is the contraction rate per step of the $i$-th eigendirection, on a logarithmic scale.
Since $x\le-\log(1-x)\le2x$ for $x\in[0,\frac12]$, we have $h\lambda_i\le r_i\le2h\lambda_i$; in particular $h\alpha\le r_{\min}\le2h\alpha$ and $r_{\max}\le\log2$.

\begin{lemma}[The laws]\label{lem: gauss laws}
    Let $\Sigma:=\sigma^2(I-A^2)^{-1}$. From $X_0=x_0$,
    \[
        \mu_n=\mathcal N\big(\xs+A^n(x_0-\xs),\ \Sigma(I-A^{2n})\big),\qquad\pih=\mathcal N(\xs,\Sigma).
    \]
\end{lemma}

\begin{proof}
    Let $Y_n:=X_n-\xs$. The recursion $Y_{n+1}=AY_n+\sigma\xi_n$ gives
    \[
        Y_n=A^n(x_0-\xs)+\sigma\sum_{j<n}A^{n-1-j}\xi_j.
    \]
    This vector is Gaussian, as a constant plus a linear combination of independent Gaussian vectors, with mean $A^n(x_0-\xs)$.
    All the matrices involved are functions of $H$, so they are symmetric and commute. Since the $\xi_j$ are independent, the covariance is
    \[
        \sigma^2\sum_{j<n}A^{n-1-j}\big(A^{n-1-j}\big)^\top=\sigma^2\sum_{k=0}^{n-1}A^{2k}=\sigma^2(I-A^2)^{-1}(I-A^{2n})=\Sigma(I-A^{2n}),
    \]
    where we summed the geometric series, using $(I-A^2)\sum_{k<n}A^{2k}=I-A^{2n}$ and that $I-A^2$ is invertible, since the eigenvalues of $A$ lie in $[\frac12,1)$.
    The measure $\mathcal N(\xs,\Sigma)$ is invariant: if $Y\sim\mathcal N(0,\Sigma)$, then $AY+\sigma\xi\sim\mathcal N(0,A\Sigma A+\sigma^2I)$, and $A\Sigma A+\sigma^2I=\Sigma$ is equivalent to $(I-A^2)\Sigma=\sigma^2I$, which is the definition of $\Sigma$. By \cref{lem: invariant measure} it is $\pih$.
\end{proof}

From now on the chain starts at the minimizer, $x_0=\xs$.
In the eigenbasis of $H$, after dividing the $i$-th coordinate by $\Sigma_{ii}^{1/2}$ (a linear bijection, which does not change the total variation distance), the pair $(\mu_n,\pih)$ becomes the pair
\[
    \Big(\bigotimes_{i=1}^d\mathcal N(0,1-v_i),\ \mathcal N(0,1)^{\otimes d}\Big),\qquad v_i=v_i(n):=a_i^{2n}=e^{-2nr_i}.
\]
The number $v_i$ is the fraction of the variance which is still missing in the $i$-th direction. Let
\[
    S(n):=\sum_{i=1}^dv_i(n)^2=\Tr A^{4n},\qquad N(s):=\min\{n\ge0:\ S(n)\le s\}\quad(s>0).
\]
$S$ extends to real $n$, it is strictly decreasing, and $S(0)=d$. Since $v_i(n+k)^2=e^{-4kr_i}v_i(n)^2$ and $r_i\ge r_{\min}$, for every $k\ge0$
\begin{equation}\label{eq: gauss speed}
    S(n+k)\le e^{-4kr_{\min}}S(n).
\end{equation}

\subsubsection{The distance is determined by \texorpdfstring{$S(n)$}{S(n)}}
The total variation distance between product measures has no closed form, and it does not factorize over the coordinates.
Therefore we pass through the Bhattacharyya coefficient, which factorizes and controls the total variation distance from both sides: \cref{lem: gauss one direction} computes it in one direction, and \cref{prop: gauss sandwich} multiplies over the $d$ directions, which are independent in the eigenbasis of $H$.
For two probability densities $f,g$, the Bhattacharyya coefficient is $\mathrm{BC}(f,g):=\int\sqrt{fg}$. It is multiplicative on product measures, and
\begin{equation}\label{eq: gauss bc}
    1-\mathrm{BC}\le\dist\le\sqrt{1-\mathrm{BC}^2}.
\end{equation}
The first inequality follows from $1-\dist=\int\min\{f,g\}\le\int\sqrt{fg}$. The second one follows from the Cauchy--Schwarz inequality as in \eqref{eq: bhattacharyya}: $\mathrm{BC}^2\le\int\min\{f,g\}\int\max\{f,g\}=(1-\dist)(1+\dist)$.

\begin{lemma}[One direction]\label{lem: gauss one direction}
    For $v\in[0,1)$ let $\psi(v):=-\log\mathrm{BC}\big(\mathcal N(0,1-v),\mathcal N(0,1)\big)$ be the Bhattacharyya distance between one direction of $\mu_n$ and of $\pih$, after rescaling. Then
    \[
        \psi(v)=-\tfrac14\log(1-v)+\tfrac12\log\big(1-\tfrac v2\big)=\sum_{k\ge2}\frac{2^{k-1}-1}{k\,2^{k+1}}\,v^k .
    \]
    Hence $\psi(v)\ge\frac{v^2}{16}$ for every $v\in[0,1)$, and $\psi(v)\le\frac{v^2}{8}$ for $v\le\frac12$.
\end{lemma}

\begin{proof}
    For two centred Gaussians on $\R$ with variances $s_1^2$ and $s_2^2$, the Bhattacharyya coefficient is $\mathrm{BC}=\sqrt{2s_1s_2/(s_1^2+s_2^2)}$.
    With $s_1^2=1-v$ and $s_2^2=1$ we get $\mathrm{BC}=(1-v)^{1/4}(1-\frac v2)^{-1/2}$, which is the first part.
    Expanding both logarithms, the coefficient of $v^k$ is $\frac1{4k}-\frac1{2k\,2^k}=\frac{2^{k-1}-1}{k\,2^{k+1}}$. It vanishes for $k=1$, it equals $\frac1{16}$ for $k=2$, and it is nonnegative for every $k$.
    Hence $\psi(v)/v^2$ is nondecreasing in $v$ and at least $\frac1{16}$. For $v\le\frac12$ it is at most $4\psi(\frac12)=\log2+2\log\frac34\le\frac18$. This concludes the proof.
\end{proof}

\begin{proposition}[Sandwich]\label{prop: gauss sandwich}
    For every $n\ge0$,
    \[
        \dist(\mu_n,\pih)\ge1-e^{-S(n)/16}.
    \]
    For $n\ge\bar n:=\big\lceil\frac{\log2}{2r_{\min}}\big\rceil$, %
    \[
        \dist(\mu_n,\pih)\le\sqrt{1-e^{-S(n)/4}}\le\tfrac12\sqrt{S(n)} .
    \]
\end{proposition}

\begin{proof}
    At $n=0$, $\mu_0$ is a Dirac mass and $\pih$ is nondegenerate, so $\dist(\mu_0,\pih)=1$ and the lower bound holds. Assume now that $n\ge1$.
    By multiplicativity, $-\log\mathrm{BC}(\mu_n,\pih)=\sum_i\psi(v_i)=:\Psi(n)$. By \cref{lem: gauss one direction}, $\Psi(n)\ge S(n)/16$, and $\Psi(n)\le S(n)/8$ when $\max_iv_i=e^{-2nr_{\min}}\le\frac12$.
    Then \eqref{eq: gauss bc} gives $\dist(\mu_n,\pih)\ge1-e^{-\Psi}\ge1-e^{-S/16}$ and $\dist(\mu_n,\pih)\le\sqrt{1-e^{-2\Psi}}\le\sqrt{1-e^{-S/4}}$. Then the trivial inequality $1-e^{-x}\le x$ gives the claim.
\end{proof}

In other words, $\mu_n$ and $\pih$ are far apart when $S(n)\gg1$ and close when $S(n)\ll1$. Note that $\KL(\mu_n\|\pih)=\frac12\sum_i\big(-v_i-\log(1-v_i)\big)=\frac{S(n)}4\big(1+O(\max_iv_i)\big)$.
Up to a factor, $S(n)$ is the remaining relative entropy. It is of second order in the $v_i$, since the relative entropy is stationary at its minimum.

\subsubsection{Mixing time and exact location}

\begin{proposition}[Mixing time through $S$]\label{prop: gauss tmix}
    For every $\varepsilon\in(0,1)$:
    \begin{enumerate}[label=(\alph*)]
        \item $\mt(1-\varepsilon)\ge N\big(16\log\frac1\varepsilon\big)$;
        \item $\mt(\varepsilon)\le\max\{\bar n,N(4\varepsilon^2)\}$;
        \item for $0<s_1<s_2$, $N(s_1)-N(s_2)\le\frac{\log(s_2/s_1)}{4r_{\min}}+1$;
        \item for $\varepsilon\in(0,\frac12)$, $\mw(\varepsilon)\le\frac{1}{4r_{\min}}\log\frac{16\log(1/\varepsilon)}{\varepsilon^2}+2\le\frac{1}{4h\alpha}\log\frac{16\log(1/\varepsilon)}{\varepsilon^2}+2$.
    \end{enumerate}
\end{proposition}

\begin{proof}
    (a) For $n<N(16\log\frac1\varepsilon)$ we have $S(n)>16\log\frac1\varepsilon$, hence $\dist(\mu_n,\pih)>1-\varepsilon$ by \cref{prop: gauss sandwich}.

    (b) Let $n:=\max\{\bar n,N(4\varepsilon^2)\}$. Since $S$ is decreasing, $S(n)\le4\varepsilon^2$; since $n\ge\bar n$, \cref{prop: gauss sandwich} gives $\dist(\mu_n,\pih)\le\frac12\sqrt{S(n)}\le\varepsilon$.

    (c) Let $n_2:=N(s_2)$. By \eqref{eq: gauss speed}, $S(n_2+k)\le e^{-4kr_{\min}}s_2\le s_1$ as soon as $k\ge\frac{\log(s_2/s_1)}{4r_{\min}}$.
    Taking the smallest such integer $k$, we get $N(s_1)\le n_2+k\le n_2+\frac{\log(s_2/s_1)}{4r_{\min}}+1$.

    (d) By (a) and (b), $\mw(\varepsilon)\le\bar n+N(4\varepsilon^2)-N(16\log\frac1\varepsilon)$.
    For $\varepsilon<\frac12$ we have $4\varepsilon^2<16\log\frac1\varepsilon$, and (c) gives $N(4\varepsilon^2)-N(16\log\frac1\varepsilon)\le\frac{1}{4r_{\min}}\log\frac{4\log(1/\varepsilon)}{\varepsilon^2}+1$.
    Finally, $\bar n\le\frac{\log4}{4r_{\min}}+1$ and $r_{\min}\ge h\alpha$.
\end{proof}

Part (d) recovers, with a better constant, the window of \cref{thm: window general}. What remains is the location. By \cref{prop: gauss sandwich}, the distance moves from near $1$ to near $0$ while $S(n)$ crosses the order of one, that is, around $N(1)$. We compare it with the contraction scale $\frac{1}{r_{\min}}\asymp\frac{1}{h\alpha}$.
Let $F(t):=\#\{i:\ r_i\le t\}$ be the number of directions with rate at most $t$, and
\[
    m(H):=\sup_{t>0}\frac{\log F(t)}{4t}=\max_{1\le i\le d}\frac{\log\#\{j:\ r_j\le r_i\}}{4\,r_i},
\]
with $\log0=-\infty$. The supremum is attained at one of the $r_i$, since $F$ is piecewise constant, right-continuous, and $\frac{\log F(t)}{4t}$ does not increase between two jumps.
The $F(t)$ directions with rate at most $t$ carry a relative entropy at least of order $F(t)e^{-4nt}$, which becomes of order one at time $\frac{\log F(t)}{4t}$.

\begin{theorem}[Exact location]\label{thm: gauss location}
    Let $y:=\frac14\big(1+\log(1+4r_{\min}m(H))\big)$. Then
    \[
        m(H)\le N(1)\le m(H)+\frac{y}{r_{\min}}+1 .
    \]
    Moreover, for every fixed $\varepsilon\in(0,\frac12)$, both $\mt(\varepsilon)$ and $\mt(1-\varepsilon)$ are equal to
    \[
        m(H)+O_\varepsilon\Big(\frac{1+\log(1+h\alpha\,m(H))}{h\alpha}\Big).
    \]
\end{theorem}

\begin{proof}
    Write $m=m(H)$.

    \emph{Lower bound.} For every $t$ with $F(t)\ge1$, each of the $F(t)$ terms of $S(n)$ with $r_i\le t$ is at least $e^{-4nt}$. Hence $S(n)\ge F(t)e^{-4nt}>1$ for $n<\frac{\log F(t)}{4t}$.
    Therefore $N(1)\ge\frac{\log F(t)}{4t}$, and taking the supremum over $t$ gives $N(1)\ge m$.

    \emph{Upper bound.} For $n>0$ we write each term as an integral, $e^{-4nr_i}=\int_{r_i}^\infty4n\,e^{-4nt}\,dt$, and we sum over $i$. This gives us
    \[
        S(n)=\int_0^\infty4n\,e^{-4nt}F(t)\,dt .
    \]
    By definition of $m$, $F(t)\le e^{4mt}$ for every $t$; moreover $F(t)=0$ for $t<r_{\min}$. Hence, for real $n>m$,
    \[
        S(n)\le\int_{r_{\min}}^\infty4n\,e^{-4(n-m)t}\,dt=\frac{n}{n-m}\,e^{-4(n-m)r_{\min}} .
    \]
    Let $\tilde n:=m+y/r_{\min}$. Since $y\ge\frac14$, we have $\frac{\tilde n}{\tilde n-m}=1+\frac{mr_{\min}}{y}\le1+4mr_{\min}$, while $e^{-4(\tilde n-m)r_{\min}}=e^{-4y}=\frac{e^{-1}}{1+4mr_{\min}}$.
    Hence $S(\tilde n)\le e^{-1}\le1$.
    Since $S$ is decreasing, $S(\lceil\tilde n\rceil)\le1$, so $N(1)\le\lceil\tilde n\rceil\le m+\frac y{r_{\min}}+1$.

    Fix $\varepsilon\in(0,\frac12)$. From below, by \cref{prop: gauss tmix}(a) and (c), the latter with $s_1=1$ and $s_2=16\log\frac1\varepsilon>1$,
    \[
        \mt(\varepsilon)\ge\mt(1-\varepsilon)\ge N(1)-\frac{\log(16\log\frac1\varepsilon)}{4r_{\min}}-1\ge m-\frac{\log(16\log\frac1\varepsilon)}{4r_{\min}}-1 .
    \]
    From above, by \cref{prop: gauss tmix}(b) and (c), the latter with $s_1=4\varepsilon^2<s_2=1$,
    \[
        \mt(1-\varepsilon)\le\mt(\varepsilon)\le\bar n+N(1)+\frac{\log\frac1{4\varepsilon^2}}{4r_{\min}}+1\le m+\frac{y+\frac14\log\frac{1}{4\varepsilon^2}+\frac12\log2}{r_{\min}}+3 .
    \]
    We conclude with $h\alpha\le r_{\min}\le2h\alpha$, $1\le\frac{\log2}{r_{\min}}$ (since $r_{\min}\le\log2$) and $y\le\frac14\big(1+\log(1+8h\alpha\,m)\big)$.
\end{proof}

\subsubsection{A necessary and sufficient condition for cutoff}

\begin{theorem}[Gaussian cutoff criterion]\label{thm: gauss criterion}
    For each dimension $d$, let $H$ be a symmetric positive definite $d\times d$ matrix and $h>0$ with $h\beta\le\frac12$, and consider ULA started at the minimizer. Then, as $d\to\infty$,
    \[
        \text{there is cutoff}\quad\Longleftrightarrow\quad h\alpha\, m(H)\to\infty .
    \]
    In this case $\mt(\varepsilon)=m(H)\,(1+o(1))$ for every $\varepsilon\in(0,\frac12)$, and $\mw(\varepsilon)=O\big(\frac1{h\alpha}\log\frac1\varepsilon\big)$.
\end{theorem}

\begin{proof}
    Since $h\alpha\le r_{\min}\le2h\alpha$, the condition is equivalent to $r_{\min}m\to\infty$, where $m=m(H)$.

    ($\Leftarrow$) By \cref{thm: gauss location}, $\mt(1-\varepsilon)\ge m-\frac{c_\varepsilon}{r_{\min}}$ with $c_\varepsilon:=\frac14\log(16\log\frac1\varepsilon)+\log2$, where we used $1\le\frac{\log2}{r_{\min}}$.
    Hence $h\alpha\,\mt(1-\varepsilon)\ge\frac12(r_{\min}m-c_\varepsilon)\to\infty$, and \cref{cor: criterion general} gives cutoff (here $\eta=0$, since ULA has no gradient noise, and the deterministic start satisfies \cref{ass: P general} with $c_0=0$).
    By \cref{thm: gauss location}, $\abs{\mt(\varepsilon)-m}/m=O_\varepsilon\big(\frac{1+\log(1+r_{\min}m)}{r_{\min}m}\big)\to0$.

    ($\Rightarrow$) Suppose that $r_{\min}m$ does not tend to infinity: there are $K<\infty$ and a subsequence along which $r_{\min}m\le K$.

    \emph{Upper bound.} By \cref{prop: gauss tmix}(b) with $\varepsilon=\frac12$, by \cref{thm: gauss location}, by $\bar n\le\frac{\log2}{2r_{\min}}+1$ and by $1\le\frac{\log2}{r_{\min}}$,
    \[
        \mt(\tfrac12)\le\max\{\bar n,N(1)\}\le\frac{C(K)}{r_{\min}},\qquad C(K):=K+\tfrac14\big(1+\log(1+4K)\big)+2\log2.
    \]

    \emph{Lower bound from the slowest direction.} We have $S(n)\ge v_1^2=e^{-4nr_{\min}}$. Since $1-e^{-z}\ge\frac12\min\{z,1\}$ for $z\ge0$, \cref{prop: gauss sandwich} gives $\dist(\mu_n,\pih)\ge\frac12\min\{\frac{S(n)}{16},1\}\ge\frac{1}{32}e^{-4nr_{\min}}$. Hence $\dist(\mu_n,\pih)>\varepsilon$ for $n<\frac{1}{4r_{\min}}\log\frac{1}{32\varepsilon}$, that is,
    \[
        \mt(\varepsilon)\ge\frac{1}{4r_{\min}}\log\frac{1}{32\varepsilon}.
    \]

    Finally, choose $\varepsilon\in(0,\frac1{32})$ with $\log\frac1{32\varepsilon}\ge8C(K)$. Along the subsequence,
    $\mt(\varepsilon)\ge\frac{2C(K)}{r_{\min}}\ge2\,\mt(\frac12)\ge2\,\mt(1-\varepsilon)$. Hence $\mw(\varepsilon)\ge\mt(1-\varepsilon)$, and $\mw(\varepsilon)/\mt(1-\varepsilon)$ does not tend to $0$: there is no cutoff.
\end{proof}

The condition depends on the whole spectrum of $H$, and not only on $\kappa$. Taking $t=r_{\max}$, where $F=d$, gives $m(H)\ge\frac{\log d}{4r_{\max}}$; since $F\le d$ and $F(t)=0$ for $t<r_{\min}$, also $m(H)\le\frac{\log d}{4r_{\min}}$. Hence
\[
    \frac{\log d}{4r_{\max}}\le m(H)\le\frac{\log d}{4r_{\min}},\qquad\text{hence}\qquad\frac{\log d}{8\kappa}\le r_{\min}m(H)\le\frac{\log d}{4}.
\]
So there is cutoff from the minimizer as soon as $\log d/\kappa\to\infty$. Since $r_{\min}m(H)\le\frac{\log d}4$, cutoff requires $d\to\infty$. When $d$ is fixed there is none, whatever the step size. The location lies between $\frac{\log d}{4h\beta}$ and $\frac{\log d}{4h\alpha}$, up to the error terms of \cref{thm: gauss location}. %
The condition $\frac{\log d}{\kappa}\to\infty$ is sharp among conditions on $\kappa$ alone, but can be weakened when more of the spectrum is known (see \cref{sec: gauss}).

\subsubsection{The profile}
Let $\Phi$ be the distribution function of the standard normal distribution.

\begin{theorem}[Limit profile]\label{thm: gauss profile}
    In the setting of \cref{thm: gauss criterion}, assume that $h\alpha\,m(H)\to\infty$. Then
    \[
        \sup_{n\ge0}\,\Big|\dist(\mu_n,\pih)-\Big(2\Phi\Big(\sqrt{S(n)/8}\Big)-1\Big)\Big|\longrightarrow0 .
    \]
\end{theorem}

\begin{proof}
    We work in the coordinates in which $\mu_n=\bigotimes_i\mathcal N(0,1-v_i)$ and $\pih=\mathcal N(0,1)^{\otimes d}$, and write $v_{\max}:=\max_iv_i=e^{-2nr_{\min}}$.

    \emph{Step 1: normal approximation.} The total variation distance is $\dist(\mu_n,\pih)=\mu_n(\Lambda>0)-\pih(\Lambda>0)$, where $\Lambda$ is the log-likelihood ratio,
    \[
        \Lambda:=\log\frac{d\mu_n}{d\pih}=\sum_{i=1}^du_i(y_i),\qquad u_i(y):=-\tfrac12\log(1-v_i)-\frac{v_i\,y^2}{2(1-v_i)} .
    \]
    Its summands are independent. With $z\sim\mathcal N(0,1)$, the summand is $-\frac12\log(1-v_i)-\frac{v_i}2z^2$ under $\mu_n$ and $-\frac12\log(1-v_i)-\frac{v_i}{2(1-v_i)}z^2$ under $\pih$.
    Let $n\ge\bar n$, so that all $v_i\le\frac12$. Expanding the logarithm, the mean of the summand is $\pm\frac{v_i^2}4+O(v_i^3)$, its variance is $\frac{v_i^2}2+O(v_i^3)$, and its centred third absolute moment is $O(v_i^3)$, where $O(\cdot)$ hides absolute constants.
    Summing over $i$ and using $\sum_iv_i^3\le v_{\max}S$, under $\mu_n$ and under $\pih$ the mean of $\Lambda$ is $\pm\frac S4\big(1+O(v_{\max})\big)$ and its variance is $\frac S2\big(1+O(v_{\max})\big)$.
    By the Berry--Esseen inequality for independent, non-identically distributed summands, $\mu_n(\Lambda>0)$ and $\pih(\Lambda>0)$ are within $O(v_{\max}/\sqrt S)$ of $\Phi\big(\pm\sqrt{S/8}\,(1+O(v_{\max}))\big)$, since $\frac{S/4}{\sqrt{S/2}}=\sqrt{S/8}$.
    Since $\Phi$ is $\frac1{\sqrt{2\pi}}$-Lipschitz and $\Phi(-a)=1-\Phi(a)$,
    \begin{equation}\label{eq: gauss profile error}
        \Big|\dist(\mu_n,\pih)-\big(2\Phi(\sqrt{S/8})-1\big)\Big|=O\Big(\frac{v_{\max}}{\sqrt S}+v_{\max}\sqrt S\Big)\qquad(n\ge\bar n).
    \end{equation}

    \emph{Step 2:} Fix $0<s_1<1<s_2$ and write $m=m(H)$. Since $r_{\min}m\to\infty$ and $\bar n\le\frac{\log2}{2r_{\min}}+1$, for $d$ large enough every $n\ge m-\frac{\log s_2}{4r_{\min}}-1$ satisfies $n\ge\bar n$.
    \begin{itemize}
        \item If $S(n)>s_2$, both $\dist(\mu_n,\pih)$, by \cref{prop: gauss sandwich}, and $2\Phi(\sqrt{S/8})-1$ lie in $[1-\delta,1]$, with $\delta:=\max\{e^{-s_2/16},2-2\Phi(\sqrt{s_2/8})\}$.
        \item If $S(n)<s_1$, then $n\ge N(1)\ge m$, and both quantities lie in $[0,\sqrt{s_1}]$, by \cref{prop: gauss sandwich} and $2\Phi(x)-1\le x$.
        \item If $S(n)\in[s_1,s_2]$, then $n\ge N(s_2)\ge m-\frac{\log s_2}{4r_{\min}}-1$, by \cref{prop: gauss tmix}(c) and \cref{thm: gauss location}. Hence $v_{\max}\le e^{2r_{\min}}\sqrt{s_2}\,e^{-2r_{\min}m}\le4\sqrt{s_2}\,e^{-2r_{\min}m}\to0$, and the error in \eqref{eq: gauss profile error} is $O\big(v_{\max}(s_1^{-1/2}+s_2^{1/2})\big)\to0$.
    \end{itemize}
    Therefore $\limsup\,\sup_n\big|\dist(\mu_n,\pih)-(2\Phi(\sqrt{S(n)/8})-1)\big|\le\max\{\delta,\sqrt{s_1}\}$. We let $s_1\to0$ and $s_2\to\infty$.
\end{proof}

\subsubsection{Arbitrary deterministic starts}
The necessary and sufficient condition of \cref{thm: gauss criterion} is for the start at the minimizer. The same spectral condition is sufficient from any deterministic start, because a mean shift decreases the Gaussian Bhattacharyya coefficient.

\begin{proposition}[Any deterministic start]\label{prop: gauss any start}
    For ULA with a quadratic potential and every deterministic start $x_0$,
    \[
        \dist(\mu_n,\pih)\ge1-e^{-S(n)/16}\qquad\text{for every }n\ge0.
    \]
    Consequently, for a sequence of such chains, the condition $h\alpha\,m(H)\to\infty$ gives cutoff from every deterministic sequence of starts.
    Moreover, for every $\varepsilon\in(0,1)$ with $d\varepsilon\ge32$,
    \[
        \mt(1-\varepsilon)\ge\frac{1}{8h\beta}\log\frac{d\varepsilon}{32}.
    \]
    In particular, there is cutoff from every deterministic start as soon as $\frac{\log d}{\kappa}\to\infty$.
\end{proposition}

\begin{proof}
    \emph{The spectral lower bound.}
    For $n\ge1$, set $b_n:=A^n(x_0-\xs)$ and $\Sigma_n:=\Sigma(I-A^{2n})$. By \cref{lem: gauss laws}, translating by $\xs$ gives the pair
    $\mathcal N(b_n,\Sigma_n)$ and $\mathcal N(0,\Sigma)$.
    Completing the square in the Gaussian integral for the Bhattacharyya coefficient yields
    \[
        \mathrm{BC}(\mu_n,\pih)
        =\mathrm{BC}\big(\mathcal N(0,\Sigma_n),\mathcal N(0,\Sigma)\big)
        \exp\!\left[-\frac18 b_n^\top\left(\frac{\Sigma_n+\Sigma}{2}\right)^{-1}b_n\right].
    \]
    The exponential factor is at most one. The bound on the centred coefficient in the proof of \cref{prop: gauss sandwich} therefore gives
    $\mathrm{BC}(\mu_n,\pih)\le e^{-S(n)/16}$, and \eqref{eq: gauss bc} proves the asserted lower bound. At $n=0$, $\mu_0$ is a Dirac mass and $\pih$ is nondegenerate, so the total variation distance is one.

    For fixed $\varepsilon\in(0,1/2)$, \cref{prop: gauss tmix}(a,c) and the lower bound in the proof of \cref{thm: gauss location} now give
    \[
        \mt(1-\varepsilon)\ge N\!\left(16\log\frac1\varepsilon\right)
        \ge m(H)-\frac{C_\varepsilon}{r_{\min}},
    \]
    for a constant $C_\varepsilon$ independent of the dimension and the initial point.
    Since $h\alpha\le r_{\min}\le2h\alpha$, the condition $h\alpha\,m(H)\to\infty$ implies $h\alpha\,\mt(1-\varepsilon)\to\infty$.
    Then \cref{cor: criterion general} yields cutoff, as in the proof of \cref{thm: gauss criterion}.
    Unlike from the minimizer, we do not claim that the mixing time is close to $m(H)$, since the mean shift can delay mixing further.

    \emph{The condition-number lower bound.}
    Let $\bar x_n:=\xs+A^n(x_0-\xs)$ be the mean of $\mu_n$ (see \cref{lem: gauss laws}), and $f(x):=\abs{\Sigma^{-1/2}(x-\bar x_n)}^2$.
    Under $\mu_n$, $\Sigma^{-1/2}(X_n-\bar x_n)\sim\mathcal N(0,I-A^{2n})$, since all the matrices involved commute; hence $\E_{\mu_n}f=d-\Tr A^{2n}$ and $\Var_{\mu_n}f=2\Tr(I-A^{2n})^2\le2d$.
    Under $\pih$, $W:=\Sigma^{-1/2}(Y-\bar x_n)\sim\mathcal N(c,I)$ with $c:=\Sigma^{-1/2}(\xs-\bar x_n)$; with $\delta:=\abs c$, we have $\E_{\pih}f=d+\delta^2$ and $\Var_{\pih}f=2d+4\delta^2$.
    The difference of the means is $\Delta=\mathcal G+\delta^2$, where $\mathcal G:=\Tr A^{2n}\ge d\ell^{2n}$, since the eigenvalues of $A$ are at least $\ell:=1-h\beta$.
    By \cref{lem: chebyshev} and $(\mathcal G+\delta^2)^2\ge4\mathcal G\delta^2$,
    \[
        \dist(\mu_n,\pih)\ge1-\frac{4(4d+4\delta^2)}{(\mathcal G+\delta^2)^2}\ge1-\frac{16d}{\mathcal G^2}-\frac{4}{\mathcal G}\ge1-\frac{16}{d\ell^{4n}}-\frac{4}{d\ell^{4n}} .
    \]
    If $d\ell^{4n}>32/\varepsilon$, the right-hand side is larger than $1-\frac\varepsilon2-\frac\varepsilon8>1-\varepsilon$. This condition holds for $n<\frac{1}{4\log(1/\ell)}\log\frac{d\varepsilon}{32}$,
    which gives the bound, since $\log\frac1\ell\le2h\beta$.
    Finally, $h\alpha\,\mt(1-\varepsilon)\ge\frac{1}{8\kappa}\log\frac{d\varepsilon}{32}\to\infty$, and \cref{cor: criterion general} gives cutoff, as in the proof of \cref{thm: gauss criterion}.
\end{proof}

\section{Numerical experiments}\label{app: experiments}
Throughout, $\alpha$ is the lower curvature bound, the step size is $h=0.1/\beta$ unless stated otherwise, and time is measured in units of the relaxation time $1/(\alpha h)$ (see \cref{thm: estimate of the optimal Poincaré constant}).

\subsection{Measuring the distance to equilibrium}\label{app: exp method}
\emph{Gaussian targets.} Here $\mu_n$ and $\pih$ are explicit, and $\dist(\mu_n,\pih)=\mu_n(\Lambda>0)-\pih(\Lambda>0)$, where $\Lambda$ is the log-likelihood ratio.
Both probabilities are distribution functions of quadratic forms in independent Gaussian variables. We evaluate them by numerical inversion of the characteristic function (Gil-Pelaez or Imhof), with quadrature over the bulk of the spectrum for large $d$, and find mixing times by bisection. These values carry numerical error, for which we claim no certified bound.

\emph{Other targets.} For a finite set $\mathcal F$ of scalar statistics, the Kolmogorov--Smirnov discrepancy is a lower bound on total variation:
\[
    D_n:=\max_{f\in\mathcal F}\sup_{t\in\R}\big|\mu_n(f\le t)-\pih(f\le t)\big|\le\dist(\mu_n,\pih).
\]
We plot its empirical version $\widehat D_n$, computed from independent chains and a reference sample of long-run states. The reference sample is finite and only approximately stationary, so $\widehat D_n$ is an empirical proxy for this lower bound, not a certified bound: a small value only means that the statistics no longer distinguish the two samples.
The \emph{noise floor} is the $95\%$ quantile of the discrepancy obtained by permuting the pooled final and reference states.
The crossing time $t(q)$ of a level $q$ is found by linear interpolation, requiring three successive recorded points below $q$; we write $t_{1/2}:=t(\frac12)$ and call $w(0.1):=t(0.1)-t(0.9)$ the \emph{observable width}. It is not the TV window, and it bounds it in neither direction.

\subsection{Logistic regression (\texorpdfstring{see \cref{fig: logistic}}{see Figure 1})}\label{app: exp logistic}
The potential is $V(w)=\frac12\abs w^2+\sum_{i=1}^N\log\big(1+e^{-y_i\inner{a_i}{w}}\big)$, with $N=2d$, $a_i\sim\mathcal N(0,\frac1dI_d)$, $w_{\mathrm{true}}\sim\mathcal N(0,I_d)$ and $\P(y_i=1)=(1+e^{-\inner{a_i}{w_{\mathrm{true}}}})^{-1}$.
We use $\alpha=1$ and $\beta=1+\frac14\lambda_{\max}(A^\top A)$, where $A$ has rows $a_i$, and compute $\xs$ by Newton's method.
The cold start is $x_0=\xs+R_0u$ with $u=(1,\dots,1)/\sqrt d$ and $R_0=d/\sqrt\alpha$, so that $\frac1\kappa\log\frac{\alpha R_0^2}{d}=\frac{\log d}{\kappa}\to\infty$, as required by \cref{cor: A}.
We run $2000$ chains from each start and $2000$ reference chains from $\xs$, for $T=\lceil(\log(\sqrt\alpha R_0)+11)/(\alpha h)\rceil$ steps. The statistics are $\abs{x-\xs}$, $\inner{x-\xs}{u}$ and $V(x)$, and the noise floor is about $0.05$.

\begin{table}[ht]
\centering\small
\caption{Logistic regression, in units of $1/(\alpha h)$. Hessian range: extreme eigenvalues of $\nabla^2V$ at $\xs$, at the cold start and at two reference states. Last column: ratio of the crossing times of $\frac12$ of the statistics $V$ and $\inner{x-\xs}{u}$, from the cold start.}
\label{tab: logistic}
\setlength{\tabcolsep}{4.5pt}
\begin{tabular}{@{}rcccccccc@{}}
\toprule
& & & \multicolumn{2}{c}{cold start} & \multicolumn{2}{c}{start at $\xs$} & \\ \cmidrule(lr){4-5}\cmidrule(lr){6-7}
$d$ & $\beta$ & Hessian range & $\alpha h\,t_{1/2}$ & $\alpha h\,w(0.1)$ & $\alpha h\,t_{1/2}$ & $\alpha h\,w(0.1)$ & $t_{1/2}(V)/t_{1/2}(\inner{x-\xs}u)$\\ \midrule
$10$ & $2.10$ & $[1.01,2.02]$ & $1.59$ & $1.95$ & $0.28$ & $0.78$ & $0.68$\\
$30$ & $2.33$ & $[1.00,2.22]$ & $2.50$ & $2.11$ & $0.45$ & $1.08$ & $0.72$\\
$100$ & $2.41$ & $[1.00,2.32]$ & $3.64$ & $2.41$ & $0.64$ & $0.97$ & $0.73$\\
$300$ & $2.42$ & $[1.00,2.33]$ & $4.46$ & $2.30$ & $0.85$ & $1.17$ & $0.75$\\
$1000$ & $2.46$ & $[1.00,2.36]$ & $5.57$ & $1.98$ & $1.08$ & $1.02$ & $0.76$\\
$3000$ & $2.45$ & $[1.00,2.35]$ & $6.50$ & $2.01$ & $1.31$ & $1.14$ & $0.77$\\
\bottomrule
\end{tabular}
\end{table}

From both starts, $\alpha h\,t_{1/2}$ grows roughly linearly in $\log d$, while the observable width stays of order one (see \cref{tab: logistic}).
From the cold start, the energy $V$ crosses $\frac12$ earlier than the projection on $u$, by a factor $0.68$--$0.77$: a diagnostic based on the energy alone can miss departures from equilibrium that are still visible in the initial direction.

\subsection{Gaussian targets (\texorpdfstring{see \cref{fig: gauss}}{see Figure 2}) and the location of the cutoff}\label{app: exp gauss}
In \cref{fig: gauss}(a,b) the eigenvalues of $H$ are equally spaced in $[1,4]$, and the start is deterministic, at distance $R_0=d/\sqrt\alpha$ from $\xs$ along the diagonal of the eigenbasis.
The window $\alpha h\,\mw(0.1)$ only grows from $1.95$ at $d=10$ to $2.5$ at $d=10^9$. For $\beta h\in\{0.02,0.25,0.5\}$ it stays in $[1.9,2.5]$, and the rescaled locations almost coincide with those for $\beta h=0.1$.
The lower bound of \cref{thm: A}, in the form \eqref{eq: A condition}, is about seven times below $\mt(0.9)$ at $d=10^{12}$, mainly because it uses the fastest rate $1-\beta h$.

\begin{figure}[ht]
    \centering
    \includegraphics[width=\textwidth]{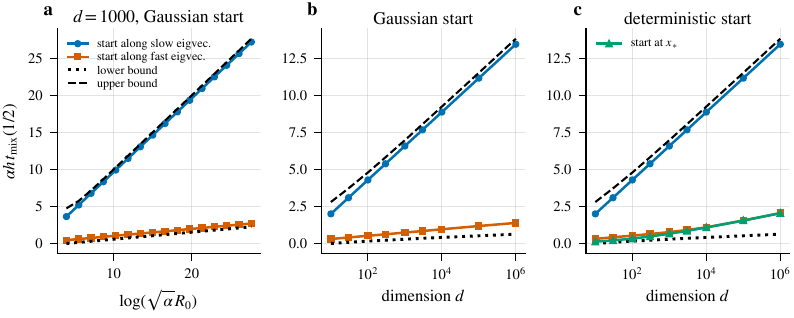}
    \caption{Gaussian target with $\kappa=10$: TV mixing times from starts along the slowest and the fastest eigenvector, with the bounds of \cref{thm: A,thm: upper}; $R=\abs{x_0-\xs}$.
    (a)~$d=1000$, Gaussian start, against $\log(\sqrt\alpha R)$. (b)~$R=d/\sqrt\alpha$, Gaussian start, against $d$. (c)~$R=d/\sqrt\alpha$, deterministic start, and the start at $\xs$.}
    \label{fig: location}
\end{figure}

\Cref{fig: location} shows that the mixing time from a cold start depends on the direction of the start, and not only on $R_0$.
The eigenvalues of $H$ are equally spaced in $[1,10]$, and the initial mean is at distance $R:=\abs{x_0-\xs}$ from $\xs$, along the slowest or the fastest eigenvector.
In panel (a), $d=1000$ and $\mu_0=\mathcal N(x_0,H^{-1})$, which satisfies \cref{ass: P} with $c_0=1$ and $R\le R_0\le\sqrt{R^2+\Tr H^{-1}}$; the bounds of \cref{thm: A,thm: upper}, with $\varepsilon=\frac12$, use the lower and the upper estimate of $R_0$ respectively.
Against $\log(\sqrt\alpha R)$, the fitted slopes of $\mt(\frac12)$ are $99.6$ and $9.5$, matching $[-\log(1-\alpha h)]^{-1}\approx99.5$ and $[-\log(1-\beta h)]^{-1}\approx9.49$.
In panels (b) and (c), $R=d/\sqrt\alpha$ and $d$ grows. From a deterministic start, the variance deficit alone keeps $\mu_n$ far from $\pih$ for a time of order $\frac{\log d}{h\beta}$ (see \cref{prop: gauss any start}), so for large $d$ the fast start mixes at the same time as the start at $\xs$.

\subsection{Non-Gaussian potentials started at the minimizer}\label{app: exp ridge}
We consider the \emph{ridge potentials}
\[
    V(x)=\frac12\abs x^2+c\sum_{j=1}^d\phi(\inner{u_j}{x}-b_j),\qquad\phi(z)=\tfrac14\log\cosh(2z),
\]
with $u_j$ i.i.d.\ uniform on the unit sphere, $b_j\sim\mathcal N(0,0.7^2)$ i.i.d.\ and $c=(\kappa-1)/\lambda_{\max}(UU^\top)$, so that $\alpha=1$ and $\beta=\kappa$.
Since $\phi''(z)=\mathrm{sech}^2(2z)$ is not constant, these potentials are not quadratic, and in general neither separable nor symmetric.
We run $1000$ chains of ULA from $\xs$ up to $T_{\mathrm{end}}=\lceil(\frac14\log d+4)/(\alpha h)\rceil$. The reference sample is the same chains at time $T_{\mathrm{end}}+\lceil4/(\alpha h)\rceil$, so it depends on the recorded samples and is only approximately stationary.
The statistics are $(x-\xs)^\top\nabla^2V(\xs)(x-\xs)$, $V(x)-V(\xs)$ and $\abs{x-\xs}^2$.
We record the first crossings $\hat t(0.9)$ and $\hat t(0.2)$, and the width $\hat w:=\hat t(0.2)-\hat t(0.9)$. The level $0.2$ lies above the nominal noise level $0.061$, the $95\%$ quantile of a single two-sample KS statistic.
We repeat the experiment for logistic regression, with $w_{\mathrm{true}}\sim\mathcal N(0,I_d/d)$.

\begin{table}[ht]
\centering\small
\caption{ULA started at the minimizer: crossing time $\alpha h\,\hat t(0.9)$ and width $\alpha h\,\hat w$ of the empirical KS discrepancy.}
\label{tab: ridge}
\begin{tabular}{@{}llcccccc@{}}
\toprule
 & & $d=10$ & $30$ & $100$ & $300$ & $1000$ & $3000$\\ \midrule
logistic ($\kappa\approx2.4$) & $\alpha h\,\hat t(0.9)$ & $0.09$ & $0.20$ & $0.37$ & $0.54$ & $0.74$ & ---\\
 & $\alpha h\,\hat w$ & $0.53$ & $0.60$ & $0.69$ & $0.76$ & $0.72$ & ---\\
ridge, $\kappa=2$ & $\alpha h\,\hat t(0.9)$ & $0.11$ & $0.26$ & $0.44$ & $0.68$ & $0.94$ & $1.16$\\
 & $\alpha h\,\hat w$ & $0.64$ & $0.84$ & $0.83$ & $0.82$ & $0.91$ & $0.90$\\
ridge, $\kappa=5$ & $\alpha h\,\hat t(0.9)$ & $0.09$ & $0.21$ & $0.37$ & $0.60$ & $0.82$ & $1.04$\\
 & $\alpha h\,\hat w$ & $0.57$ & $0.66$ & $0.76$ & $0.83$ & $0.90$ & $0.82$\\
ridge, $\kappa=10$ & $\alpha h\,\hat t(0.9)$ & $0.07$ & $0.16$ & $0.35$ & $0.53$ & $0.75$ & $0.98$\\
 & $\alpha h\,\hat w$ & $0.45$ & $0.60$ & $0.64$ & $0.73$ & $0.85$ & $0.88$\\ \bottomrule
\end{tabular}
\end{table}

\begin{figure}[ht]
    \centering
    \includegraphics[width=\textwidth]{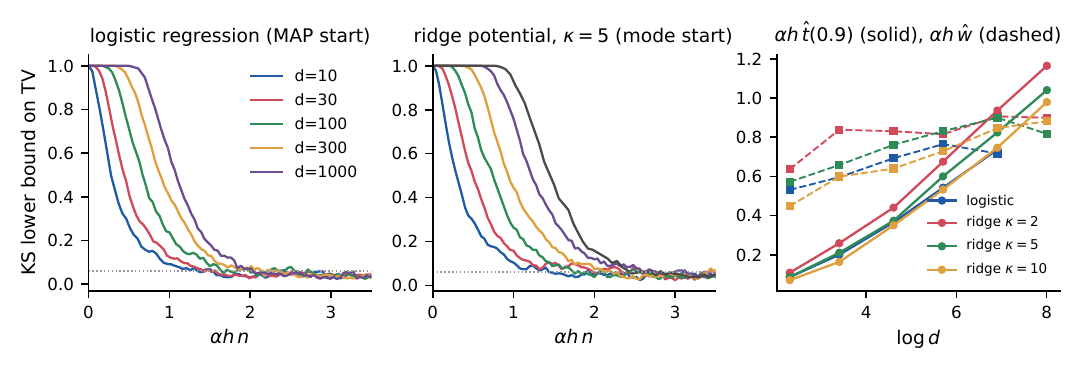}
    \caption{ULA started at the minimizer. Left and centre: empirical KS discrepancies against $\alpha hn$, for logistic regression and for the ridge potential with $\kappa=5$; dotted: nominal noise level.
    Right: crossing time $\alpha h\,\hat t(0.9)$ (solid) and width $\alpha h\,\hat w$ (dashed) against $\log d$.}
    \label{fig: ridge}
\end{figure}

In all cases $\alpha h\,\hat t(0.9)$ grows roughly linearly in $\log d$, with slopes between $0.14$ and $0.19$, while $\alpha h\,\hat w$ stays below one; for $\kappa=2$, the ratio $\hat w/\hat t(0.9)$ drops from $5.9$ to $0.77$ between $d=10$ and $d=3000$ (see \cref{tab: ridge,fig: ridge}).
This is the behaviour of Gaussian targets with bounded $\kappa$ (see \cref{thm: gauss}), and it suggests a mixing time growing like $\log d$, while the window is controlled by \cref{thm: estimate of the optimal Poincaré constant}. With $d\le3000$, however, these experiments cannot resolve the threshold $\kappa=o(\log d)$.

\subsection{Warm starts}\label{app: exp warm}
\begin{figure}[ht]
    \centering
    \includegraphics[width=\textwidth]{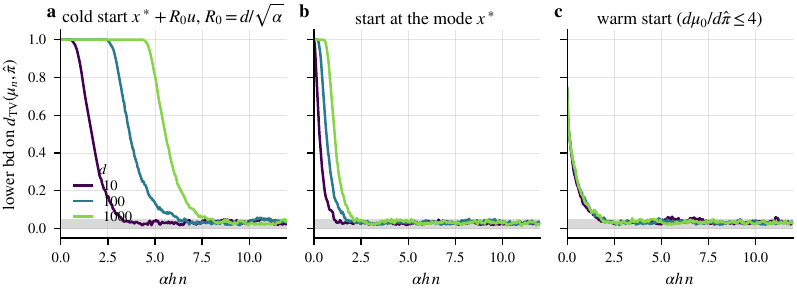}
    \caption{Logistic regression: empirical KS discrepancies from (a) a cold start, (b) the minimizer, (c) an approximate warm start with $d\mu_0/d\pih\le4$, for $d\in\{10,100,1000\}$.}
    \label{fig: warm}
\end{figure}

\Cref{fig: warm} compares, for the logistic posterior, the cold start, the start at $\xs$, and a warm start: $\pih$ conditioned on $\{\inner{x-\xs}{u}>q_{0.75}\}$, where $q_{0.75}$ is the stationary $75\%$ quantile.
This law has density at most $4$ with respect to $\pih$ and is at distance $0.75$ from it, so \cref{prop: warm} excludes cutoff.
We approximate it by the upper empirical quartile of $8000$ states: four snapshots of $2000$ chains, $\lceil3/(\alpha h)\rceil$ steps apart, after a burn-in of $\lceil(\log d+12)/(\alpha h)\rceil$ steps.
The curves for $d=10,100,1000$ nearly coincide, with $t_{1/2}\approx0.11/(\alpha h)$.

\subsection{The four algorithms}\label{app: exp four}
We run the four algorithms on the logistic posterior.
For the projected algorithms, $K=\{w:\ \abs{w_j}\le c\text{ for }j\in S\}$, where $S$ holds the $\lceil d/10\rceil$ coordinates of the unconstrained minimizer that are largest in absolute value, and $c$ is half the smallest of them. All these constraints are active at $\xs$, and $\abs{\nabla V(\xs)}$ grows from $0.7$ at $d=10$ to $9.5$ at $d=1000$.
For SGLD, minibatches of size $B=N/10$ are drawn without replacement, independently for each chain, and $V_\theta(w)=\frac12\abs w^2+\frac NB\sum_{i\in\theta}\log(1+e^{-y_i\inner{a_i}{w}})$.
All four algorithms use $h=0.1/\beta$. Since each minibatch Gram matrix is bounded by the full one, $\beta_{\mathrm{all}}:=1+\frac NB(\beta-1)$ bounds the curvature of every $V_\theta$, and $h\beta_{\mathrm{all}}<1$: every gradient step contracts, although the condition $h\beta_{\mathrm{all}}\le\frac12$ of the general theorems is not met.
The start is $\xs+R_0u$, with $R_0=d/\sqrt\alpha$ and $u$ the normalized vector with entries $1$ outside $S$ and $0$ on $S$, so that it lies in $K$.

\begin{table}[ht]
\centering\small
\caption{The four algorithms on the logistic posterior, cold start: observable width $\alpha h\,w(0.1)$ and crossing time $\alpha h\,t_{1/2}$; $\widehat M$ is the largest deviation $\abs{\nabla V_\theta-\nabla V}$ over the sampled minibatches and trajectory points.}
\label{tab: four}
\begin{tabular}{@{}r cccc c c@{}}
\toprule
 & \multicolumn{4}{c}{$\alpha h\,w(0.1)$} & $\alpha h\,t_{1/2}$ & $h\widehat M^2$\\ \cmidrule(lr){2-5}
$d$ & ULA & proj.\ ULA & SGLD & proj.\ SGLD & (ULA) & SGLD\\ \midrule
$10$ & $2.14$ & $2.01$ & $1.77$ & $2.12$ & $1.64$ & $8$\\
$30$ & $2.12$ & $2.13$ & $2.06$ & $1.86$ & $2.52$ & $22$\\
$100$ & $2.24$ & $2.10$ & $2.17$ & $2.06$ & $3.64$ & $56$\\
$300$ & $1.91$ & $2.09$ & $1.79$ & $2.16$ & $4.42$ & $143$\\
$1000$ & $2.20$ & $2.06$ & $1.99$ & $2.12$ & $5.54$ & $424$\\ \bottomrule
\end{tabular}
\end{table}

\begin{figure}[ht]
    \centering
    \includegraphics[width=\textwidth]{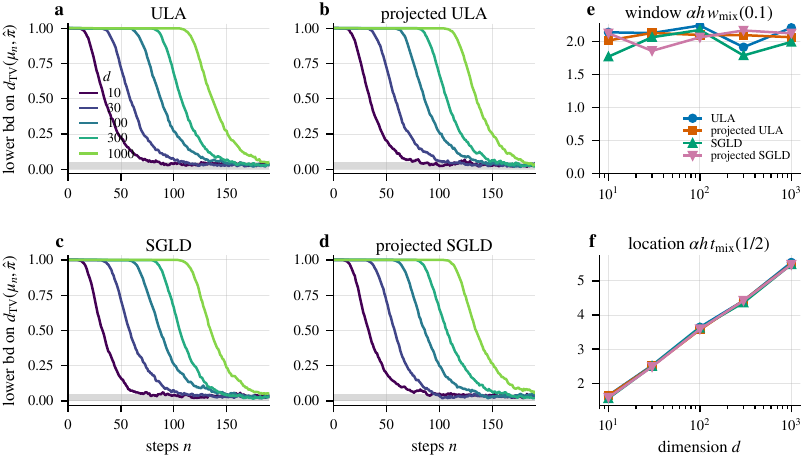}
    \caption{The four algorithms on the logistic posterior, cold start: empirical KS discrepancies for $d\in\{10,30,100,300,1000\}$, with observable widths and crossing times in units of $1/(\alpha h)$.}
    \label{fig: four}
\end{figure}

The four algorithms show similar transitions (see \cref{tab: four,fig: four}): their crossing times $t_{1/2}$ differ by less than $6\%$, and their observable widths are close to $2/(\alpha h)$.
A uniform constant in \cref{ass: noise} exists here, since the data gradients are bounded, but the sampled noise $h\widehat M^2$ grows from $8$ to over $400$, so the factor $\eta$ of \cref{thm: window general} does not explain these widths.

\subsection{SGLD with multiplicative gradient noise}\label{app: exp sgld}
\begin{figure}[ht]
    \centering
    \includegraphics[width=\textwidth]{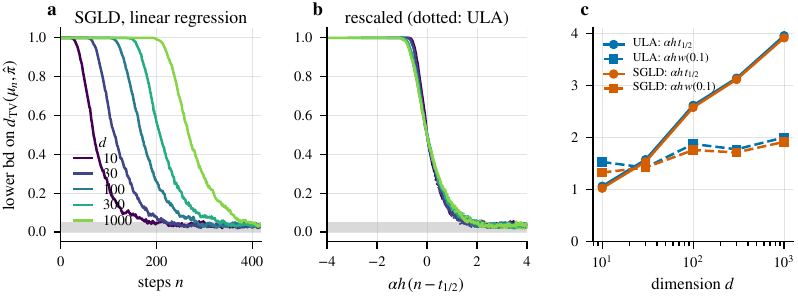}
    \caption{SGLD for Bayesian linear regression, where \cref{ass: noise} fails, cold start. (a)~Empirical KS discrepancies. (b)~The same curves, centred at $t_{1/2}$ and rescaled; dotted: ULA. (c)~Crossing times and observable widths of SGLD and ULA, in units of $1/(\alpha h)$.}
    \label{fig: sgld}
\end{figure}

For Bayesian linear regression, $V(w)=\frac12\abs w^2+\frac12\sum_{i=1}^N(\inner{a_i}{w}-y_i)^2$ with $N=2d$, $a_i\sim\mathcal N(0,\frac1dI_d)$, $y=Aw_{\mathrm{true}}+\mathcal N(0,I_N)$ and $w_{\mathrm{true}}\sim\mathcal N(0,I_d)$, the gradient noise of SGLD,
\[
\nabla V_\theta(w)-\nabla V(w)
=\Big(\frac NB A_\theta^\top A_\theta-A^\top A\Big)w
-\Big(\frac NB A_\theta^\top y_\theta-A^\top y\Big),
\]
is affine in $w$ and unbounded. So \cref{ass: noise} fails and \cref{thm: window general} does not apply, while the lower bound of \cref{thm: A general} does not need it.
We run SGLD with $B=N/10$ and ULA on this posterior, from the cold start of \cref{app: exp logistic}, with $h=\min\{0.1/\beta,0.4/\widehat\beta_{\mathrm{SG}}\}$, where $\widehat\beta_{\mathrm{SG}}$ is the largest curvature over $500$ sampled minibatches.
The largest gradient deviation over the sampled minibatches is $5$ times larger at the start than at $\xs$ for $d=10$, and $39$ times larger for $d=1000$.
Still, the transitions are similar (see \cref{fig: sgld}): $\alpha h\,t_{1/2}$ grows from $1.03$ to $3.92$ between $d=10$ and $d=1000$ (ULA: from $1.07$ to $3.96$), and $\alpha h\,w(0.1)$ lies between $1.3$ and $1.9$ (ULA: between $1.4$ and $2.0$).

\subsection{The lower recursion}\label{app: exp recursion}
The proof of \cref{thm: A general} rests on the bound
\[
    \E\abs{X_n-\xs}\ge(1-\beta h)^nR_0-\big(1-(1-\beta h)^n\big)\Big(\frac{g_0}{\beta}+\frac{\bar s}{h\beta}\Big)
\]
of \cref{lem: lower recursion}. We compare it with $4000$ simulated trajectories in dimension $50$, started at $\xs+60u$ with $u=(1,\ldots,1)/\sqrt{50}$, in two cases.
\emph{Projected ULA:} $V(x)=\frac12x^\top Hx+5x_1$ with $H=\operatorname{diag}(\operatorname{linspace}(1,4,50))$, $K=\{x_1\ge0\}$ and $h=0.025$; then $\xs=0$, $g_0=5$ and $\bar s\le\sqrt{h/\pi}$ (see \cref{prop: spill}).
\emph{SGLD:} linear regression with $N=100$, $a_i\sim\mathcal N(0,I_{50}/50)$, $w_{\mathrm{true}}\sim\mathcal N(0,I_{50})$ and unit observation noise, with ten fixed disjoint batches of size $10$, one chosen uniformly at random at each step; then $\beta=\max_\theta\lambda_{\max}(\nabla^2V_\theta)\approx23.22$, $g_0=\max_\theta\abs{\nabla V_\theta(\xs)}\approx33.37$, $h=0.1/\beta$ and $\bar s=0$.
\begin{center}
\small
\begin{tabular}{@{}lcccc@{}}
\toprule
 $\E\abs{X_n-\xs}$ at $n=$ & $5$ & $10$ & $20$ & $30$\\ \midrule
projected ULA, Monte Carlo & $44.003$ & $33.146$ & $20.207$ & $13.388$\\
projected ULA, lower bound & $34.552$ & $19.526$ & $5.413$ & $0.492$\\
SGLD, Monte Carlo & $56.572$ & $53.406$ & $47.765$ & $42.908$\\
SGLD, lower bound & $34.841$ & $19.985$ & $6.032$ & $1.167$\\ \bottomrule
\end{tabular}
\end{center}
Every Monte Carlo mean exceeds the lower bound, with standard errors below $0.012$; the bound is valid but conservative.
\end{document}